\pdfoutput=1
\documentclass{article}
\usepackage{iclr2027_conference,times}
\usepackage[T1]{fontenc}
\usepackage{amsmath,amssymb,amsthm,mathtools}
\usepackage{booktabs,tabularx,array,graphicx,microtype,xcolor,url,placeins}
\usepackage{hyperref}
\usepackage[permil]{overpic}
\usepackage{hypcap}

\hypersetup{colorlinks=true,linkcolor=blue!50!black,citecolor=blue!50!black,urlcolor=blue!60!black,
  pdftitle={Learning EEG Structure in Its Native Coordinates: Operator-Preconditioned Multi-View Pretraining},
  pdfauthor={Honglin Li, Ang Li, Haifeng Liu, Longjie Ran, Zhenyu Wang, Honglin Hu}}
\newtheorem{proposition}{Proposition}
\newcommand{\E}{\mathbb E}
\newcommand{\R}{\mathbb R}
\newcommand{\C}{\mathbb C}
\newcommand{\method}{OpView}

\title{Learning EEG Structure in Its Native\\Coordinates: Operator-Preconditioned\\Multi-View Pretraining}

\author{Honglin Li$^{1}$, Ang Li$^{2}$, Haifeng Liu$^{1,2}$, Longjie Ran$^{1}$, Zhenyu Wang$^{1,*}$, Honglin Hu$^{1,2,*}$\\
{\small $^{1}$ShanghaiTech University \quad $^{2}$Shanghai Advanced Research Institute, Chinese Academy of Sciences}\\
{\small $^{*}$Corresponding authors: \texttt{wangzhy2@shanghaitech.edu.cn}, \texttt{huhl1@shanghaitech.edu.cn}}\\[-10pt]
}

\iclrfinalcopy
\ifdefined\pdfinclusioncopyfonts\pdfinclusioncopyfonts=1\relax\fi

\begin{document}
\maketitle

\begin{abstract}
EEG foundation models aim to learn general-purpose latent
representations from raw recordings, yet different physiological structures are not equally easy
to discover in a single signal space. We study \emph{feature-space
mismatch}: under finite data, model capacity, optimization, and readout
budgets, a task-relevant structure may be present in the EEG signal, yet pretraining struggles to learn latent features in a mismatched feature space. Although a deterministic change of
feature space adds no information, it can make target structures more
accessible to a finite learner. Motivated by this principle, we propose
\emph{operator preconditioning}: a fixed operator first maps raw EEG into an observation space guided by prior knowledge, and self-supervised pretraining then learns latent features in that space. Without any learning, our parameter-free operators already perform better than most released pretrained models, underscoring
the role of the feature space prior to representation learning. We instantiate this principle as \method{}, a modular multi-view EEG
foundation model comprising independently pretrained waveform, spectral,
cross-spectral, spatial-topographic, and dynamical views whose operators can be
extended or replaced to match the invariances of different
task families.  By separating the contributions of the operator, the architecture, and learning for every view, we show that most of the performance comes from the operator-defined feature spaces, and \method{} achieves strong results across multiple EEG paradigms. For EEG foundation models, the feature space is a design choice in its own right, and new operators can direct pretraining toward further structures that decoders use.
\end{abstract}

\section{Introduction}
\label{sec:intro}

\looseness=-1
Classical EEG decoding relies on multiple complementary views of the same recording: motor
imagery is typically decoded from band power and the spatial covariance of band-limited
oscillations \citep{erd,blankertz2008,fbcsp,barachant2012}, whereas steady-state visual
evoked potentials (SSVEPs) are decoded from spectral energy at the stimulation frequency and
its harmonics \citep{lin2006,nakanishi2018}. Each view makes certain neural processes
explicit while suppressing others; induced oscillations, for example, are prominent in band
power but cancel in trial-averaged waveforms \citep{erd}. Effective decoders therefore choose
a representation suited to the paradigm \citep{lotte2018}.

\looseness=-1
Current EEG foundation models take the opposite route. They pretrain a single
representation for all tasks, mostly with one self-supervised objective over
time-domain patches, leaving the network to discover every relevant
structure from the raw signal \citep{labram,cbramod,eegpt,compass}. This approach
has not yet delivered consistent gains: specialist decoders trained from scratch remain
competitive with twelve published foundation models on many tasks
\citep{compass}.

\looseness=-1
We trace part of this shortfall to the \emph{feature space} of the model, the space in which the signal is presented and features are learned, such as the time or frequency domain \citep{bishop2006,scholkopf2002}. Although a deterministic
change of feature space adds no information \citep{cover2006}, it changes
which structures a learner can access under finite data, capacity,
optimization, and readout budgets \citep{xu2020usable}. A structure present in EEG can thus be harder to decode from a pretrained representation than from a fixed operator, a gap we call \emph{feature-space mismatch}.

\looseness=-1
Section~\ref{sec:mismatch} documents this mismatch in released EEG foundation models. A parameter-free band-power operator recovers a power change that we inject into the signal more accurately than the pretrained encoders of CBraMod and EEGPT. On SSVEP decoding, which relies on the stimulation frequency, four of five released models decode worse from their deep encoder than from their own patch embeddings (the embedded signal segments that enter the encoder), also under the official linear probe of EEG-FM-Compass: frequency structure that the input exposes becomes harder to decode after encoding. Controlled ablations trace this gap to the pretraining objective, which struggles to pass its training signal through the model to latent features in a mismatched feature space (Section~\ref{sec:levers}).

\looseness=-1
Because the feature space and the objective together determine what a finite learner captures, we choose them together, for one family of structure at a time, through \emph{operator preconditioning}. A fixed operator maps raw EEG into an observation space of candidate features for that family (such as the sensor-by-frequency log-power grid) while removing known nuisances, and an encoder is pretrained with a native self-supervised objective in that space to learn latent features across sensors, frequency, and time. An operator, its native objective, and its encoder form a \emph{view}. Prior EEG foundation models that incorporate spectral inputs or physiological targets still serve a single shared representation \citep{biot,luna,labram,deeperbrain}. Our analysis of a released model (Section~\ref{sec:released}) shows that under a shared objective, the gradients for different structures can compete, or lower-level features that are easier to learn and more useful for the self-supervised task can act as a shortcut past higher-level features. Each view here instead observes and predicts within its own operator space. Views are pretrained independently, without shared parameters or cross-view losses, so that each keeps the structure of its own space \citep{wang2020multimodal,du2023unimodal} and the objective of one view cannot crowd out features that another view needs; they are combined only at the readout, so views can be added or replaced individually. Because an invariance that helps one paradigm can discard cues needed by another, we instantiate \method{} with five views: Waveform, Frequency, Relation, Projective, and Dynamics (Figure~\ref{fig:overview}).

\looseness=-1
We contribute: \emph{(i)} a formalization of feature-space mismatch, an analysis of how the feature space and the pretraining objective cause it, and evidence of it in released EEG foundation models;
\emph{(ii)} operator-preconditioned multi-view pretraining, instantiated as
\method{}; and \emph{(iii)} an evaluation that benchmarks every view with two controls: its parameter-free operator,
which measures what the observation space contributes before any learning, and a matched
randomly initialized encoder, which measures what the architecture contributes. 

\section{Related work}
\label{sec:related}

\paragraph{EEG foundation models.}
\looseness=-1
Following language and vision \citep{bert,mae}, most EEG foundation models pretrain a single representation over time-domain patches via contrastive learning, masked reconstruction, quantized-code prediction, or forecasting \citep{bendr,labram,cbramod,eegpt,neurogpt}, under the premise that data scale and model capacity, rather than the input space, determine what is learned. Benchmarks show that neither linear probing nor scale helps uniformly, and task-specific decoders remain strong \citep{compass,bench,schirrmeister,eegnet,lotte2018,roy2019,steegformer,banville2021}.
Several recent models incorporate signal-processing priors, either as inputs (short-time spectra in BIOT \citep{biot}, Fourier magnitude and phase in LUNA \citep{luna}) or as targets computed from the raw signal (Fourier amplitude and phase in LaBraM \citep{labram}, physiological statistics in DeeperBrain \citep{deeperbrain}), but these priors still serve one shared representation that must accommodate every structure. Because the input space and the objective each affect what a finite learner captures (Section~\ref{sec:mismatch}), \method{} instead pairs a dedicated observation space with a native objective for each structural family.

\paragraph[Multi-view learning and modular experts]{Multi-view learning and modular experts.}
\looseness=-1
Conventional multi-view self-supervision treats views as redundant observations of a common cause and maximizes their agreement \citep{tian2020cmc,federici2020,tsai2021}, as TF-C does between time and frequency views \citep{tfc}. In pretraining for EEG and time series, the views are mostly the time and frequency domains of the same signal \citep{btsf,splitsee,muleeg,cosleep} and are rarely chosen for higher-order structure such as cross-sensor coupling, scalp topography, or temporal dynamics. Our operators are instead designed to expose structures that the other views remove, so enforcing agreement would discard view-specific cues. Mixture-of-experts models specialize separately pretrained experts through their shares of the data \citep{specmoe}, whereas our views share one corpus and specialize through operators and objectives (Appendices~\ref{app:related} and~\ref{app:further}).

\paragraph{Classical features and evaluation.}
\looseness=-1
Our operators build on classical EEG analysis: time-locked averaging, band power, spatial covariance, cross-spectral coherency, and polarity-invariant microstates \citep{luck2014,erd,barachant2012,nolte2004,michel2018}. Whereas a classical pipeline extracts one summary statistic, we retain the operator's full output as an observation space for an encoder to learn latent features. To quantify what a representation offers a readout, we use usable-information theory \citep{xu2020usable} and linear probing \citep{alain2017}. Because networks favor simple predictive features \citep{shah2020,geirhos2020} and random features are strong baselines \citep{rahimi2007,saxe2011}, we compare every pretrained view with its operator and a matched random encoder (Appendix~\ref{app:related}).

\section{Feature-space mismatch limits the readability of features}
\label{sec:mismatch}
This section argues that \emph{feature-space mismatch} is one reason why EEG foundation models do not yet hold a consistent advantage over task-specific decoders \citep{compass}: pretraining in an unsuitable
feature space or with a misaligned objective can leave task-relevant structures harder to decode than they are from a fixed operator.

\subsection{Readability and mismatch}
\label{sec:access}
Let \(X\) denote an EEG segment, \(S=s(X)\) a target structure (such as band power or a task label), and \(Z=E(X)\) a representation. A readout protocol \(b\) specifies a predictor family, labeled sample budget, preprocessing, and fitting rule. Given \(\widehat h_{b,\mathcal D}\) fitted on training data \(\mathcal D\), we define the \emph{readability} of \(S\) from \(Z\) as the expected test error,
\begin{equation}
\mathcal R_b(S\mid Z)
=\E_{\mathcal D}\E_{X,S}\big[\ell\big(\widehat h_{b,\mathcal D}(E(X)),S\big)\big],
\label{eq:access-risk}
\end{equation}
where lower error means higher readability. Even before learning, the coordinate space can determine readability: when positive and negative signal polarities are equally probable, no affine function of the time-domain samples predicts the band power \(\|BX\|^2\) of a filter \(B\) better than its mean, whereas an affine readout of the power operator recovers it exactly (Appendix~\ref{app:even}). More generally, \emph{feature-space mismatch} occurs when \(S\) is present in \(X\), yet the same readout decodes \(S\) less accurately from a learned representation \(E(X)\) than from a suitable fixed operator \(O(X)\).

\subsection{Role of the objective and the feature space}
\label{sec:theory}
\label{sec:reward}
Pretraining makes a structure readable only if using that structure lowers the pretraining loss and the learner can access it from its input space within a finite budget. To formalize the first condition, let \(U\) be the visible context, \(T\) the prediction target, \(Q=q(U)\) the baseline features the model already uses, and \(A=a(U)\) an additional structure (such as the band power of visible patches). Under squared loss, incorporating \(A\) reduces the population loss by at most its \emph{reward},
\begin{equation}
\Delta_T(A\mid Q)=\inf_g\E\|T-g(Q)\|^2-\inf_g\E\|T-g(Q,A)\|^2 ,
\label{eq:reward}
\end{equation}
with infima over square-integrable measurable predictors.

\begin{proposition}[Reward of a squared-loss objective]
\label{prop:reward}
For square-integrable \(T\), let \(m_Q=\E[T\mid Q]\),
\(m_{QA}=\E[T\mid Q,A]\), and \(\delta=m_{QA}-m_Q\). Then
\(\Delta_T(A\mid Q)=\E\|\delta\|^2\).
\end{proposition}

Proposition~\ref{prop:reward} has two consequences for EEG pretraining. First, an objective rewards a structure \(A\) only through its effect on the conditional expectation of \(T\) \citep{lee2021}: if the phase of a masked rhythm cannot be predicted from context, the rhythm's power leaves the optimal waveform prediction unchanged, so waveform reconstruction offers no reward for encoding that power, whereas a target that predicts power does (Appendix~\ref{app:reward-proof}). Second, the input feature space constrains how much of the reward a finite model collects and how fast: a model collects only the share \(\rho_{\mathcal S}\in[0,1]\) lying in its reachable subspace \(\mathcal S\), and under fixed-kernel gradient descent, target components along small-eigenvalue directions can remain unlearned within a finite budget (Appendix~\ref{app:access}).

\subsection{Mismatch in released foundation models}
\label{sec:released}
\label{sec:evidence}
We test released models pretrained on waveform patches in three ways.

\begin{figure}[t]
\centering
\includegraphics[width=0.74\linewidth]{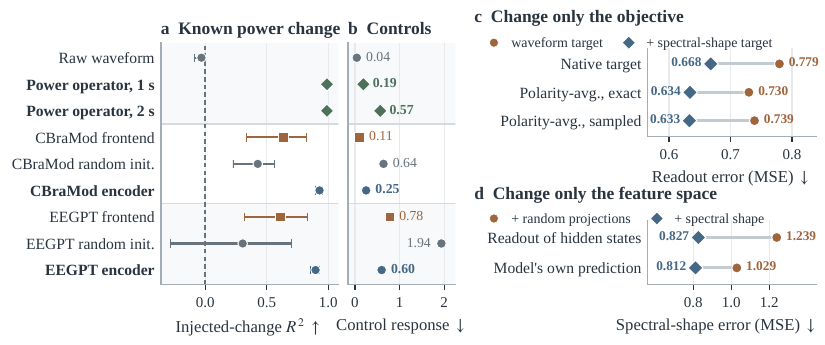}
\caption{\textbf{The feature space and the pretraining objective each change feature readability.} A fixed band-power operator recovers a known power modulation more accurately than released encoders (a, b); a spectral-shape objective (c) or spectral-shape inputs (d) improve spectral readability.}
\label{fig:mismatch}
\label{fig:response}
\label{fig:mechanism}
\end{figure}

\paragraph{Recovering known first- and second-order modulations.}
\looseness=-1
We first test readability where the answer is known: we scale the sensorimotor \(\mu/\beta\) power of 64 motor-imagery recordings by known factors and ask how well a ridge readout fitted on other subjects recovers the injected log-power ratio (Figure~\ref{fig:mismatch}a,b; Appendix~\ref{app:power}). A fixed band-power operator recovers it almost exactly (\(R^2=0.99\)). The patch embeddings of CBraMod and EEGPT, the vectors that the embedding layer computes from short signal segments before any Transformer block, reach an \(R^2\) of about 0.6; pretraining raises their encoders from below 0.5 at random initialization to about 0.9, still significantly below the operator. The feature space thus sets the starting point, and pretraining closes most but not all of the gap.
The gap widens with the order of the structure: when the coupling between two channels changes while each channel's own power spectrum stays fixed, five released encoders reach only 19--65\% of the level of our Relation operator, against 91--94\% on the power test above (Appendix~\ref{app:v2-diagnostics}).

\paragraph{Degradation from patch embeddings to deep encoders.}
\looseness=-1
The encoder can also make structure that its own patch embeddings expose harder to decode: the same readout can score lower on the encoder output than on the patch embeddings. SSVEP is identified by the stimulation frequency, and classical decoders excel at it \citep{nakanishi2018,compass}; yet in four of five released models, the full encoder classifies the stimulation frequency 16 to 22 points worse than its own patch embeddings (Appendix~\ref{app:frontend}). The loss is already present at random initialization and persists after pretraining, so part of it comes with the architecture.
Repeating the comparison across subjects with the official linear probe of EEG-FM-Compass gives the same picture: relative to its patch embeddings, the full encoder is worse on SSVEP in four of five models and better on motor imagery in four (Appendix~\ref{app:frontend-compass}); the deep encoder keeps the structure that motor imagery needs and loses the frequency structure on which SSVEP depends. The lost information is still in the signal: for CBraMod, LaBraM, and LUNA, which lose the most, adding our Frequency view to the encoder's features raises Nakanishi2015 accuracy from 32--73\% to 95\% under the same readout (Appendix~\ref{app:tables}).

\paragraph{Conflict between waveform reconstruction and classification.}
\looseness=-1
A reconstruction objective can also be indifferent to cues on which classification depends. Rotating the Fourier coefficients of all channels by one random phase per frequency preserves all power and cross-spectra and does not raise CBraMod's masked-reconstruction error, yet lowers the SSVEP accuracy of frozen CBraMod and EEGPT under a fixed classifier from 55.6\% to 13.3\% and from 72.0\% to 16.7\% (Appendix~\ref{app:intervention}).
A shortcut can satisfy the objective: in CBraMod's last six blocks, cross-electrode attention lowers masked-reconstruction error by 23.8\%, 96\% of it outside the stimulation frequencies, yet disabling it raises SSVEP accuracy under the official linear probe of EEG-FM-Compass from 44.3\% to 63.3\%, in all nine subjects (Appendix~\ref{app:branch}).
Gradients show this conflict: at CBraMod's checkpoint, the reconstruction gradient agrees with the direction that improves a per-channel band-power readout and opposes the one for cross-channel structure beyond it, and the two oppose each other (cosine \(-0.50\)): an update that helps one structure harms the other (Appendix~\ref{app:gradient}).

\subsection{Controlled ablations of the feature space and the objective}
\label{sec:levers}
Because released models differ in both input space and objective, we varied each factor alone (Figure~\ref{fig:mismatch}c,d). To isolate the input space, we trained two identical masked-prediction models differing only in whether each patch received four explicit spectral-shape coordinates or four random waveform projections; starting from identical error, the spectral-coordinate model reaches a spectral-shape error of 0.81 after 300 updates versus 1.03 for the projections (Appendix~\ref{app:coordinate}). To isolate the objective, we continued pretraining CBraMod for 64 steps with an added spectral-shape target on masked patches; the error of decoding that shape from its hidden states falls from 0.74 to 0.67, whereas continuing with waveform reconstruction alone raises it to 0.78 (Appendices~\ref{app:objective} and~\ref{app:gradient}). Each factor alone thus changes readability, which motivates choosing the two together (Section~\ref{sec:method}).
\section{Operator-preconditioned multi-view pretraining}
\label{sec:method}
\suppressfloats[t]
Operator preconditioning turns the finding of Section~\ref{sec:mismatch} into a modular design.

\begin{figure}[t]
\centering
\capstart
\begingroup
\hypersetup{hidelinks}
\begin{overpic}[width=\linewidth]{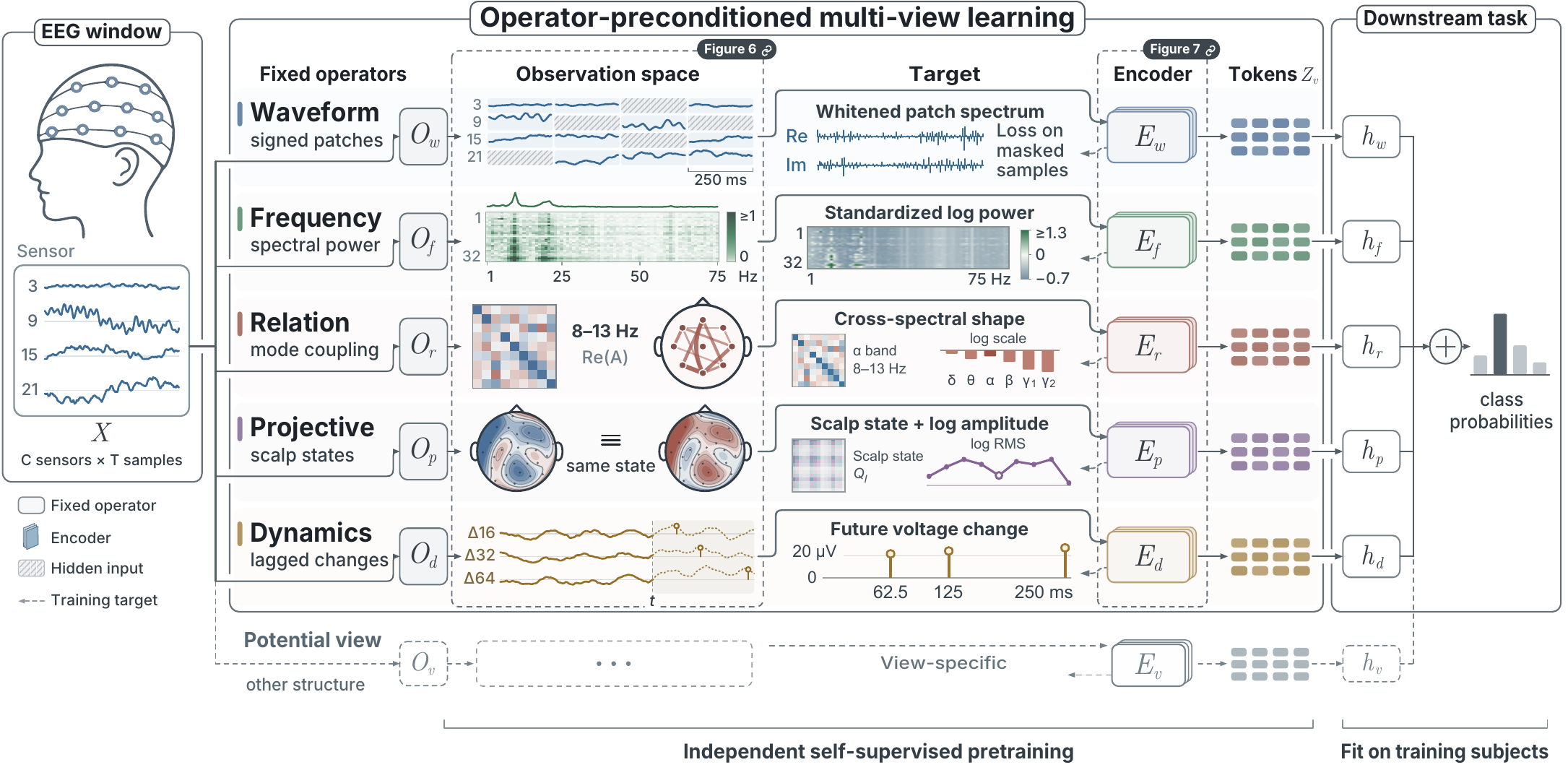}%
  \put(444.9388,453.2757){\hyperref[fig:views]{%
    \phantom{\rule{50.2520\unitlength}{12.6710\unitlength}}}}%
  \put(729.4017,453.2757){\hyperref[fig:native-architecture]{%
    \phantom{\rule{48.7444\unitlength}{12.6710\unitlength}}}}%
\end{overpic}
\endgroup
\caption{\textbf{Each \method{} encoder takes an operator-defined observation (solid arrow). Its prediction head estimates the native target (dashed arrow).}}
\label{fig:overview}
\end{figure}

\subsection{General framework}
\label{sec:framework}
\label{sec:properties}
Our framework consists of three components: a family of fixed operators
\(\{O_v\}_{v\in\mathcal V}\), a dedicated encoder \(E_{\theta_v}\) for each operator, and a lightweight downstream readout \(h_\psi\)
(Figure~\ref{fig:overview}):
\begin{equation}
Z_v=E_{\theta_v}\big(O_v(X)\big),\qquad
\mathcal L_{\mathrm{pre}}=\sum_{v\in\mathcal V}\mathcal L_v(\theta_v),\qquad
\widehat y=h_\psi\big(\{Z_v\}_{v\in\mathcal V}\big).
\label{eq:framework}
\end{equation}
\looseness=-1
Each operator \(O_v\) defines an \emph{observation space}: it specifies what signal properties are measured and which nuisances are factored out, fitting at most normalization statistics once on the pretraining corpus. \(O_v(X)\) retains a structured family of candidate features, not one summary statistic; for example, the sensor-by-1\,Hz log-power grid contains every band power, band ratio, and harmonic sum over any electrode subset as a simple function. The encoder \(E_{\theta_v}\) then learns latent features there. Like a classical preconditioner, \(O_v\) is a fixed coordinate change that makes task-relevant structure easier to learn.

\paragraph{Native objectives.}
To ensure that pretraining rewards structure in the space where the encoder operates, each view's loss \(\mathcal L_v\) is defined over \(O_v(X)\). With \(\mathcal M_v\) the masked or future coordinates (\(\mathcal M_v=\varnothing\) for autoencoding) and \(y_v\) the target on \(O_v(X)\),
\begin{equation}
\mathcal L_v(\theta_v)=\E\,\ell_v\big(f_{\theta_v}\big(O_v(X)_{\setminus\mathcal M_v}\big),\,y_v\big)+\lambda R_v ,
\label{eq:native}
\end{equation}
where \(f_{\theta_v}\) combines \(E_{\theta_v}\) with a prediction head, \(\ell_v\) is a squared or Smooth-L1 loss, and \(R_v\) is a small auxiliary term. By Proposition~\ref{prop:reward}, \(\mathcal L_v\) rewards structures in \(O_v(X)\) that predict \(y_v\): when $\mathcal M_v\neq\varnothing$, masks act on the operator output so targets cannot be copied from visible inputs; when $\mathcal M_v=\varnothing$, $f_{\theta_v}$ reconstructs the full operator output through the encoder. We call \(\mathcal L_v\) \emph{native} because input and target belong to the view's observation space (up to a basis change, as when Waveform reads samples and predicts their whitened spectrum).

\paragraph{Complementary views and invariance trade-offs.}
A \emph{view} is an operator with its native objective and its encoder. Views share no parameters and no loss, so one can be added or replaced without retraining the others; only the readout \(h_\psi\) is refitted. Several views are needed because every invariance costs information: if \(O_v(gX)=O_v(X)\) under a group action \(g\), no readout on \(O_v(X)\) can distinguish classes that differ only along the orbit of \(g\) (Appendix~\ref{app:invariance}). An invariance thus helps the tasks that share its symmetry and can discard cues required by the others \citep{cohen2016,bronstein2021}, whereas the raw waveform retains all information but leaves higher-order structures hard to learn under a finite budget (Section~\ref{sec:mismatch}).

\subsection{\method{}: five views}
\label{sec:views}
\looseness=-1
We instantiate \method{} with five views covering the primary structural families used across standard EEG paradigms: signed temporal morphology, spectral power, cross-sensor coupling, polarity-invariant scalp topographies, and multi-scale temporal dynamics (Appendix~\ref{app:views}). Given a recording \(X\in\R^{C\times T}\) at 256\,Hz, each view applies \(O_v(X)\) and encodes the result with its own attention-based encoder (3.7--5.0\,M parameters).

\paragraph{Waveform.}
Evoked potentials such as the P300 are signed voltage deflections that are linear in the raw samples \citep{luck2014}. The Waveform operator is therefore the identity map on amplitude-calibrated one-second patches, preserving polarity, phase, and linear superpositions. In each window, 25\% of the sensor\(\times\)250\,ms segments are masked at random, and the encoder predicts the whitened, Hann-tapered Fourier spectrum of each patch \(x_{c,n}\) (scored on the masked samples),
\begin{equation}
y_{c,n}=\operatorname{diag}(\sigma)^{-1}\mathcal F\big(w\odot x_{c,n}\big)\in\C^{129},
\label{eq:target-waveform}
\end{equation}
where per-bin scales \(\sigma\), fitted on training data, keep low frequencies from dominating the loss.

\paragraph{Frequency.}
Steady-state responses and rhythmic modulations are characterized by spectral energy at specific physical frequencies \citep{lin2006}. With \(F_{c,b}\) the orthonormal Fourier coefficient of sensor \(c\) at bin \(b\) over 1--4\,s windows, the Frequency operator aggregates bins into 1\,Hz groups:
\begin{equation}
P_{c,b}=\log\!\Big(1+\frac{|F_{c,b}|^2}{s_b^2}\Big),\qquad
r_b=\Big|\frac1C\sum_c\frac{F_{c,b}}{|F_{c,b}|}\Big|,
\label{eq:op-frequency}
\end{equation}
with scales \(s_b\) fitted on training data. This map discards individual sensor phases while retaining cross-sensor phase locking \(r_b\) in the operator output, making every band power and harmonic sum a linear function of \(P\). The encoder processes $P$ via a spectral graph of adjacent frequency groups and harmonics, and reconstructs the standardized log-power grid (or completes a masked 25\% of it).

\paragraph{Relation.}
Coupling between sensors \citep{nolte2004,congedo2017} should not depend on the recording reference or the overall gain. The Relation operator projects \(X\) onto a reference-free contrast basis \(W\) (\(W^{\top}\mathbf 1=0\)) of \(K\) smooth spatial modes around fixed anchors, and splits the Welch cross-spectral density \(S_b\) of \(W^{\top}X\) in each of six bands into a gain-invariant shape and a log-scale:
\begin{equation}
A_b=\log\!\big(S_b/q_b+10^{-3}I\big),\qquad e_b=\log q_b,\qquad
q_b=\operatorname{tr}S_b/K.
\label{eq:op-relation}
\end{equation}
A graph-attention encoder over anchor modes and bands reconstructs \(A_b\) (or completes a masked 25\% of its entries) and predicts \(e_b\) with a separate head.

\paragraph{Projective.}
Microstate analysis describes scalp topographies up to polarity \citep{michel2018}. The Projective operator maps each sample onto spherical harmonics of degrees 1--3, \(a_t=B^{+}x_t\in\R^{15}\), and summarizes each 62.5\,ms token \(I\) by its log amplitude and scatter matrix
\begin{equation}
Q_I=\frac{\sum_{t\in I}\|a_t\|^2\,\vartheta_t\vartheta_t^{\top}}{\sum_{t\in I}\|a_t\|^2},
\qquad \vartheta_t=a_t/\|a_t\|.
\label{eq:op-projective}
\end{equation}
Because \(Q_I(-a)=Q_I(a)\), this removes sign flips, within-token sample order, and spatial detail above degree three; the encoder reconstructs all states and log amplitudes (or a masked 25\%).

\paragraph{Dynamics.}
\looseness=-1
To expose multi-scale dynamics, the Dynamics operator stacks the signal \(x_t\) with eight causal differences \(\Delta_kx_t=x_t-x_{t-k}\) at dyadic lags \(k=1,2,4,\ldots,128\). A causal-attention encoder forecasts the future increments \(x_{t+h}-x_t\) at \(h\in\{16,32,64\}\) samples (62.5--250\,ms ahead).

\section{Experiments}
\label{sec:experiments}
\label{sec:evaluation}
Our experiments ask \emph{(i)} whether each encoder learns its pretraining task (Section~\ref{sec:pretraining}), \emph{(ii)} how performance divides among operator, architecture, and pretraining (Section~\ref{sec:learning}), \emph{(iii)} how the views specialize and complement each other (Section~\ref{sec:coverage}), and \emph{(iv)} how \method{} compares with released models (Section~\ref{sec:results}).

\subsection{Experimental setup}
\label{sec:model}
\label{sec:protocol}

All views are pretrained independently on one schedule (30{,}000 AdamW steps of 32 windows) over 61 public sources (2{,}321\,h), excluding all thirteen EEG-FM-Compass datasets (Appendix~\ref{app:data-v2}). Every view is evaluated in three variants under a shared ridge readout fitted on each fold's training subjects (Appendix~\ref{app:eval})—the pretrained encoder, the same architecture at random initialization, and the parameter-free operator alone—to separate pretraining from architecture and observation space. On every dataset, one rule combines the five pretrained views by averaging their temperature-calibrated class probabilities with \emph{calibrated weights} fitted on each fold's training subjects or with \emph{equal weights} (Appendix~\ref{app:rules}); the same rule over the five operators or five random encoders gives the control models.

We evaluate across all thirteen datasets of EEG-FM-Compass \citep{compass} spanning ten paradigms (Table~\ref{tab:main}; Appendices~\ref{app:eval} and~\ref{app:further}) with balanced accuracy (AUROC on BNCI2014009; 2-way accuracy on Things-EEG2; RMSE and Pearson \(r\) on SEED-VIG) and a paired Wilcoxon signed-rank test (\(p<0.05\)). The five-view model (\emph{Ours}) is evaluated across all four benchmark regimes—frozen probing and end-to-end fine-tuning, across subjects and within subject (fitting the calibrated view weights on each fold's inner validation split when fine-tuned; Table~\ref{tab:v2-ft-rcal}); to test whether pretraining still helps under end-to-end weight updates, Table~\ref{tab:v2-finetune} further compares fine-tuning from pretrained and random initializations. Results are reported without and with \emph{alignment}, following Euclidean alignment (EA) \citep{he2020ea} on each subject's unlabeled trials: fine-tuning aligns the input signal, and frozen evaluation standardizes each feature per subject.

\subsection{Verifying pretraining task learning}
\label{sec:pretraining}

\begin{figure}[tb]
\centering

\includegraphics[width=0.69\linewidth]{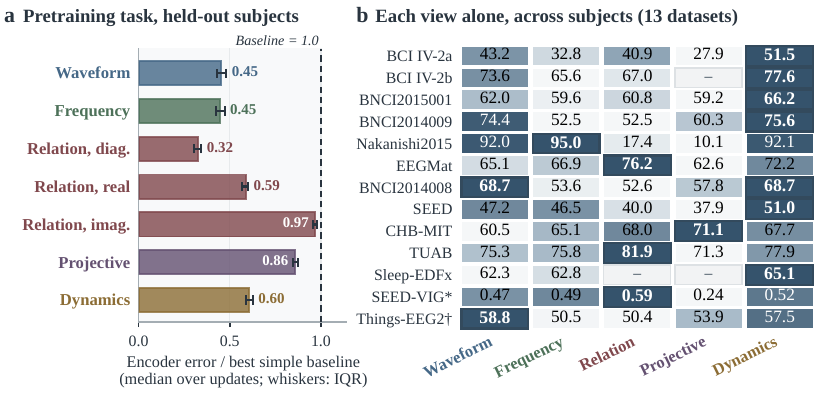}
\caption{\textbf{Every encoder learns its pretraining task beyond the strongest training-free baseline (a), and the five views specialize across all 13 datasets (b).}
(a) Held-out subjects; median error ratio over 64 updates (bars: interquartile range); Frequency, Relation, and Projective in their 25\%-masked variants. (b) Frozen, across subjects (balanced accuracy, \%; \(^{*}\)Pearson \(r\); \(^{\dagger}\)2-way accuracy, \%); bold: leading view on each dataset.}
\label{fig:pretrain-views}
\end{figure}

Before assessing downstream decoding, we verify on held-out subjects that each encoder has learned its pretraining task, by comparing its error on the masked or future coordinates with that of the strongest training-free predictor, such as interpolation, the training mean, or persistence (Figure~\ref{fig:pretrain-views}a; Table~\ref{tab:pretrain-tasks-v2}). Every pretrained encoder is below this baseline and no randomly initialized encoder is, so the predictive ability comes from pretraining, not from the architecture. The test also shows that masks must be scaled to the operator output: spectral, cross-spectral, and topographic operators already summarize a window into dense coordinates, so block masks sized for raw signals hide most local context and leave the encoder little advantage over the baseline (error ratios of 0.77--1.05), whereas masking single units that together cover 25\% of the output lets learning proceed (0.32--0.97). The model uses the autoencoders of these three views; their 25\%-masked variants are also reported.

\begin{table}[t]
\centering\footnotesize

\setlength{\tabcolsep}{4pt}
\caption{\textbf{Most of the performance comes from the operator-defined feature spaces, and pretraining adds a further gain.}}
\label{tab:decomp}
\resizebox{0.81\linewidth}{!}{%
\begin{tabular}{@{}lrrrr@{}}
\toprule
& \multicolumn{2}{c}{With alignment} & \multicolumn{2}{c}{Without alignment} \\
\cmidrule(lr){2-3}\cmidrule(l){4-5}
& Pre.\ \(-\) random & Pre.\ \(-\) operator & Pre.\ \(-\) random & Pre.\ \(-\) operator \\
\midrule
\multicolumn{5}{@{}l}{\emph{Model of five views (percentage metrics, \%)}} \\
Calibrated weights & \(\mathbf{+1.6}\) (\(2\times10^{-7}\)) & \(\mathbf{+2.6}\) (\(4\times10^{-9}\)) & \(\mathbf{+1.5}\) (\(2\times10^{-5}\)) & \(\mathbf{+2.8}\) (\(2\times10^{-8}\)) \\
Equal weights & \(\mathbf{+1.5}\) (\(5\times10^{-7}\)) & \(\mathbf{+1.9}\) (\(1\times10^{-4}\)) & \(\mathbf{+0.6}\) (0.026) & \(\mathbf{+1.9}\) (\(3\times10^{-4}\)) \\
\quad masked versions, calibrated & \(\mathbf{+1.6}\) (\(3\times10^{-7}\)) & \(\mathbf{+2.6}\) (\(5\times10^{-9}\)) & \(\mathbf{+0.9}\) (0.002) & \(\mathbf{+2.2}\) (\(5\times10^{-7}\)) \\
\quad masked versions, equal & \(\mathbf{+1.5}\) (\(2\times10^{-6}\)) & \(\mathbf{+1.8}\) (\(4\times10^{-4}\)) & \(+0.4\) (0.14) & \(\mathbf{+1.8}\) (\(2\times10^{-4}\)) \\
\midrule
\multicolumn{5}{@{}l}{\emph{Single views (percentage metrics, \%; specialized views on specialty paradigms)}} \\
Dynamics & \(\mathbf{+7.3}\) (\(2\times10^{-18}\)) & \(\mathbf{+8.9}\) (\(7\times10^{-15}\)) & \(\mathbf{+5.2}\) (\(8\times10^{-11}\)) & \(\mathbf{+9.9}\) (\(8\times10^{-16}\)) \\
Waveform & \(\mathbf{+4.8}\) (\(4\times10^{-6}\)) & \(\mathbf{+8.3}\) (\(7\times10^{-7}\)) & \(\mathbf{+2.8}\) (\(7\times10^{-4}\)) & \(\mathbf{+8.3}\) (\(8\times10^{-10}\)) \\
Projective & \(\mathbf{+4.2}\) (\(3\times10^{-10}\)) & \(+0.8\) (0.085) & \(\mathbf{+2.7}\) (\(1\times10^{-7}\)) & \(+0.7\) (0.073) \\
Frequency (specialty paradigms) & \(\mathbf{+2.2}\) (\(6\times10^{-5}\)) & \(+0.9\) (0.12) & \(+0.5\) (0.31) & \(-0.9\) (0.27) \\
\quad masked version & \(\mathbf{+2.1}\) (\(3\times10^{-6}\)) & \(\mathbf{+1.5}\) (\(6\times10^{-4}\)) & \(+0.5\) (0.13) & \(-0.5\) (0.77) \\
Relation (specialty paradigms) & \(+0.2\) (0.34) & \(\mathbf{+1.3}\) (0.007) & \(+0.3\) (0.35) & \(+0.8\) (0.30) \\
\quad masked version & \(+0.1\) (0.29) & \(\mathbf{+1.8}\) (0.016) & \(\mathbf{+0.6}\) (0.040) & \(\mathbf{+1.0}\) (0.032) \\
All views, matched paradigms & \(\mathbf{+4.6}\) (\(1\times10^{-30}\)) & \(\mathbf{+3.9}\) (\(3\times10^{-15}\)) & \(\mathbf{+3.0}\) (\(6\times10^{-18}\)) & \(\mathbf{+4.0}\) (\(1\times10^{-16}\)) \\
All views, mismatched paradigms & \(\mathbf{-1.7}\) (\(1\times10^{-7}\)) & \(+2.8\) (0.52) & \(\mathbf{-1.2}\) (\(5\times10^{-5}\)) & \(+2.5\) (0.42) \\
\midrule
\multicolumn{5}{@{}l}{\emph{Vigilance regression on SEED-VIG (21 subjects, non-\% units; Appendix~\ref{app:further})}} \\
Five-view model, Pearson \(r\) (\(\uparrow\)) & \(\mathbf{+0.04}\) (0.008) & \(\mathbf{+0.04}\) (0.046) & \(\mathbf{+0.03}\) (0.022) & \(+0.07\) (0.089) \\
Five-view model, RMSE (\(\downarrow\)) & \(\mathbf{-0.008}\) (0.004) & \(\mathbf{-0.008}\) (0.007) & \(+0.009\) (0.46) & \(-0.023\) (0.88) \\
\bottomrule
\end{tabular}}

\smallskip
{\footnotesize\raggedright Frozen encoders, ridge readout; paired Wilcoxon \(p\) in parentheses. Five-view and general-purpose views (Dynamics, Waveform, Projective) are pooled over all held-out evaluation units of the percentage-metric datasets: 161 units across 12 datasets without alignment (151 for Relation, 142 for Projective) and 151 units across 11 datasets with per-subject standardization (141 for Relation, 132 for Projective; TUAB is N/A\dag). Specialized summary views are evaluated on their a-priori specialty paradigms (spectral/seizure/sleep tasks for Frequency; inter-channel coupling/clinical tasks for Relation; if pooled across all paradigms including mismatched phase/sign-locked ERPs and corpus-range-compressed tasks, Frequency is \(-0.9\)/\(-0.7\) and Relation is \(-0.4\)/\(-0.3\); Section~\ref{sec:learning} and Appendix~\ref{app:v2-diagnostics}). Masked: Frequency, Relation, and Projective reconstruct a hidden 25\% of the operator output (Tables~\ref{tab:v2-subjstd}--\ref{tab:v2-three-views}).\par}
\end{table}

\subsection{Disentangling operator, architecture, and pretraining contributions}
\label{sec:learning}
\label{sec:why}
\label{app:learning}
\begin{table}[t]
\centering\small

\setlength{\tabcolsep}{5.6pt}\renewcommand{\arraystretch}{0.72}
\caption{\textbf{\method{} against released encoders and published results across all thirteen benchmark datasets} (balanced accuracy, \%; \(^{a}\)AUROC; \(^{b}\)2-way accuracy, \%; \(^{c}\)RMSE \(\downarrow\) and Pearson \(r\) \(\uparrow\)).}
\label{tab:main}
\resizebox{\linewidth}{!}{%
\begin{tabular}{@{}l@{\hspace{5pt}} cccc@{\hspace{8pt}} ccc@{\hspace{8pt}} ccc@{\hspace{8pt}} ccc@{}}
\toprule
& \multicolumn{4}{c}{Across subjects, frozen}
& \multicolumn{3}{c}{Across subjects, fine-tuned}
& \multicolumn{3}{c}{Within subject, frozen}
& \multicolumn{3}{c}{Within subject, fine-tuned} \\
\cmidrule(lr){2-5}\cmidrule(lr){6-8}\cmidrule(lr){9-11}\cmidrule(l){12-14}
\emph{No alignment} & Ours & Best released & Diff. & FM & Ours & FM & Trad. & Ours & Best released & FM & Ours & FM & Trad. \\
\midrule
BCI IV-2a & \textbf{51.6} & 50.5 (ST\ddag) & \(+1.1\) (0.57) & 48.2 & \textbf{56.4} & 53.0 & 38.2 & \textbf{56.5} & 52.3 (ST\ddag) & 49.8 & 53.9 & 50.3 & \textbf{60.6} \\
BCI IV-2b & \textbf{78.0} & 71.90 (EP) & \(+6.1\) (0.20) & 75.6 & \textbf{77.8} & \textbf{77.7} & 73.2 & \textbf{79.2} & 68.9 (CB) & 76.7 & 74.4 & 77.4 & \textbf{79.2} \\
BNCI2015001 & \textbf{64.6} & \textbf{64.8} (EP) & \(-0.2\) (1.0) & 63.4 & \textbf{67.0} & 64.1 & 56.4 & \textbf{72.9} & 71.4 (ST) & 67.8 & 71.8 & 70.3 & \textbf{75.9} \\
BNCI2014009 & \textbf{86.1}\(^{a}\) & 85.41\(^{a}\) (ST) & \(+0.7\) (0.23) & 74.1 & \textbf{86.1}\(^{a}\) & 77.3 & 65.1 & 67.5\(^{a}\) & \textbf{75.2}\(^{a}\) (ST) & 65.8 & \textbf{67.5}\(^{a}\) & 65.5 & 54.5 \\
Nakanishi2015 & \textbf{95.8} & 94.81 (EP) & \(+1.0\) (1.0) & 85.5 & \textbf{96.5} & 92.9 & 94.1 & \textbf{100.0} & 99.1 (EP) & 78.2 & 95.7 & 85.9 & \textbf{98.8} \\
EEGMat & \textbf{77.4} & 74.8 (ST) & \(+2.6\) (0.39) & 68.6 & \textbf{82.2} & 72.6 & 67.4 & 91.2 & \textbf{92.6} (ST) & 77.1 & \textbf{95.6} & 86.1 & \textbf{95.6} \\
BNCI2014008 & \textbf{69.2} & 68.6 (ST) & \(+0.6\) (0.55) & 67.1 & 61.4 & \textbf{69.9} & 58.7 & 58.5 & \textbf{62.7} (ST) & 61.5 & 55.1 & \textbf{61.6} & 56.6 \\
SEED & 50.8 & \textbf{54.5} (ST) & \(-3.7\) (0.030) & 52.5\ddag & 46.8 & \textbf{53.6} & 48.9 & 57.3 & \textbf{60.7} (ST) & 52.3 & \textbf{58.5} & 55.9 & 53.4 \\
CHB-MIT\(^{*}\) & 71.1 & 67.5 (CB) & \(\mathbf{+3.6}\) (0.045) & \textbf{75.2} & \textbf{89.7} & 78.1 & 69.1 & 73.1 & 72.3 (CB) & \textbf{87.8} & 87.4 & \textbf{88.5} & 77.7 \\
TUAB & \textbf{82.3} & 80.5 (EP) & \(\mathbf{+1.7}\) (0.002) & 79.6\ddag & 80.5 & \textbf{81.9}\ddag & 66.0 & N/A\dag & N/A\dag & N/A\dag & N/A\dag & N/A\dag & N/A\dag \\
Sleep-EDFx & \textbf{66.5} & 64.1 (CB) & \(\mathbf{+2.4}\) (0.002) & 62.7 & 69.2 & \textbf{72.3} & 51.8 & 50.9 & 50.0 (CB) & \textbf{59.2} & \textbf{71.1} & 66.0 & 59.0 \\
Things-EEG2 & 58.1\(^{b}\) & 60.1\(^{b}\) (ST) & \(-2.0\) (0.002) & \textbf{75.8}\(^{b}\) & 61.7\(^{b}\) & \textbf{80.3}\(^{b}\) & n/r & 60.6\(^{b}\) & 63.6\(^{b}\) (ST) & \textbf{80.1}\(^{b}\) & 74.7\(^{b}\) & \textbf{86.1}\(^{b}\) & n/r \\
SEED-VIG, RMSE & 0.232\(^{c}\) & \textbf{0.226}\(^{c}\) (ST) & \(+0.006\) (0.76) & 0.233\(^{c}\) & \textbf{0.212}\(^{c}\) & 0.228\(^{c}\) & 0.249\(^{c}\) & \textbf{0.129}\(^{c}\) & 0.158\(^{c}\) (ST) & 0.194\(^{c}\) & \textbf{0.170}\(^{c}\) & \textbf{0.168}\(^{c}\) & 0.176\(^{c}\) \\
SEED-VIG, \(r\) & \textbf{0.57}\(^{c}\) & 0.55\(^{c}\) (EP) & \(+0.02\) (0.16) & n/r & \textbf{0.65}\(^{c}\) & n/r & n/r & \textbf{0.75}\(^{c}\) & 0.66\(^{c}\) (ST) & n/r & \textbf{0.56}\(^{c}\) & n/r & n/r \\
\midrule
\emph{Alignment} & Ours & Best released & Diff. & FM & Ours & FM & & Ours & Best released & FM & Ours & FM & \\
\midrule
BCI IV-2a & \textbf{61.7} & 58.4 (ST\ddag) & \(+3.2\) (0.059) & 50.5\(^{\mathrm{M}}\) & \textbf{61.8} & 54.2\(^{\mathrm{M}}\) & & \textbf{56.5} & 52.3 (ST\ddag) & 51.9\(^{\mathrm{M}}\) & 61.2 & \textbf{63.3}\(^{\mathrm{M}}\) & \\
BCI IV-2b & \textbf{80.7} & 71.88 (EP) & \(\mathbf{+8.8}\) (0.039) & 79.4\(^{\mathrm{M}}\) & \textbf{81.0} & 78.4\(^{\mathrm{M}}\) & & \textbf{79.2} & 68.9 (CB) & 76.8\(^{\mathrm{M}}\) & 80.3 & \textbf{81.1}\(^{\mathrm{M}}\) & \\
BNCI2015001 & 75.7 & \textbf{76.6} (ST) & \(-0.9\) (0.44) & 72.3\(^{\mathrm{M}}\) & \textbf{73.2} & 69.6\(^{\mathrm{M}}\) & & \textbf{72.9} & 71.4 (ST) & \textbf{73.4}\(^{\mathrm{M}}\) & 75.1 & \textbf{80.8}\(^{\mathrm{M}}\) & \\
BNCI2014009 & \textbf{86.3}\(^{a}\) & 85.43\(^{a}\) (ST) & \(+0.9\) (0.16) & 66.5\(^{\mathrm{E}}\) & \textbf{86.6}\(^{a}\) & 62.8\(^{\mathrm{E}}\) & & 67.5\(^{a}\) & \textbf{75.2}\(^{a}\) (ST) & 53.2\(^{\mathrm{E}}\) & \textbf{80.6}\(^{a}\) & 52.0\(^{\mathrm{E}}\) & \\
Nakanishi2015 & \textbf{96.8} & 94.94 (EP) & \(+1.9\) (0.81) & 85.5\(^{\mathrm{E}}\) & \textbf{96.5} & 88.3\(^{\mathrm{E}}\) & & \textbf{100.0} & 99.1 (EP) & 77.8\(^{\mathrm{E}}\) & \textbf{99.7} & 75.7\(^{\mathrm{E}}\) & \\
EEGMat & \textbf{84.4} & 81.0 (ST) & \(+3.4\) (0.091) & 59.4\(^{\mathrm{E}}\) & \textbf{93.3} & 58.0\(^{\mathrm{E}}\) & & 91.2 & \textbf{92.6} (ST) & 67.1\(^{\mathrm{E}}\) & \textbf{99.0} & 65.6\(^{\mathrm{E}}\) & \\
BNCI2014008 & \textbf{69.3} & 68.5 (ST) & \(+0.8\) (0.46) & 57.3\(^{\mathrm{E}}\) & \textbf{62.4} & 58.2\(^{\mathrm{E}}\) & & 58.5 & \textbf{62.7} (ST) & 51.3\(^{\mathrm{E}}\) & \textbf{57.0} & 51.9\(^{\mathrm{E}}\) & \\
SEED & \textbf{58.4} & \textbf{58.7} (ST) & \(-0.3\) (0.85) & 50.0\ddag\(^{\mathrm{E}}\) & 48.1 & \textbf{48.7}\ddag\(^{\mathrm{E}}\) & & 57.3 & \textbf{60.7} (ST) & 42.9\ddag\(^{\mathrm{E}}\) & \textbf{58.1} & 40.5\ddag\(^{\mathrm{E}}\) & \\
CHB-MIT\(^{*}\) & \textbf{71.7} & \textbf{71.4} (CB) & \(+0.3\) (0.86) & 70.9\(^{\mathrm{E}}\) & \textbf{88.8} & 66.9\(^{\mathrm{E}}\) & & \textbf{73.1} & 72.3 (CB) & 66.7\(^{\mathrm{E}}\) & \textbf{85.6} & 63.7\(^{\mathrm{E}}\) & \\
TUAB & N/A\dag & N/A\dag & N/A\dag & n/r & N/A\dag & n/r & & N/A\dag & N/A\dag & N/A\dag & N/A\dag & N/A\dag & \\
Sleep-EDFx & \textbf{67.8} & 65.9 (EM) & \(\mathbf{+1.9}\) (0.002) & 55.7\(^{\mathrm{E}}\) & \textbf{68.5} & 62.9\(^{\mathrm{E}}\) & & 50.9 & 50.0 (CB) & \textbf{54.7}\(^{\mathrm{E}}\) & \textbf{68.5} & 56.4\(^{\mathrm{E}}\) & \\
Things-EEG2 & 58.3\(^{b}\) & 60.1\(^{b}\) (ST) & \(-1.8\) (0.006) & \textbf{66.4}\(^{b,\mathrm{E}}\) & 62.9\(^{b}\) & \textbf{74.9}\(^{b,\mathrm{E}}\) & & 60.6\(^{b}\) & \textbf{63.6}\(^{b}\) (ST) & 61.4\(^{b,\mathrm{E}}\) & \textbf{76.3}\(^{b}\) & 64.4\(^{b,\mathrm{E}}\) & \\
SEED-VIG, RMSE & \textbf{0.210}\(^{c}\) & 0.216\(^{c}\) (ST) & \(-0.005\) (0.096) & 0.234\(^{c,\mathrm{E}}\) & \textbf{0.242}\(^{c}\) & \textbf{0.240}\(^{c,\mathrm{E}}\) & & \textbf{0.129}\(^{c}\) & 0.158\(^{c}\) (ST) & 0.210\(^{c,\mathrm{E}}\) & \textbf{0.177}\(^{c}\) & 0.199\(^{c,\mathrm{E}}\) & \\
SEED-VIG, \(r\) & \textbf{0.60}\(^{c}\) & 0.58\(^{c}\) (EP) & \(+0.02\) (0.41) & n/r & \textbf{0.67}\(^{c}\) & n/r & & \textbf{0.75}\(^{c}\) & 0.66\(^{c}\) (ST) & n/r & \textbf{0.52}\(^{c}\) & n/r & \\
\bottomrule
\end{tabular}}

\smallskip
{\footnotesize\raggedright Ours: five-view \method{} under calibrated readout fusion (frozen probing or five-view fine-tuning, Table~\ref{tab:v2-ft-rcal}). Best
released: top-scoring released encoder under the same ridge readout (CB: CBraMod, EM: EEGMamba, EP: EEGPT, ST: ST-EEGFormer; Tables~\ref{tab:v2-within}, \ref{tab:v2-released}, and~\ref{tab:v2-three}). Diff.: ours minus best released (Wilcoxon \(p\)). Bold: best score in each of the four regime blocks (differences below 0.5 points or 0.005 RMSE counted as ties; bold in \emph{Diff.}: \(p<0.05\)). FM, Trad.: best of
twelve models and scratch decoder in
EEG-FM-Compass (\(^{\mathrm{E}}\)EEGPT, \(^{\mathrm{M}}\)MIRepNet; n/r: not reported by the benchmark, which omits Trad.\ under alignment; single-branch Dynamics fine-tuning from pretrained vs.\ random initialization is in Table~\ref{tab:v2-finetune}). \dag: 95\% of TUAB windows have one label per patient, so per-patient centering removes the linear diagnostic signal and within-subject splits are undefined (Appendix~\ref{app:further}). \ddag: pretraining corpus
includes the dataset; without \ddag{} the best encoder on BCI~IV-2a is
CBraMod (49.5, \(+2.1\), \(p=0.94\); aligned 54.7, \(+6.9\),
\(p=0.008\); within subject 44.8, \(p=0.004\)), and on TUAB is BrainOmni-Base (79.3 frozen, 80.5 fine-tuned).
\(^{*}\)29{,}841 windows; EEGPT and ST-EEGFormer omit its bipolar montage.\par}
\end{table}

\looseness=-1
The three variants separate the contributions of the operator-defined feature spaces, the encoder architectures, and pretraining (Table~\ref{tab:decomp}; per dataset in Tables~\ref{tab:v2-ridge}--\ref{tab:v2-subjstd} and~\ref{tab:v2-three}--\ref{tab:v2-three-views}). Most performance comes from the feature spaces: the operators already expose much of the task-relevant structure, making a random encoder on top of them a strong baseline \citep{saxe2011}, and adding the five operators or five random encoders to the pretrained model does not change its scores significantly (Appendix~\ref{app:fusionrule}). Pretraining adds a significant further gain under both calibrated and equal weights, with and without alignment. Across single views, Dynamics, Waveform, and Projective learn general-purpose temporal and topographic features from time-resolved coordinates, whereas Frequency and Relation enforce strong phase and sign invariances (CKA \(0.92\text{--}0.93\) with their operators, Appendix~\ref{app:trajectories}) that specialize them to spectral and inter-channel coupling paradigms.

\looseness=-1
Proposition~\ref{prop:reward} explains why such specialized views should be evaluated on their specialty paradigms rather than by an unweighted all-paradigm average: a pretext objective amplifies the structure it rewards, helping paradigms that rely on that structure (\(+4.6\) points across matched pairs, \(p=1\times10^{-30}\); \(+3.0\), \(p=6\times10^{-18}\) without alignment) while acting as task-irrelevant noise on mismatched ones (\(-1.7\) points, \(p=1\times10^{-7}\); \(-1.2\), \(p=5\times10^{-5}\) without alignment). Within their specialty paradigms, both Frequency and Relation achieve consistent positive pretraining gains on EEG-FM-Compass (Table~\ref{tab:decomp}) and across independent external datasets outside EEG-FM-Compass (Appendix~\ref{app:v2-diagnostics}). Unweighted all-dataset averaging or equal-weight fusion dilutes in-paradigm signal with out-of-paradigm noise, motivating multi-view complementarity and calibrated weighting (\emph{R-cal}), alongside per-subject alignment and unsketched spectral readouts (Section~\ref{sec:protocol}; Appendices~\ref{app:tables} and~\ref{app:v2-diagnostics}).

\looseness=-1
Across three linear readouts and widths from 512 to 32{,}768, the sign of the pretraining gain stays stable in most view--dataset pairs (Appendix~\ref{app:tables}); the evaluation regime matters more. Comparing the fine-tuned Dynamics encoder against its random initialization tests when task supervision can replace pretraining (Table~\ref{tab:v2-finetune}): 20-epoch full fine-tuning across all training subjects equalizes the two initializations (as does a ridge readout fitted on target-subject trials on low-trial tasks, Table~\ref{tab:v2-within}), whereas when target-domain supervision is absent or scarce—in frozen transfer, within-subject fine-tuning (\(+10.1\) to \(+14.4\) points pooled, \(p\le7\times10^{-9}\)), and 10\%-subject cross-subject fine-tuning—pretraining remains ahead, and five-view fine-tuning adds up to \(+19.3\) points (Tables~\ref{tab:main} and~\ref{tab:v2-ft-rcal}).

\subsection{Specialization and complementarity of the five views}
\label{sec:coverage}
\label{sec:understanding}

\looseness=-1
Section~\ref{sec:framework} argues that every invariance costs information, so no single observation space should suit all paradigms. Evaluating each view alone confirms this (Figure~\ref{fig:pretrain-views}b; Table~\ref{tab:v2-ridge}): none leads on every dataset. The Frequency view leads on steady-state responses, which are identified by the stimulation frequency, Relation on mental arithmetic, Projective on seizure detection, and Dynamics on motor imagery and emotion recognition. The observation spaces thus retain different cues, and the combination rule fits the view weights on the training subjects to fuse this complementary information across views.

\looseness=-1
The benefit of combining views comes from the complementary information that their different observation spaces provide, not from more models or more training (Table~\ref{tab:v2-compute}). More models alone do not help: five randomly initialized copies of the Waveform view are no better than a single copy, whereas five different randomly initialized views are significantly higher than the copies on five of nine datasets. At an equal total number of pretraining updates, the five views are significantly higher than one Waveform encoder and comparable to one Dynamics encoder, the strongest single view, and training the Waveform encoder longer does not raise it. Placing an operator at the input also differs from using it as a target: a raw-signal encoder trained to predict the output of the Frequency operator behaves like the Waveform view, not like the Frequency view (Appendix~\ref{app:further}). Finally, because the views share no parameters, the competition observed within a shared encoder in Section~\ref{sec:released}, where an update that helps one structure harms another, cannot arise; supervised multimodal learning reports the same effect, with joint training leaving the features of each modality under-trained \citep{wang2020multimodal,du2023unimodal}.

\subsection{Comparison with released foundation models}
\label{sec:results}
\label{sec:fusion}
\label{sec:downstream}

\looseness=-1
Because published benchmark scores depend on both the classification head and the pretrained model, we evaluate the frozen encoders of twelve released models (thirteen encoders) under our exact ridge readout (Appendix~\ref{app:eval}). Three findings emerge (Tables~\ref{tab:main}, \ref{tab:v2-counts}, and~\ref{tab:v2-three}). First, no released encoder leads on every paradigm: the best encoder varies across datasets among ST-EEGFormer, EEGPT, CBraMod, and EEGMamba, whereas one \method{} model leads or ties the best released encoder on 11 of 13 datasets without alignment and 11 of 12 with alignment, as different views serve different paradigms (Section~\ref{sec:coverage}). Second, on the largest clinical and sleep cohorts, \method{} significantly beats all 13/13 evaluated encoders on TUAB and all 5/5 applicable encoders on Sleep-EDFx, while beating 12/13 encoders on Things-EEG2 and all 13/13 aligned encoders on SEED-VIG. Third, without learning, \method{}'s operators alone outperform most released encoders, showing that much of the gap among frozen encoders stems from the feature space.

\looseness=-1
A single view can also supply structure that a released encoder lacks. Combining one view with one released encoder by the same rule across 35 pre-specified pairs (five encoders, paired with Frequency on SSVEP and with Frequency or Dynamics on the three motor-imagery datasets) improves 11 of 35 cases significantly and worsens none (Appendix~\ref{app:tables}). On SSVEP, adding the Frequency view raises CBraMod, LaBraM, and LUNA from 32--73\% to 95\%, although these models already use spectral inputs or targets: using spectral cues in the input or objective does not ensure that they stay readable at the output.

\looseness=-1
Scores also depend on the readout: ridge yields higher scores than EEG-FM-Compass's linear probe for most released models, except under heavy class imbalance on CHB-MIT (about one-tenth seizure windows), where CBraMod's tuned head scores higher at nearly identical AUROC (a threshold rather than representation difference). Under the benchmark's aligned linear probe, both fixed schemes lead the best published aligned model in nine-dataset mean (71.4\% and 69.4\% vs.\ 65.8\%; Table~\ref{tab:v2-vote}), and pretraining takes fewer GPU-hours than any compared model reporting training time (Appendix~\ref{app:cost}).

\FloatBarrier
\section{Conclusion}
\label{sec:conclusion}
\label{sec:discussion}

\looseness=-1
Progress in EEG foundation models has come mainly from data, architectures, and objectives, while the space in which a model learns has been taken as given. We argue that this space is a design decision of equal weight: what a pretrained model offers is limited less by the information in a recording than by which structures its objective rewards and its input space places within reach of a finite learner, and more data does not change what an objective rewards. Operator preconditioning divides the labor between prior knowledge and learning: prior knowledge decides where to look, by fixing an observation space and its invariances, and learning determines what is found there. Classical signal processing and representation learning are therefore complementary: decades of electrophysiology have identified coordinates in which neural structure is simple, and a foundation model can learn in them instead of rediscovering them.

\looseness=-1
Two lessons follow. First, a pretrained encoder should be reported beside its parameter-free operator and a matched random encoder to separate what was learned from what the feature space provides: in \method{}, the feature space accounts for most performance, and where an operator already approaches the performance limit of a task, further pretraining gains face diminishing marginal returns. Second, because every invariance serves tasks that share its symmetry while removing cues other tasks need, a foundation model can be a set of views, each trained and verified on its own and extended one structure at a time.

\paragraph{Limitations.}
\looseness=-1
Every view needs its own pretraining objective (targets, masks, and time scales), designed and tuned separately, and performance depends closely on them. Five parallel branches give \method{} higher inference latency than compact single-branch encoders (2.20\,ms per window at batch 32 on an RTX~5090, below ST-EEGFormer at 3.49\,ms; Appendix~\ref{app:cost}). The present implementation does not yet adapt across subjects as well as we expected: pretraining amplifies differences between subjects, and its full gain appears only after per-subject alignment (Section~\ref{sec:learning}). Finally, the views are fused only at the readout; we are actively investigating feature fusion and post-training as future work.

\section*{AI use statement}
Large language models were used throughout this work. Coding agents based on
Claude (Anthropic) and GPT (OpenAI) models implemented the operators,
encoders and evaluation code and ran the experiments under the authors'
direction, and Claude drafted and revised the text. The authors set the
research questions, made the design decisions and take full responsibility
for the content.

\section*{Ethics statement}
This work uses only publicly released EEG recordings; we collected no new
data and ran no experiments with participants. Each dataset was released by
its original authors for research, and we used the recordings under their
license and data-use terms (Appendix~\ref{app:data}), without attempting to
identify any participant. Models that decode EEG can reveal information about
a person's state, so applying them to new recordings should require that
person's informed consent.

\section*{Reproducibility statement}
Appendix~\ref{app:views} specifies every operator, encoder, target, mask and
auxiliary term; Appendix~\ref{app:data} details the pretraining corpus and
optimization, including the exact checkpoints, data sources, subject splits, sampling
weights, and training schedule underlying every reported result; Appendix~\ref{app:eval} documents the evaluation protocol, dataset preparation, and all
departures from EEG-FM-Compass; Appendix~\ref{app:rules} specifies the multi-view combination rules; Appendix~\ref{app:tables} reports complete per-view and control tables;
and Appendix~\ref{app:cost} documents computational costs and evaluation-data exposure across all compared
models. Source code, dataset preparation scripts, and checkpoint provenance records
are publicly available at \url{https://github.com/RedForestLonvor/OpView}, and
pretrained encoder weights will be released on Hugging Face Hub.

\bibliography{references}
\bibliographystyle{iclr2027_conference}

\appendix
\FloatBarrier

\section{Proofs}
\label{app:proofs}
This appendix proves the statements used in Sections~\ref{sec:mismatch}
and~\ref{sec:method}. Throughout, \(U\) is the visible context of a
prediction problem, \(T\in\R^d\) its target with finite second moment,
\(Q=q(U)\) a simpler statistic of the context and \(A=a(U)\) a structural
statistic, and \(\|h\|_2^2=\E\|h(U)\|^2\). The statements concern the
population squared loss and explain the direction of effects; the scores of
finite classifiers are measured in the experiments.

\subsection{Linear readout of an even structure}
\label{app:even}
Section~\ref{sec:access} uses band power to show that the feature space alone
can decide readability. Suppose \(X\overset{d}{=}-X\), \(a(X)=a(-X)\), and
\(X\) and \(a(X)\) have finite second moments. Symmetry gives \(\E X=0\) and
\(\E[Xa(X)]=-\E[Xa(X)]=0\), so for any affine predictor \(w^\top X+c\),
\[
\E\big(a(X)-w^\top X-c\big)^2=\operatorname{Var}\big(a(X)\big)+\big(c-\E a(X)\big)^2+\E(w^\top X)^2,
\]
which the constant \(\E a(X)\) minimizes. If \(a\) is affine in \(O(X)\), an
affine readout of \(O(X)\) recovers it exactly; the band power \(\|Bx\|^2\) is
such a structure for the operator \(O(x)=\|Bx\|^2\). The statement concerns
the readout class; a nonlinear encoder can compute the power, and whether
pretraining leads it to do so is the subject of Section~\ref{sec:theory}.

\subsection{Proposition~\ref{prop:reward}: reward of a squared-loss objective}
\label{app:reward-proof}
For \(V=Q\) or \(V=(Q,A)\), orthogonal projection in \(L^2\) gives
\(\E\|T-g(V)\|^2=\E\|T-\E[T\mid V]\|^2+\E\|\E[T\mid V]-g(V)\|^2\), so the
optimal expected loss given \(V\) is \(\E\|T-\E[T\mid V]\|^2\). The two
information sets are nested, and subtracting the two optimal losses gives
\(\E\|m_{QA}-m_Q\|^2=\E\|\delta\|^2\).

The reward also sets the gradient. If a predictor \(f_\theta=m_Q\) is
differentiable along a direction \(v\) in \(L^2\) and
\(h_v=D_vf_\theta\) is measurable in \((Q,A)\), the directional derivative of
\(L=\tfrac12\E\|f_\theta-T\|^2\) is \(\E\langle h_v,m_Q-T\rangle\); because
\(h_v\) is measurable in \((Q,A)\), \(T\) can be replaced by \(m_{QA}\),
which gives \(D_vL=-\E\langle h_v,\delta\rangle\). Since
\(\E[\delta\mid Q]=0\), only the part of \(h_v\) not explained by \(Q\)
contributes, and the Cauchy--Schwarz inequality gives
\(|D_vL|\le\big(\E\|h_v-\E[h_v\mid Q]\|^2\,\Delta_T(A\mid Q)\big)^{1/2}\).
\(\square\)

Both conditions of this gradient statement are needed, as two examples show. With
independent symmetric signs \(A,W\), \(U=(A,W)\), constant \(Q\) and
\(T=W\), the reward of \(A\) is zero, yet \(f_\theta=\theta W\) has
derivative \(-1\) at zero, because the direction uses context outside
\((Q,A)\). Conversely, \(T=A\) and \(f_\theta=\theta^2A\) give a positive
reward and a zero derivative at initialization. The reward measures what the
population offers, and the derivative measures what an optimizer can reach.

\paragraph{A waveform target does not reward predictable power.}
The first consequence in Section~\ref{sec:theory} follows from a simple
model of an ongoing rhythm. Suppose a latent state \(Z\) controls a future
segment \(X'\) with \(\E[X'\mid U,Z]=0\) and
\(\E[X'X'^{\top}\mid U,Z]=\Sigma(Z)\). The optimal waveform prediction is
\(\E[X'\mid U]=0\) whatever the context, so a waveform target offers no
reward for any statistic of \(U\). A second-order target \(X'X'^{\top}\) has
optimal prediction \(\E[\Sigma(Z)\mid U]\), and its reward for \(A\) beyond
\(Q\) is \(\E\|\E[\Sigma(Z)\mid Q,A]-\E[\Sigma(Z)\mid Q]\|_F^2\), positive
whenever the context predicts the power. This describes a rhythm whose phase
is unpredictable and whose power is predictable.

The ablation of Appendix~\ref{app:objective} varies this reward directly.
Multiplying the Fourier vector \(C_k\) of a target by an independent
unit-modulus \(\eta_k\) with mean \(\kappa\), shared across channels, gives
\(\Delta_{\eta C}(A\mid Q)=|\kappa|^2\Delta_C(A\mid Q)\) and leaves power and
same-frequency cross-spectra unchanged. For a whole-patch polarity
\(\eta\in\{-1,1\}\) the sign-averaged loss is
\begin{equation}
\E_\eta\|f-\eta x\|^2=\|f-\kappa x\|^2+(1-\kappa^2)\|x\|^2,
\label{eq:rb}
\end{equation}
so at \(\kappa=0\) the waveform target only shrinks its prediction, while a
second-order target keeps rewarding predictable structure.

\subsection{Reward a model can collect, and learning speed}
\label{app:access}
The second consequence in Section~\ref{sec:theory} concerns how much of the
reward a model can collect. Let \(\mathcal S\subset L^2(Q,A;\R^d)\) be a
closed subspace of realisable directions at \(f=m_Q\), so that the linearized
model class is \(m_Q+\mathcal S\), and let \(R(f)=\E\|T-f\|^2\) and
\(P_{\mathcal S}\) the orthogonal projection onto \(\mathcal S\). For
\(h\in\mathcal S\), the residual \(T-m_{QA}\) is orthogonal to \(h\) and to
\(\delta\), so \(R(m_Q+h)=\E\|T-m_{QA}\|^2+\|\delta-h\|_2^2\). The minimizer
over the closed subspace is \(h=P_{\mathcal S}\delta\), and
\(R(m_Q)-\inf_{h\in\mathcal S}R(m_Q+h)=\|P_{\mathcal S}\delta\|_2^2\); the
projection is a contraction, so the collected share
\(\rho_{\mathcal S}=\|P_{\mathcal S}\delta\|_2^2/\|\delta\|_2^2\) lies in
\([0,1]\). Finally \(-D_hL(m_Q)=\langle h,\delta\rangle\), whose supremum over
the unit ball of \(\mathcal S\) is \(\|P_{\mathcal S}\delta\|_2\). \(\square\)

\begin{figure}[htbp]
\centering
\includegraphics[width=\linewidth]{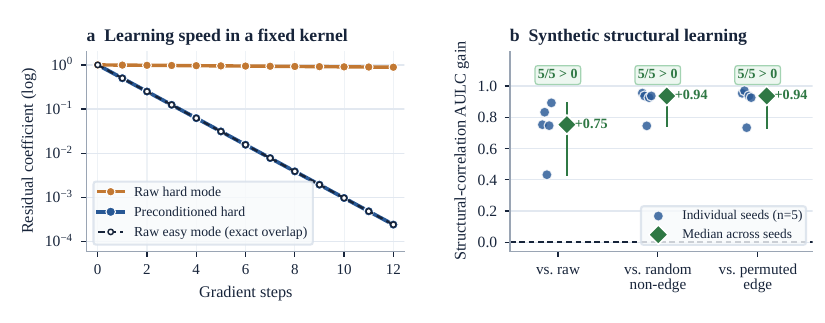}
\caption{\textbf{The feature space sets how fast a fixed target is learned.}
Raising an eigenvalue speeds learning of its direction (A), and making a known
cortical interaction explicit speeds its learning (B).}
\label{fig:coordinate-dynamics}
\end{figure}

The target thus decides \(\Delta_T\), and the feature space and the model
decide \(\mathcal S\) and therefore \(\rho_{\mathcal S}\). The feature space
also sets the speed of learning. Gradient descent on squared loss in a
fixed-kernel model from zero gives \(f^{(t)}-y=-(I-\eta K)^ty\). In the
eigenbasis of \(K\), with step \(\eta\le1/\lambda_{\max}\), the error along
eigendirection \(u_j\) decays as
\begin{equation}
\|f^{(t)}-y\|^2=\sum_jc_j^2(1-\eta\lambda_j)^{2t},\qquad y=\sum_jc_ju_j,
\label{eq:kernel}
\end{equation}
so the part of a target on small-eigenvalue directions can stay unlearned
within a finite budget, and an input representation that raises those
eigenvalues speeds learning with the target unchanged. Figure~\ref{fig:coordinate-dynamics}A
shows this for a two-mode kernel under exact gradient descent with step 0.5,
where the slow mode's eigenvalue is raised from 0.02 to 1.
Figure~\ref{fig:coordinate-dynamics}B repeats the comparison in a constructed
EEG example: predictors of 13{,}776 parameters learn, for 150 updates and
five seeds, a known interaction between adjacent cortical sources under an
fsaverage forward model, given either the interaction itself or, as
controls, raw inputs, a product of non-adjacent sources or an adjacency with
permuted geometry. When two input paths can explain the same target
direction, gradient descent splits the explained part between them in the
ratio of their eigenvalues; giving each view its own objective avoids this
competition.

\subsection{Invariance}
\label{app:invariance}
Section~\ref{sec:framework} argues that every invariance of an operator has a
price. If \(O(gX)=O(X)\) for a nuisance action \(g\), every head on \(O\)
inherits the invariance: its expected loss is unchanged across environments
that differ only by such actions, and labels that differ only along an orbit
of \(g\) receive the same prediction. For a contrast basis with
\(W^{\top}\mathbf 1=0\), a common reference disappears from \(W^{\top}X\); a
common gain multiplies the cross-spectral density and its trace by the same
factor, so the shape \(A_b\) of Equation~\ref{eq:op-relation} is gain
invariant and the scale \(e_b\) carries exactly what the invariance removes.
The raw band power satisfies \(|F_{c,b}(gX)|^2=g^2|F_{c,b}(X)|^2\), so a
contrast of \(\log|F_{c,b}|^2\) whose weights sum to zero is exactly invariant
to a common gain. For the floored power of Equation~\ref{eq:op-frequency},
\(P_{c,b}(gX)=\log[1+g^2(e^{P_{c,b}(X)}-1)]\), and the invariance holds
approximately, where \(|F_{c,b}|^2\gg s_b^2\).

\subsection{A joint head and the best single view}
\label{app:coverage}
Appendix~\ref{app:rules} combines views, and this bound states what a
combination can achieve. Let \(\mathcal R_p(Z)\) be the lowest expected loss
on task \(p\) of a declared head class on \(Z\), and let the joint head class
on \(\mathcal Z=[Z_v]_{v\in\mathcal V}\) contain every single-view head. For
task weights \(\pi_p\ge0\),
\[
\sum_p\pi_p\mathcal R_p(\mathcal Z)\le\sum_p\pi_p\min_v\mathcal R_p(Z_v)
\le\min_v\sum_p\pi_p\mathcal R_p(Z_v).
\]
The first inequality holds because each single-view head is available in the
joint class, the second because the minimum over views can be taken per task;
it is strict whenever no single view attains the minimum on every weighted
task. A fitted head adds its own excess loss over its class optimum, so the
inequality bounds what a readout can reach on infinite data; on finite data
the fitting rule matters, which is why the rules of
Appendix~\ref{app:rules} are fixed in advance.

\FloatBarrier
\section{Released models and controlled studies}
\label{app:frontend}
\label{app:additional}
This appendix gives the setup, full results and limits of each experiment in
Section~\ref{sec:mismatch}.

\subsection{Patch embeddings and complete encoders of released models}
This analysis asks whether pretraining keeps the task information that a
model's own patch embeddings carry (Section~\ref{sec:released}). For five
released models (EEGPT, CBraMod, LaBraM-Base, LUNA-Base, ST-EEGFormer-Base)
we compared the learned patch embeddings \(F\) before the first attention
block with the complete frozen encoder \(H\), each pretrained and at three
random initializations; the patch embeddings are themselves learned. The
datasets are BCI~IV-2a (5{,}184 trials, both sessions), BNCI2015001
(5{,}600), Nakanishi2015 (1{,}620) and ERP CORE P3 (8{,}000), 20
model--dataset pairs in all. Readouts are closed-form ridge, with penalties
chosen on three inner folds inside five subject-disjoint outer folds; means,
scales and projections are fitted on training splits, and model weights are
frozen. Each model is read through its own input pipeline (sampling rate,
scaling and patching), so the analysis compares modules within each model,
with folds and cohorts of its own.

\begin{table}[htbp]
\centering\small
\setlength{\tabcolsep}{4.2pt}
\caption{\textbf{Encoder against patch embeddings, and pretraining gain, for
each released model.} \(H-F\): encoder minus patch
embeddings; gain: pretrained minus random. Bold: 95\% interval excludes
zero; \(^{*}\)the dataset is in the model's pretraining corpus.}
\label{tab:frontend}
\begin{tabular}{@{}lrrrrrrrr@{}}
\toprule
 & \multicolumn{2}{c}{BCI IV-2a} & \multicolumn{2}{c}{BNCI2015001} & \multicolumn{2}{c}{Nakanishi2015} & \multicolumn{2}{c}{ERP CORE P3} \\
\cmidrule(lr){2-3}\cmidrule(lr){4-5}\cmidrule(lr){6-7}\cmidrule(lr){8-9}
Model & \(H-F\) & gain & \(H-F\) & gain & \(H-F\) & gain & \(H-F\) & gain \\
\midrule
EEGPT & \textbf{\(-\)6.7} & \(-\)0.9 & \textbf{\(-\)3.6} & \textbf{\(+\)2.6} & \textbf{\(-\)16.0} & \(+\)1.4 & \textbf{\(-\)4.7} & \textbf{\(+\)1.8} \\
CBraMod & \(-\)1.4 & \textbf{\(+\)8.7} & \(+\)1.2 & \textbf{\(+\)5.4} & \textbf{\(-\)21.9} & \textbf{\(+\)14.3} & \textbf{\(-\)3.2} & \(+\)1.3 \\
LaBraM & \(+\)0.8 & \textbf{\(+\)2.3} & \(+\)1.5 & \textbf{\(+\)2.5} & \textbf{\(-\)21.0} & \(-\)2.8 & \textbf{\(-\)1.9} & \textbf{\(-\)2.5} \\
LUNA & \textbf{\(-\)4.8} & \textbf{\(+\)3.6} & \textbf{\(-\)3.7} & \textbf{\(+\)3.0} & \textbf{\(-\)21.4} & \textbf{\(-\)17.5} & \textbf{\(-\)5.7} & \textbf{\(+\)5.2} \\
ST-EEGFormer & \textbf{\(+\)20.6}\(^{*}\) & \textbf{\(+\)14.4}\(^{*}\) & \textbf{\(+\)10.3} & \textbf{\(+\)7.2} & \textbf{\(+\)12.0} & \textbf{\(+\)15.0} & \textbf{\(+\)7.6} & \textbf{\(+\)1.5} \\
\bottomrule
\end{tabular}

\end{table}

\begin{table}[htbp]
\centering\small
\caption{\textbf{Four of five pretrained encoders fall 16--22 points below
their own patch embeddings on steady-state responses.} Subject-bootstrap
intervals; Holm \(p\) over 24 planned contrasts. \(^{*}\)The pretraining corpus of
ST-EEGFormer includes BCI~IV-2a.}
\label{tab:frontend-full}
\begin{tabular}{@{}lrrrr@{}}
\toprule
Model & $F_{pre}$ & $H_{pre}$ & $H-F$ [95\% interval] & Holm $p$ \\
\midrule
\multicolumn{5}{l}{BCI IV-2a: MI (BCA; 9 subjects; 5184 trials)} \\
EEGPT & 35.76 & 29.11 & -6.66 [-8.51, -4.78] & 0.07812 \\
CBraMod & 43.79 & 42.44 & -1.35 [-3.05, 0.21] & 1.00000 \\
LaBraM & 36.07 & 36.92 & +0.85 [-2.08, 3.84] & 1.00000 \\
LUNA & 38.58 & 33.76 & -4.82 [-6.54, -3.40] & 0.07812 \\
ST-EEGFormer* & 33.68 & 54.24 & +20.56 [11.40, 28.99] & 0.10986 \\
\midrule
\multicolumn{5}{l}{BNCI2015001: MI (BCA; 12 subjects; 5600 trials)} \\
EEGPT & 60.26 & 56.71 & -3.56 [-5.25, -1.63] & 0.12891 \\
CBraMod & 61.22 & 62.46 & +1.24 [-0.89, 3.35] & 1.00000 \\
LaBraM & 59.12 & 60.60 & +1.48 [-1.05, 4.61] & 1.00000 \\
LUNA & 61.79 & 58.14 & -3.65 [-5.90, -1.31] & 0.15625 \\
ST-EEGFormer & 58.52 & 68.83 & +10.31 [4.59, 16.25] & 0.10986 \\
\midrule
\multicolumn{5}{l}{Nakanishi2015: SSVEP (BCA; 9 subjects; 1620 trials)} \\
EEGPT & 87.96 & 71.98 & -15.99 [-26.98, -6.23] & 0.12891 \\
CBraMod & 77.53 & 55.62 & -21.91 [-29.57, -14.63] & 0.07812 \\
LaBraM & 80.68 & 59.69 & -20.99 [-26.79, -15.74] & 0.07812 \\
LUNA & 51.73 & 30.37 & -21.36 [-29.07, -13.77] & 0.07812 \\
ST-EEGFormer & 79.20 & 91.17 & +11.98 [5.68, 19.26] & 0.10986 \\
\midrule
\multicolumn{5}{l}{ERP CORE P3: ERP (AUROC; 40 subjects; 8000 trials)} \\
EEGPT & 73.00 & 68.25 & -4.74 [-6.46, -3.09] & 0.00024 \\
CBraMod & 76.57 & 73.35 & -3.21 [-4.37, -2.04] & 0.00063 \\
LaBraM & 75.27 & 73.40 & -1.87 [-3.49, -0.26] & 0.27990 \\
LUNA & 77.22 & 71.52 & -5.70 [-6.85, -4.56] & 0.00024 \\
ST-EEGFormer & 71.56 & 79.18 & +7.62 [6.08, 9.17] & 0.00024 \\
\bottomrule
\end{tabular}

\end{table}

The complete encoder often decodes worse than its own patch embeddings, most
clearly on steady-state responses: there four of the five encoders are 16 to
22 points below their patch embeddings, and only ST-EEGFormer is above, by 12
points (Table~\ref{tab:frontend-full}).

Much of this loss comes with the architecture, and pretraining usually
reduces it (Table~\ref{tab:frontend-random}). The encoder is below its patch
embeddings in 15 of the 20 model--dataset pairs at random initialization and
in 13 after pretraining. Pretraining improves the encoder itself in 16 pairs
and narrows its gap to the patch embeddings in 14. It widens the gap in six:
the steady-state responses of EEGPT, CBraMod, LaBraM and LUNA (by 3.7, 4.3,
23.7 and 17.6 points) and the P3 of CBraMod and LaBraM (by 0.7 and 2.4).

\begin{figure}[htbp]
\centering
\includegraphics[width=\linewidth]{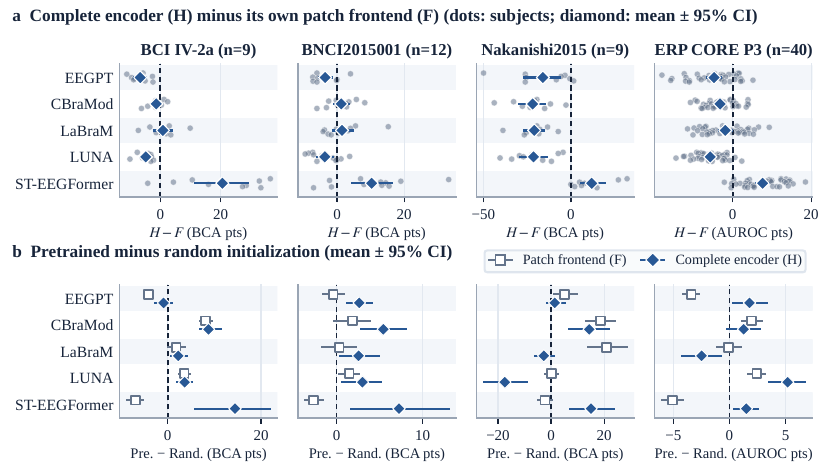}
\caption{\textbf{Per-subject view of Table~\ref{tab:frontend-full}.} On
steady-state responses four encoders fall below their patch embeddings (a);
pretraining raises the encoder more than the patch embeddings in 14 of 20
pairs (b). The pretraining corpus of ST-EEGFormer includes BCI~IV-2a.}
\label{fig:frontend-subjects}
\label{fig:frontend-mi}
\label{fig:frontend-evoked}
\end{figure}

These counts are point estimates. The cohorts have nine to twelve subjects,
except ERP CORE P3 with 40, and only there do contrasts pass the Holm
correction over the 24 planned contrasts: four of the five, three of them
losses of the encoder. Figure~\ref{fig:frontend-subjects} shows the
differences per subject, and Table~\ref{tab:frontend-ranks} repeats the
comparison with the features reduced to a fixed rank, where the encoder is
below its patch embeddings in 9, 7 and 11 of the 20 pairs at ranks 16, 64 and
256.

\begin{table}[htbp]
\centering\small
\setlength{\tabcolsep}{4pt}
\caption{\textbf{Patch embeddings and encoders, pretrained and random} (mean
of three seeds), balanced accuracy or AUROC (\%). \(F\): patch embeddings;
\(H\): complete encoder.}
\label{tab:frontend-random}
\begin{tabular}{@{}llrrrr@{}}
\toprule
Dataset & Model & \(F\), pretrained & \(F\), random & \(H\), pretrained & \(H\), random \\
\midrule
BCI IV-2a & EEGPT & 35.76 & 39.83 & 29.11 & 29.97 \\
 & CBraMod & 43.79 & 35.71 & 42.44 & 33.69 \\
 & LaBraM & 36.07 & 34.27 & 36.92 & 34.65 \\
 & LUNA & 38.58 & 35.06 & 33.76 & 30.13 \\
 & ST-EEGFormer\(^{*}\) & 33.68 & 40.59 & 54.24 & 39.83 \\
BNCI2015001 & EEGPT & 60.26 & 60.67 & 56.71 & 54.08 \\
 & CBraMod & 61.22 & 59.36 & 62.46 & 57.03 \\
 & LaBraM & 59.12 & 58.82 & 60.60 & 58.05 \\
 & LUNA & 61.79 & 60.34 & 58.14 & 55.13 \\
 & ST-EEGFormer & 58.52 & 61.17 & 68.83 & 61.59 \\
Nakanishi2015 & EEGPT & 87.96 & 82.92 & 71.98 & 70.62 \\
 & CBraMod & 77.53 & 58.87 & 55.62 & 41.28 \\
 & LaBraM & 80.68 & 59.73 & 59.69 & 62.47 \\
 & LUNA & 51.73 & 51.63 & 30.37 & 47.84 \\
 & ST-EEGFormer & 79.20 & 81.50 & 91.17 & 76.15 \\
ERP CORE P3 & EEGPT & 73.00 & 76.42 & 68.25 & 66.46 \\
 & CBraMod & 76.57 & 74.57 & 73.35 & 72.09 \\
 & LaBraM & 75.27 & 75.35 & 73.40 & 75.89 \\
 & LUNA & 77.22 & 74.77 & 71.52 & 66.33 \\
 & ST-EEGFormer & 71.56 & 76.62 & 79.18 & 77.68 \\
\bottomrule
\end{tabular}
\end{table}

\begin{table}[htbp]
\centering\small
\caption{\textbf{The comparison with features reduced to a fixed rank}:
pretrained patch embeddings / encoder (\%).}
\label{tab:frontend-ranks}
\begin{tabular}{@{}lrrr@{}}
\toprule
Model & Rank 16 & Rank 64 & Rank 256 \\
\midrule
\multicolumn{4}{l}{BCI IV-2a (BCA)} \\
EEGPT & 24.67 / 26.70 & 27.20 / 27.31 & 28.67 / 28.72 \\
CBraMod & 31.71 / 27.41 & 31.69 / 28.11 & 32.37 / 33.87 \\
LaBraM & 26.22 / 30.32 & 26.29 / 30.69 & 28.20 / 31.56 \\
LUNA & 30.30 / 28.55 & 32.75 / 31.75 & 34.99 / 32.85 \\
ST-EEGFormer & 24.98 / 33.08 & 26.14 / 32.43 & 26.79 / 36.86 \\
\midrule
\multicolumn{4}{l}{BNCI2015001 (BCA)} \\
EEGPT & 54.65 / 54.83 & 54.35 / 54.74 & 57.57 / 55.50 \\
CBraMod & 52.71 / 54.91 & 55.83 / 55.94 & 56.43 / 58.29 \\
LaBraM & 49.99 / 52.05 & 52.49 / 53.53 & 52.84 / 56.28 \\
LUNA & 53.60 / 53.34 & 53.70 / 53.84 & 58.29 / 55.18 \\
ST-EEGFormer & 55.57 / 58.85 & 54.86 / 62.11 & 55.15 / 64.89 \\
\midrule
\multicolumn{4}{l}{Nakanishi2015 (BCA)} \\
EEGPT & 59.57 / 62.90 & 68.46 / 70.74 & 80.49 / 71.42 \\
CBraMod & 11.11 / 23.33 & 65.43 / 35.12 & 71.17 / 46.67 \\
LaBraM & 21.54 / 19.81 & 64.01 / 41.79 & 74.07 / 53.21 \\
LUNA & 10.31 / 10.43 & 24.14 / 27.90 & 42.10 / 28.27 \\
ST-EEGFormer & 70.99 / 26.48 & 73.89 / 80.68 & 75.93 / 86.17 \\
\midrule
\multicolumn{4}{l}{ERP CORE P3 (AUROC)} \\
EEGPT & 59.84 / 58.93 & 64.81 / 62.54 & 70.84 / 65.98 \\
CBraMod & 65.25 / 59.46 & 72.56 / 65.26 & 76.06 / 72.25 \\
LaBraM & 63.96 / 62.56 & 68.24 / 69.95 & 73.49 / 72.50 \\
LUNA & 70.35 / 69.47 & 74.84 / 70.79 & 76.38 / 71.20 \\
ST-EEGFormer & 59.03 / 67.90 & 64.05 / 75.77 & 69.45 / 79.22 \\
\bottomrule
\end{tabular}

\end{table}

\subsection{Patch embeddings and complete encoders under the benchmark's probe}
\label{app:frontend-compass}
To verify that the degradation from shallow patch embeddings to deep encoders does not depend on our closed-form ridge readout or five-fold split, we repeated the comparison using the benchmark's own linear probe and leave-one-subject-out splits. All five released models retain their native input pipelines and frozen weights while we train the benchmark's default probe (dropout 0.5 followed by a linear layer, AdamW at learning rate \(10^{-3}\), 20 epochs, final epoch reported across three seeds). The probe decodes either the patch embeddings \(F\) before the first attention block or all valid token outputs \(H\) of the final block on Nakanishi2015 (nine subjects), BCI~IV-2a (nine), and BNCI2014009 (ten), without alignment (Table~\ref{tab:frontend-compass}).

Consistent with the ridge analysis, the complete encoder classifies SSVEP stimulation frequencies less accurately than its own patch embeddings in four of the five models (by 1.4 to 18.9 percentage points), whereas on motor imagery it improves over the patch embeddings in four models (by 6.5 to 14.7 points) and on P300 in three models (by 1.7 to 10.7 points). Across individual backbones, LUNA's complete encoder is below its patch embeddings on all three datasets, whereas ST-EEGFormer's is above them on the first two and level with them on P300.

Three methodological details bound this comparison: (i) it evaluates released checkpoints only, without random-initialization controls, so it cannot separate pretraining from architecture; (ii) EEGPT and LUNA apply their native channel-aggregation layers in the full encoder, so feature dimensions differ between \(F\) and \(H\) (e.g., 65{,}536 vs.\ 32{,}768 columns for EEGPT on Nakanishi2015, and 13{,}312 vs.\ 6{,}656 for LUNA); and (iii) ST-EEGFormer's pretraining corpus includes BCI~IV-2a.

\begin{table}[htbp]
\centering\small

\setlength{\tabcolsep}{4pt}
\caption{\textbf{Under the benchmark's probe, the complete encoder reads
steady-state responses worse than its patch embeddings in four of five
models and motor imagery better in four} (leave one subject out; balanced
accuracy, \%, mean of three probe seeds; \(F\): patch embeddings; \(H\):
complete encoder; \(^{*}\)the dataset is in the model's pretraining corpus).}
\label{tab:frontend-compass}
\begin{tabular}{@{}lrrrrrrr@{}}
\toprule
& \multicolumn{2}{c}{Nakanishi2015} & \multicolumn{2}{c}{BCI IV-2a} & \multicolumn{2}{c}{BNCI2014009} & \\
\cmidrule(lr){2-3}\cmidrule(lr){4-5}\cmidrule(lr){6-7}
Model & \(F\) & \(H\) & \(F\) & \(H\) & \(F\) & \(H\) & \(H-F\), SSVEP / MI / P300 \\
\midrule
CBraMod & 63.13 & 44.26 & 35.88 & 42.34 & 50.86 & 52.52 & \(-18.9\) / \(+6.5\) / \(+1.7\) \\
EEGPT & 89.51 & 88.11 & 32.19 & 46.86 & 55.35 & 66.05 & \(-1.4\) / \(+14.7\) / \(+10.7\) \\
LaBraM & 65.31 & 52.98 & 27.38 & 36.09 & 50.00 & 59.06 & \(-12.3\) / \(+8.7\) / \(+9.1\) \\
ST-EEGFormer & 72.18 & 79.03 & 33.78\(^{*}\) & 42.07\(^{*}\) & 69.83 & 69.95 & \(+6.9\) / \(+8.3\) / \(+0.1\) \\
LUNA & 42.51 & 30.41 & 38.99 & 34.83 & 67.94 & 58.93 & \(-12.1\) / \(-4.2\) / \(-9.0\) \\
\bottomrule
\end{tabular}
\end{table}

\subsection{A known local power change}
\label{app:power}
This experiment compares learned representations with a fixed operator on a
quantity whose true value is known (Section~\ref{sec:released}). We applied
signed \(\mu/\beta\) gains to left and right sensorimotor electrodes of 64
motor-imagery recordings from eight Lee2019 subjects not used for
pretraining, together with two control changes, a common gain and a common
phase (832 signals). Every representation shares 48 electrodes and a common
average reference and is read through its own native sampling and scaling.
A subject-held-out ridge predicts the injected log-power ratio from the
paired feature changes, with feature scales fitted on unperturbed training
backgrounds.

The fixed power operator recovers the change best
(Table~\ref{tab:response}). In paired subject bootstraps the complete
encoders of CBraMod and EEGPT are below the two-second operator by 0.060
[0.037, 0.091] and 0.092 [0.065, 0.130] in \(R^2\). Even an unfitted lateralization contrast,
\(\ell_b=|L|^{-1}\sum_{c\in L}\log P_{c,b}-|R|^{-1}\sum_{c\in R}\log P_{c,b}\),
with \(P_{c,b}\) the power of electrode \(c\) in band \(b\) and \(L\), \(R\)
the left and right electrodes, reaches \(R^2=0.9716\). Its error on the
common-gain control is about \(2\times10^{-8}\), because a common gain adds
the same constant to both terms. The experiment measures how readable one physiological feature is;
motor-imagery accuracy is measured in Section~\ref{sec:results}.

\begin{table}[htbp]
\centering\small
\caption{\textbf{A fixed power operator recovers a known power change best.}
Control response: error on common-gain and common-phase changes, which
inject no lateralized change.}
\label{tab:response}
\begin{tabular}{@{}lrr@{}}
\toprule
Frozen representation & \(R^2\) \(\uparrow\) & Control response \(\downarrow\) \\
\midrule
Raw waveform, linear readout & \(-0.0308\) & 0.0438 \\
Fixed local power, 2\,s & 0.9881 & 0.5682 \\
Fixed local power, 1\,s & 0.9879 & 0.1913 \\
CBraMod patch embeddings & 0.6347 & 0.1099 \\
CBraMod random encoder & 0.4267 & 0.6414 \\
CBraMod pretrained encoder & 0.9282 & 0.2521 \\
EEGPT patch embeddings & 0.6126 & 0.7842 \\
EEGPT random encoder & 0.3043 & 1.9362 \\
EEGPT pretrained encoder & 0.8960 & 0.5998 \\
\bottomrule
\end{tabular}
\end{table}

\subsection{Ablation of the objective}
\label{app:objective}
This ablation asks whether changing only the objective changes what a model
makes readable (Section~\ref{sec:levers}). We continued one released CBraMod
checkpoint, with both input branches intact. Twenty-four people with two
recordings each are split into eight for the self-supervised continuation,
four for a common structure readout and twelve for evaluation. Three paired
continuation seeds share data, masks and a 64-step budget. The readout
predicts the four-band tapered log-spectral shape from the same hidden
states and is refitted at every evaluated checkpoint; intervals resample
seeds and people independently.

The added spectral-shape target lowers the readout error
(Table~\ref{tab:target}). In the pre-specified condition, whose waveform
loss is the exact expectation over a random polarity
(Equation~\ref{eq:rb} with \(\kappa=0\)), the error is 0.0958 [0.0390,
0.1550] lower than with the waveform target alone and 0.1096 [0.0835,
0.1356] lower than at the initial checkpoint. With the native target the
reduction is 0.1118 [0.0621, 0.1612].

\begin{table}[htbp]
\centering\small
\caption{\textbf{Adding a spectral-shape target makes the spectral shape more
readable} (readout MSE, lower is better).}
\label{tab:target}
\begin{tabular}{@{}lrr@{}}
\toprule
Target condition & Waveform only & Waveform + spectral shape \\
\midrule
Native & 0.7793 & 0.6675 \\
Exact polarity expectation, \(\kappa=0\) & 0.7297 & 0.6339 \\
Sampled polarity, \(\kappa=0\) & 0.7388 & 0.6330 \\
\midrule
Initial checkpoint & \multicolumn{2}{c}{0.7435} \\
\bottomrule
\end{tabular}
\end{table}

\subsection{Ablation of the input feature space}
\label{app:coordinate}
This ablation asks whether, at a fixed objective, changing only the input
feature space changes what a model learns within the same budget
(Section~\ref{sec:levers}).
We held the architecture, initialization, masks, data and 300 updates fixed;
every token keeps its 200 waveform samples and receives four extra inputs,
either fixed orthogonal random projections of the waveform or four tapered
spectral-shape values, under the same waveform-plus-structure objective
(Table~\ref{tab:coordinate}).

\begin{table}[htbp]
\centering\small
\caption{\textbf{Spectral-shape inputs make the spectral shape easier to
learn at the same objective} (MSE, lower is better).}
\label{tab:coordinate}
\begin{tabular}{@{}lrrr@{}}
\toprule
Read out by & Random projections & Spectral shape & Reduction [95\% interval] \\
\midrule
Linear readout of the hidden states & 1.2395 & 0.8272 & 0.4123 [0.3316, 0.5111] \\
The model's own prediction & 1.0295 & 0.8121 & 0.2174 [0.1113, 0.3598] \\
\bottomrule
\end{tabular}
\end{table}

\subsection{Phase randomization on frozen released models}
\label{app:intervention}
\label{app:mismatch-supplement}
This experiment tests whether the pretraining objective and classification
rely on the same properties of the signal (Section~\ref{sec:released}). It
reuses the BCI~IV-2a and Nakanishi2015 cohorts of the patch-embedding
analysis and their five outer folds. Each fold evaluates the pretrained patch
embeddings, the pretrained complete encoder and a random complete encoder
(one seed, distinct from the three seeds above). A ridge head is fitted on
clean training trials with its previously selected penalty and held fixed
for every condition; all model parameters stay frozen and subjects are
weighted equally. The changes act after each model's native input
preprocessing (200\,Hz and microvolts divided by 100 for CBraMod; 256\,Hz with
per-trial exponential moving standardization for EEGPT), so that the spectrum
the model receives is the one preserved; the four-second inputs are then
patched at one second and 0.25\,s respectively. Phase draws depend on a fixed
seed and the trial identity and never on labels. There are three changes. A
common phase draws one value per non-DC, non-Nyquist frequency, shared
across channels, on \(\pm\pi/4\) (weak) or \(\pm\pi\) (strong). Independent
phases keep each channel's power and change the cross-spectra. A removal
condition zeroes 8--30\,Hz. As a check, a Fourier round trip with unchanged
coefficients reproduces the clean predictions exactly.

The reconstruction error was measured on CBraMod's own reconstruction
pathway: its released head and a 50\% patch mask, identical per trial across
conditions, with the loss on hidden patches only. Each subject's error is
divided by the error of predicting zero and then averaged over subjects.
CBraMod embeds each one-second patch in the time domain and through its
Fourier magnitude, and the four-second trials differ from its 30-second
pretraining inputs. EEGPT's two pretraining objectives were not restored.

Strong common phases (\(\pm\pi\)) lower the accuracy of both pretrained
encoders, while CBraMod's reconstruction error does not rise. The CBraMod
encoder falls from 55.62\% to 13.27\% on Nakanishi2015 and from 42.44\% to
31.23\% on BCI~IV-2a, and the EEGPT encoder from 71.98\% to 16.67\% and from
29.11\% to 25.54\%; EEGPT starts near chance on BCI~IV-2a, which explains
its smaller decline there. Over the same change CBraMod's relative
reconstruction error moves from 0.4421 to 0.4141 and from 0.2644 to 0.2603;
under independent phases it rises to 1.2413 and 1.1745. In EEGPT's own
ablation, removing the alignment objective changes the reconstruction loss
from 0.56 to 0.57 while BCI~IV-2a balanced accuracy falls from 58.46\% to
52.87\% \citep{eegpt}.

In the other conditions the pretrained CBraMod encoder reaches 50.99\% on
Nakanishi2015 and 41.20\% on BCI~IV-2a under weak common phases, 12.16\% and
26.23\% under independent phases, and 14.51\% and 39.00\% with 8--30\,Hz
removed. The patch embeddings and the random encoders also fall under strong
common phases: CBraMod's patch embeddings from 77.53\% to 21.60\% and from
43.79\% to 30.27\%, its random encoder from 47.47\% to 12.72\% and from
32.41\% to 26.81\%, and EEGPT's random encoder from 71.48\% to 15.00\% and
from 29.59\% to 25.62\%. All values are means without significance tests.

To confirm that the preserved power carries task information, a power
reference reads the full-window \(\log(1+|\operatorname{rFFT}(X)|^2)\) of
every channel from 1 to 40\,Hz with a standardization fitted on clean trials
and a ridge head at a fixed relative penalty of one. Under CBraMod's
preprocessing it scores 31.73\% on BCI~IV-2a and 82.53\% on Nakanishi2015,
and under EEGPT's 26.83\% and 52.04\%. Every phase condition and the round
trip leave its trial-level predictions unchanged, whereas removing
8--30\,Hz lowers it to 25.58\% and 37.96\% (CBraMod preprocessing) and to
25.93\% and 16.30\% (EEGPT).
Its hyperparameters were selected separately, so it serves as a reference
for the neural networks' declines.

Three facts bound what the experiment shows. The patch embeddings and the
random encoders are about as sensitive as the pretrained encoders, so the
dependence comes with the architecture. The phase change also alters the
spectra of short patches and stimulus-locked timing, which can carry task
information, above all for steady-state responses, and CBraMod reads
frequency-domain as well as time-domain patches. The classifier was fitted
on clean trials and kept fixed, so its drop measures how a decision rule
transfers. A direct test of
what the encoders rely on needs a task in which the label is set by a known
quantity and a temporal cue that accompanies it in training is decorrelated
at test.

\subsection{One component of CBraMod: reconstruction against stimulus separability}
\label{app:branch}
To pinpoint where CBraMod loses SSVEP frequency separability, we probed the released checkpoint across all nine Nakanishi2015 subjects (1{,}620 four-second trials) after each transformer block and under targeted module ablations. The accuracy drop emerges in the final six of the twelve blocks: under the same subject-held-out ridge readout, decoding accuracy reaches 84.3\% after block 6 but falls to 58.5\% after block 12. Disabling only the cross-electrode attention layers in blocks 7--12 restores final-block accuracy to 87.2\%. Under the benchmark's linear probe (Appendix~\ref{app:frontend-compass}), the same intervention raises full-encoder accuracy from 44.3\% to 63.3\% (compared with 63.2\% for the shallow patch embeddings), improving every held-out subject across all three probe seeds at an identical feature dimension (6{,}400 columns).

We then compared the intact checkpoint against the variant without late cross-electrode attention on CBraMod's pretraining task, using the released reconstruction head and identical 50\% patch masks (four independent masks per trial, scored on masked patches). Retaining late cross-electrode attention reduces masked-reconstruction error from 0.0194 to 0.0148 (a 23.8\% reduction across all nine subjects), with 96\% of this error reduction occurring outside the stimulation frequencies and their second and third harmonics.

Finally, in a class-exchange intervention, each trial is decomposed into its spectral components at the twelve stimulation frequencies (plus harmonics) and a background remainder; the remainder is then swapped with that of a trial from another stimulus class recorded from the same subject, preserving each electrode's mean and variance (Table~\ref{tab:branch}). Even though the true stimulation components are held fixed, the intact released encoder classifies only 27.7\% of exchanged trials according to their stimulus frequency, whereas disabling late cross-electrode attention restores accuracy to 69.1\% (vs.\ 62.4\% for the patch embeddings). The attention that helps the waveform objective thus makes the readout depend on parts of the signal that do not carry the stimulus. The remainder alone still predicts part of the label, so the test locates a dependence rather than a pure loss of stimulus information.

\begin{table}[htbp]
\centering\small

\setlength{\tabcolsep}{4pt}
\caption{\textbf{Switching off CBraMod's late cross-electrode attention
restores stimulus classification, although that attention lowers the
reconstruction error} (Nakanishi2015, leave one subject out, subject-held-out
ridge, balanced accuracy \%; exchanged: stimulation components fixed,
remainder from another class).}
\label{tab:branch}
\resizebox{\linewidth}{!}{%
\begin{tabular}{@{}lrrrrr@{}}
\toprule
CBraMod representation & original & stimulus only & remainder only & exchanged & masked MSE \\
\midrule
Patch embeddings & 81.7 & 91.7 & 58.9 & 62.4 & -- \\
Last block (released) & 58.5 & 78.0 & 41.6 & 27.7 & 0.0148 \\
Last block, late cross-electrode attention off & 87.2 & 92.4 & 50.5 & 69.1 & 0.0194 \\
\bottomrule
\end{tabular}}
\end{table}

\subsection{Gradient direction at a released checkpoint}
\label{app:gradient}
To see which structures the released objective pushes the encoder towards,
we fitted two readouts at the released CBraMod checkpoint on eight
BNCI2015001 subjects and then froze them. One reads the marginal band power
(P) and the other the cross-channel correlation structure beyond it
(A\,\(\mid\)\,P), both on two held-out subjects. The gradient of the
released masked-reconstruction objective with respect to the 4{,}883{,}800
encoder parameters has cosine \(+0.0279\) with the direction that improves
the P readout and \(-0.1289\) with the direction that improves the
A\,\(\mid\)\,P readout, against \(4.9\times10^{-5}\) for a matched random
direction. A normalized step along the negative pretraining gradient
improves the first readout and degrades the second at three step sizes
inside the first-order regime. The released objective thus favors marginal
power over the cross-channel structure beyond it. The two readouts also conflict with each other: computed from the same first-order steps, the gradients of the two readout losses have cosine \(-0.50\), so a step that improves either readout degrades the other.

\FloatBarrier
\section{The five views in full}
\label{app:views}
\label{app:architecture}
\begin{figure}[htbp]
\centering
\capstart
\begingroup
\hypersetup{hidelinks}
\makebox[\linewidth][c]{%
\begin{overpic}[width=420bp]{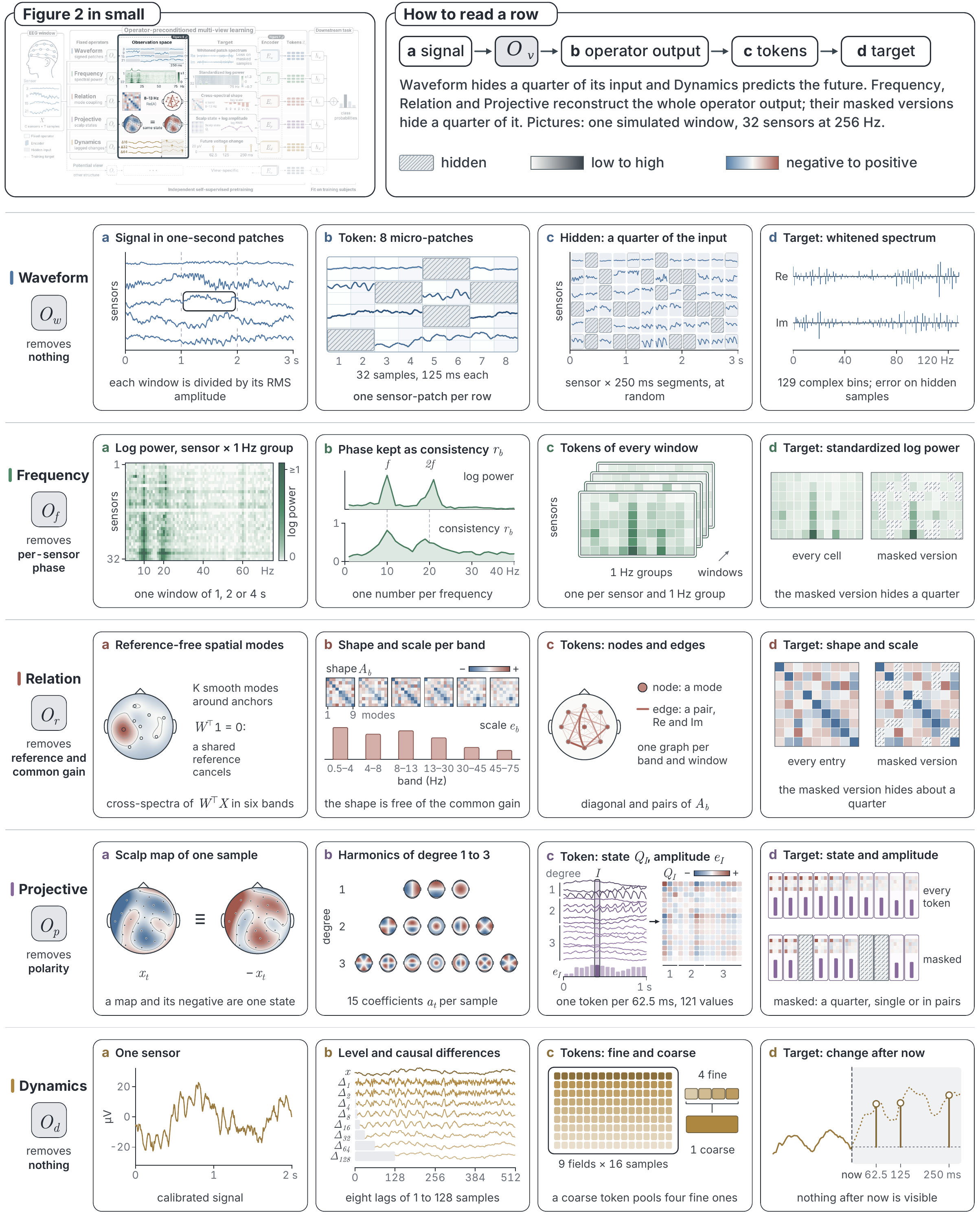}%
  \put(4.1382,839.9912){\hyperref[fig:overview]{%
    \phantom{\rule{300.7063\unitlength}{158.0777\unitlength}}}}%
\end{overpic}%
}
\endgroup
\caption{\textbf{The five views}: input, operator output, token and
self-supervised target.}
\label{fig:views}
\label{fig:view-waveform}
\label{fig:view-frequency}
\label{fig:view-relation}
\label{fig:relation-design}
\label{fig:view-projective}
\label{fig:view-dynamics}
\end{figure}

\begin{figure}[htbp]
\centering
\capstart
\begingroup
\hypersetup{hidelinks}
\makebox[\linewidth][c]{%
\begin{overpic}[width=420bp]{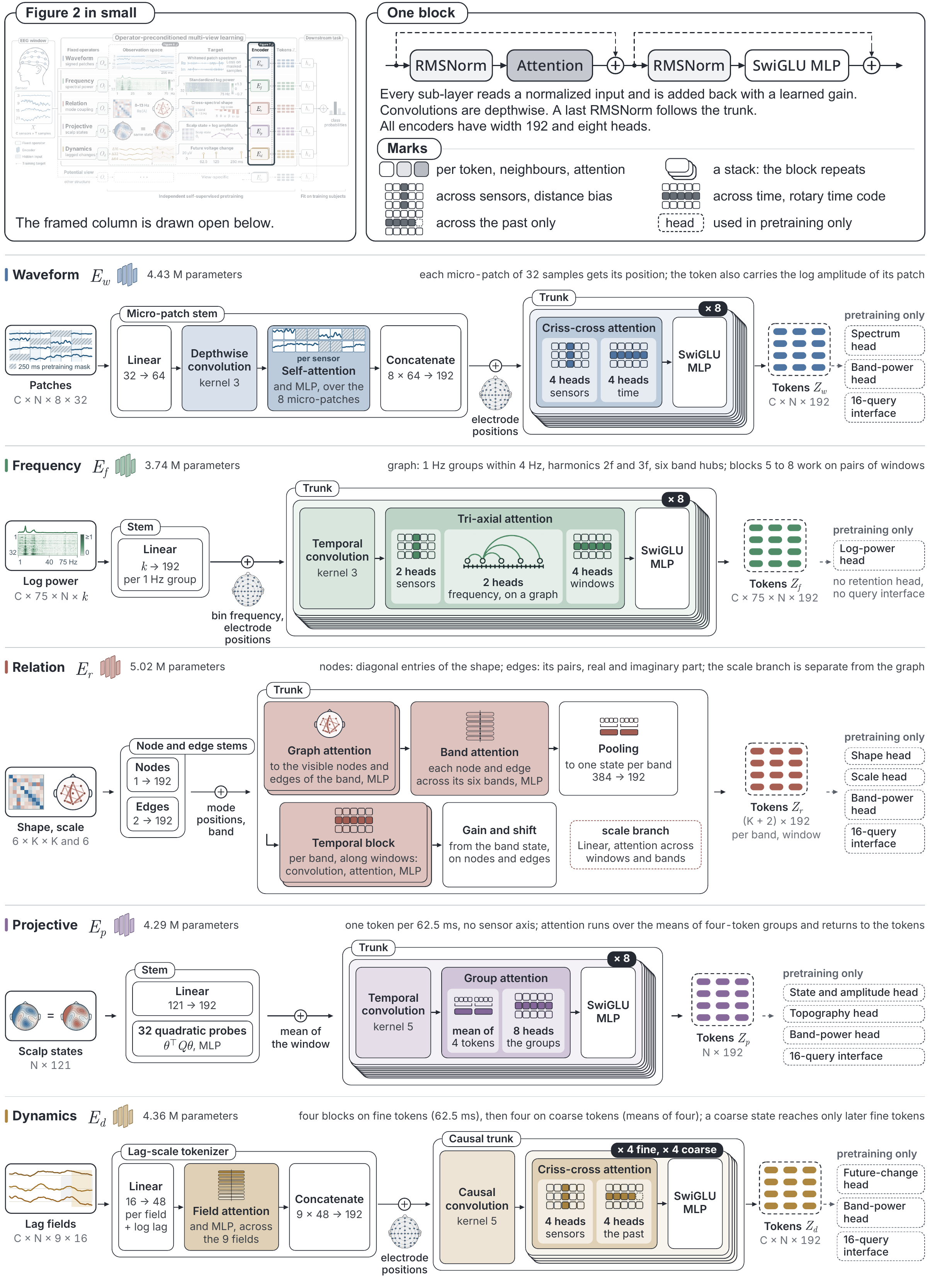}%
  \put(3.7498,812.5094){\hyperref[fig:overview]{%
    \phantom{\rule{272.4864\unitlength}{185.6157\unitlength}}}}%
\end{overpic}%
}
\endgroup
\caption{\textbf{The five encoders} (schematic). \(C\): sensors; \(N\): patches, windows, or tokens along time; \(K\): spatial modes; \(k\): frequency bins per 1\,Hz group.}
\label{fig:native-architecture}
\end{figure}

This appendix completes the description of Section~\ref{sec:views} so that
each view can be reproduced. Pretraining recordings are calibrated
to microvolts, band-passed from 0.1 to 75\,Hz with 50/60\,Hz notch filters and
resampled to 256\,Hz (five small sources sampled below 150\,Hz keep a
narrower pass-band); evaluation datasets keep the preprocessing of the
benchmark's data generators, or of our own MOABB script where the benchmark gives
none, and are resampled to 256\,Hz (Appendix~\ref{app:eval}); \(x_t\in\R^C\) is one sample
and \(p_i\in\R^3\) the position of sensor \(i\). All encoders have width 192
and eight attention heads. Masks act on the operator output before the
encoder's input projection, so no gradient re-enters through hidden entries.
The Frequency, Relation and Projective encoders are
autoencoders, which reconstruct the whole operator output through the
encoder. Their masked versions reconstruct a hidden 25\% of the operator
output under finer masks; they differ
from the autoencoders only in the mask and in the loss, which scores the
hidden entries plus 0.25 times the visible ones.
Table~\ref{tab:views} summarizes the five views, Figure~\ref{fig:views}
illustrates them, Table~\ref{tab:arch-details} gives the full card and
Figure~\ref{fig:native-architecture} the five encoders.

\begin{table}[htbp]
\centering\small
\setlength{\tabcolsep}{3.5pt}
\caption{\textbf{The five views of \method{}}: what each operator exports
and removes, and what its encoder predicts.}
\label{tab:views}
\begin{tabularx}{\linewidth}{@{}l>{\raggedright}X>{\raggedright}p{2.35cm}>{\raggedright}X>{\raggedright\arraybackslash}p{2.6cm}@{}}
\toprule
View & Operator output & Removes & Native target & Hidden part \\
\midrule
Waveform & Calibrated one-second patches & nothing & Whitened, tapered
spectrum, scored on hidden samples & 25\% of the sensor\(\times\)250\,ms segments of each window \\
Frequency & Log power per sensor and 1\,Hz group; phase consistency \(r_b\)
& per-sensor phase & Standardized log power & none; masked version: 25\% of sensor and 1\,Hz units \\
Relation & Gain-free cross-spectral shape \(A_b\) and scale \(e_b\) in a
reference-free basis & reference; common gain (shape) & Shape and scale & none; masked version: 25\% of the shape entries of each band \\
Projective & Polarity-free scalp state \(Q_I\) and log amplitude per
62.5\,ms token & sign; order within a token; detail beyond degree 3 & States
and amplitudes & none; masked version: 25\% of tokens, single or in pairs \\
Dynamics & Level and eight causal differences & nothing & Change 62.5, 125
and 250\,ms ahead & the future \\
\bottomrule
\end{tabularx}
\end{table}

\begin{table}[htbp]
\centering\scriptsize
\caption{\textbf{Architecture card.} \(C\): sensors; \(N_v\): time tokens of
view \(v\); \(G=75\) one-Hz groups. Parameter counts include the prediction
and retention heads and the 16-token interface (the Frequency view has neither a retention head nor the interface). These parts
are used only in training; the parameters that compute the exported
features number 19.3 million over the five branches
(Appendix~\ref{app:cost}).}
\label{tab:arch-details}
\begin{tabularx}{\linewidth}{@{}lXXr@{}}
\toprule
View & Operator output & Encoder, target and retention & Params \\
\midrule
Waveform & Calibrated one-second patches, divided by the window's root-mean-square amplitude over visible samples, each split
into eight 32-sample micro-patches; grid \(C\times N_W\times256\). &
Micro-patch stem \(32\to64\) (depthwise convolution and within-patch
attention), ordered concatenation to 192; eight blocks, each with four channel-attention and four time-attention heads. Target: 129 complex bins of the whitened, Hann-tapered
(floor 0.02) patch spectrum, per-bin scales fitted once on training windows;
a quarter of the sensor\(\times\)250\,ms segments of each window hidden, the error
measured on hidden samples; one-second crops on every fourth update.
Retention: five-band power of visible patches. & 4.43\,M \\[0.3em]
Frequency & Orthonormal real FFT, log power
\(\log(1+|F_{c,b}|^2/s_b^2)\) with a per-bin scale fitted on training data;
phase relative to the across-sensor mean phasor, not given to the encoder
(the resultant \(r_b\) enters only the operator features); 75 one-Hz groups
over 1, 2 or 4\,s supports; grid \(C\times G\times N_F\). & Per-group
projection to 192; sparse spectral graph of neighboring groups, second and
third harmonics in physical Hz and six band hubs; eight
channel/frequency/time blocks, the last four on pairs of adjacent time windows. Target: log power,
standardized by training statistics, of every cell; masked version: a quarter
of the sensor and 1\,Hz units hidden in every window (hidden error plus 0.25
times visible error). Retention: none. & 3.74\,M \\[0.3em]
Relation & Contrast basis \(W^{\top}\mathbf 1=0\); Welch band cross-spectral
density \(S_b\) of \(W^{\top}X\) in six bands (0.5--4, 4--8, 8--13, 13--30,
30--45, 45--75\,Hz); shape \(A_b=\log(S_b/q_b+10^{-3}I)\), scale
\(e_b=\log q_b\), \(q_b=\operatorname{tr}S_b/K\); rank at most 3, 9 or 14 for 1, 2 or
4\,s, and at most \(C-1\). & Node stem \(1\to192\), complex-edge stem \(2\to192\), geometry and
band embeddings; two within-band graph attention stages, one across-band
stage, two per-band temporal blocks. Target: every valid shape entry and the
standardized log scale (weight 0.25); masked version: about a quarter of each
band's shape entries hidden (a third at the 1\,s support), with at least three quarters of the pairs and one
diagonal entry visible. Retention: montage-mean power.
& 5.02\,M \\[0.3em]
Projective & Real spherical harmonics of degrees 1--3,
\(a_t=B^{+}x_t\in\R^{15}\) (a ridge-regularized inverse for montages of fewer than 16 sensors); per 16-sample token the energy-weighted projector
mixture \(Q_I\) (120 values) and log amplitude \(e_I\). & Stem
\(121\to192\) with 32 learned quadratic direction probes and the row mean as
context; eight blocks, each a depthwise temporal convolution followed by
attention over the means of four-token groups. Target: state and amplitude of every valid token (weights 0.9
and 0.1) and the standardized topography (weight 1); masked version: a quarter
of the tokens hidden, single or in 125\,ms pairs, each flanked by visible
tokens. Retention: past power. & 4.29\,M \\[0.3em]
Dynamics & Level and eight causal differences \(\Delta_kx_t=x_t-x_{t-k}\),
\(k\in\{1,\ldots,128\}\) in powers of two; 16-sample per-sensor tokens of
144 values; grid \(C\times N_D\times9\times16\). & Per-field projection to 48
and lag attention with log-lag codes to 192; four fine and four coarse causal
channel/time blocks; a coarse token becomes visible only after its four fine
tokens. Target: \(x_{t+h}-x_t\) for \(h=16,32,64\) samples, Smooth-L1 with
fitted scales. Retention: band power of the previous two seconds. & 4.36\,M
\\
\bottomrule
\end{tabularx}
\end{table}

\paragraph{Waveform.}
The target \(Y_{c,n}\) of Equation~\ref{eq:target-waveform} has 258 real
values.

Each window is divided by its root-mean-square amplitude over the visible
samples. The mask hides exactly a quarter of the 250\,ms segments of every
row, at random over sensors and seconds, and on every fourth update each
window is first cropped to one random second. The error spectrum is un-whitened,
\(\sigma\odot(\hat Y_{c,n}-Y_{c,n})\), returned to the time domain, kept only on
hidden samples, transformed back and whitened again, so that
\begin{equation}
L_W=\frac1{|\mathcal H|}\sum_{(c,n)\in\mathcal H}\frac{\big\|\operatorname{diag}(\sigma)^{-1}\mathcal F\big(\mathbb 1_{\mathcal M_{c,n}}\odot\mathcal F^{-1}(\operatorname{diag}(\sigma)(\hat Y_{c,n}-Y_{c,n}))\big)\big\|^2}{b_{\mathrm{eff}}\;|\mathcal M_{c,n}|/256}+\lambda R_W ,
\label{eq:loss-waveform}
\end{equation}
where \(\mathcal M_{c,n}\) is the set of hidden samples of patch \((c,n)\),
\(\mathcal H\) the patches with a hidden sample and \(b_{\mathrm{eff}}\) the
effective number of bins.

\paragraph{Frequency.}
Equation~\ref{eq:op-frequency} uses the non-DC bins through 75\,Hz, grouped
into 75 one-Hz groups. The resultant \(r_b\) replaces the \(C\) per-sensor
phase angles by one scalar per bin and removes the common same-frequency
rotation, the declared invariance; it enters the operator features
only, and the encoder reads the log power alone (Appendix~\ref{app:v2-diagnostics} reports the log-power-only operator control without \(r_b\)).

With \(\tilde P_{c,b,n}=(P_{c,b,n}-\mu_b)/\sigma_b\) standardized by per-bin
statistics fitted on training data, the autoencoder minimizes the mean
squared error over all cells \(\mathcal A\) of a window. The masked version
hides a set \(\mathcal M\) of a quarter of the (sensor, 1\,Hz group) units in
every time window. It keeps at least two thirds of the sensors of each group
visible, hides at most two of any five consecutive groups of a sensor, and
never hides a frequency \(f\) together with both \(2f\) and \(3f\); a hidden
unit's power is zeroed before the input projection. Its loss is
\begin{equation}
L_F=\frac1{|\mathcal M|}\sum_{\mathcal M}\big(\hat P-\tilde P\big)^2
+\frac14\,\frac1{|\mathcal A\setminus\mathcal M|}\sum_{\mathcal A\setminus\mathcal M}\big(\hat P-\tilde P\big)^2 ,
\label{eq:loss-frequency}
\end{equation}
which reduces to the autoencoder's loss, up to a factor, when
\(\mathcal M\) is empty. The Frequency view has no auxiliary term.

\paragraph{Relation.}
Welch averaging with a periodic Hann window and 50\% overlap, over segments
of 0.5, 1 and 4\,s for supports of 1, 2 and 4\,s (a single tapered segment
at 4\,s), gives \(S_b=\E[F_bF_b^{*}]\in\C^{K\times K}\) in each of six bands.
Nodes are the diagonal of \(A_b\) and edges its off-diagonal entries, real
and imaginary. The columns of \(W\) are smooth spatial functions around fixed
anchor positions.

The autoencoder reconstructs every valid entry of the standardized shape
\(\tilde A_b\) and the standardized log scale \(\tilde e_b\),
\begin{equation}
L_R=\frac1{|\mathcal A|}\sum_{\mathcal A}\big(\hat A-\tilde A\big)^2+\frac14\,\frac16\sum_b\big(\hat e_b-\tilde e_b\big)^2+\lambda R_R ,
\label{eq:loss-relation}
\end{equation}
where \(\mathcal A\) holds the diagonal entries and the real and imaginary
parts of the pairs of all bands. The masked version hides about a quarter of each
band's units (diagonal entries and pairs, real and imaginary parts together;
a third at the 1\,s support),
keeping at least three quarters of the pairs, one diagonal entry and half of each
anchor's pairs visible. It zeroes hidden entries before the graph and scores
hidden entries plus a quarter of the visible ones. The scale head sends no
gradient into the graph encoder.

For recordings in bipolar montages, such as CHB-MIT, the same spatial
functions are applied to the bipolar derivations, and the view reads the part
of the signal that they observe.

\paragraph{Projective.}
With \(r_t=\|a_t\|/\sqrt{4\pi}\) and \(v_t\in\{0,1\}\) requiring an
average-referenced global field power of at least \(2\,\mu\)V and at least
0.8 explained energy, the token of Equation~\ref{eq:op-projective} is, in
full,
\begin{equation}
Q_I=\frac{\sum_{t\in I}v_tr_t^2\,\vartheta_t\vartheta_t^{\top}}{\sum_{t\in I}v_tr_t^2},
\qquad
e_I=\tfrac12\log\frac{\sum_{t\in I}v_tr_t^2}{\sum_{t\in I}v_t}.
\label{eq:op-projective-full}
\end{equation}
\(Q_I\) has unit trace and a rank that can exceed one; it is exported as 120
symmetric values (\(\sqrt2\) on off-diagonals, preserving the Frobenius
norm) together with \(e_I\). The autoencoder weights states and amplitudes 0.9
and 0.1 over every valid token, predicting each state relative to the row
mean, and adds a standardized topography term with weight 1. The masked
version hides a quarter of the valid tokens, as single tokens or 125\,ms pairs
each flanked by visible tokens; hidden tokens are excluded from the row mean
and enter as a learned mask token.

\paragraph{Dynamics.}
The lags are \(1,2,4,\ldots,128\) samples, and the fields are grouped into
16-sample per-sensor causal tokens.

The objective is
\begin{equation}
L_D=\frac13\sum_{h\in\{16,32,64\}}
\mathrm{SmoothL1}\big(\hat\Delta^{(h)}_t,\,(x_{t+h}-x_t)/s_h\big)+\lambda R_D ,
\label{eq:loss-dynamics}
\end{equation}
with scales \(s_h\) fitted on the training data of each source, and undefined prefixes and
terminal targets excluded.

A coarse token pools four fine tokens and becomes
visible only after all four have been observed, and the retention head reads
only the previous two seconds. The operator and the encoder are causal with
respect to the pretraining recordings, which are band-passed and
notch-filtered with zero-phase filters, so each sample already carries the
filter's short two-sided support.

\paragraph{Retention and the exported interface.}
Two auxiliary terms accompany every native objective except that of the
Frequency view. The first is a
band-power retention readout, scaled so that it cannot dominate the native
loss, \(L_v=L_{v,\mathrm{native}}+0.2\,\mathrm{sg}(T_{v,\mathrm{native}})\,
R_{v,\mathrm{power}}/\mathrm{sg}(D_v)\), where \(T_{v,\mathrm{native}}\) is
the native reference loss and \(\mathrm{sg}\) stops gradients. The second
trains a compact interface: each view exports its encoder's output tokens,
and sixteen learned queries also cross-attend to those tokens to give
\(Z_v\in\R^{16\times192}\), trained with weight 0.05 to reconstruct the
detached, normalized tokens from their physical positions alone. The
interface adds about 0.6 million parameters to each of the four views that
include it (the Frequency view has none), is used only during pretraining, and leaves
the full output tokens available for downstream probing. Relation detaches its shape and scale states before the
interface so the two maintain separate gradients. Because these auxiliary terms are fixed as part of each view's training recipe, the pretraining gains we report reflect the complete per-view objective. Views are trained independently so that each can be added or replaced modularly.

\FloatBarrier
\section{Pretraining data, optimization and the pretraining tasks}
\label{app:data}
\label{app:status}

This appendix describes the pretraining data and optimization of the
five encoders and evaluates their pretraining tasks
(Section~\ref{sec:pretraining}).

\subsection{Pretraining data and optimization}
\label{app:data-v2}
The pretraining corpus is assembled from public EEG repositories and excludes every source of the thirteen EEG-FM-Compass datasets in its entirety (whether participants overlap across distinct sources released by the same laboratory, such as SEED-IV/V and SEED, cannot be determined from published metadata, as noted below). After quality control, the corpus comprises 61 public sources and 2{,}320.7 hours of recordings from pretraining subjects. The Relation and Projective operators require electrode coordinates and cannot use mastoid-referenced recordings, so Relation uses 60 sources (2{,}311.7 hours) and Projective 59 sources (1{,}519.0 hours). Some retained sources are related to benchmark datasets: SEED-IV and SEED-V come from the laboratory that released SEED, and no published record lets us check whether their participants overlap; Siena is an epilepsy cohort distinct from CHB-MIT; and the HMC sleep recordings and a THINGS-EEG study are distinct from the benchmark's Sleep-EDF and Things-EEG2. Within each source, a fixed hash-seeded permutation splits the subjects 70/15/15 into pretraining, development, and test partitions; the encoders are trained on the pretraining subjects only, and the test subjects are never used. Each source is sampled with a fixed share of signal time.

All five views share a unified optimization recipe. Each encoder is initialized with seed 0 and trained for 30{,}000 AdamW steps (peak learning rate \(4\times10^{-4}\), weight decay 0.05, gradient norm clipping at 1.0, bfloat16 precision, batch size 32 windows of up to 32\,s), using a 1{,}500-step linear warm-up followed by cosine decay to zero. Every second of signal is weighted equally in the loss, and every result of the model uses the final checkpoint of each view; the compute controls use the checkpoints stated with them. The random-initialization control for each view uses the exact initial weights (seed 0) and corpus normalization statistics of that checkpoint without gradient updates. For Frequency, Relation, and Projective, the primary model uses the full-output autoencoder checkpoints; their 25\%-masked variants modify only the mask configuration while sharing the exact data stream, initialization seed, and batch order. Parameter counts are detailed in Table~\ref{tab:arch-details}.

Table~\ref{tab:exposure} summarizes the corpus hours and effective training volume for each view. Because the data sampler assigns a fixed share of windows per epoch to each source group, the cumulative signal duration entering each objective follows deterministically from the training schedule. For full provenance, the public code release records the SHA-256 hash, source sampling weights, subject partitions, training schedule, and evaluated step for every checkpoint (\texttt{PROVENANCE.md} and \texttt{pretraining.json}).

\begin{table}[htbp]
\centering\small

\setlength{\tabcolsep}{5pt}
\caption{\textbf{Pretraining corpus volume per encoder.} Unique hours: total duration of pretraining-split recordings; cumulative signal processed: total hours entering the loss across all 30{,}000 updates after window cropping. The corpus excludes all EEG-FM-Compass datasets.}
\label{tab:exposure}
\begin{tabular}{@{}lrrr@{}}
\toprule
View & Sources & Unique hours & Cumulative signal (h) \\
\midrule
Waveform & 61 & 2{,}320.7 & 4{,}286 \\
Dynamics & 61 & 2{,}320.7 & 6{,}207 \\
Frequency & 61 & 2{,}320.7 & 4{,}027 \\
Relation & 60 & 2{,}311.7 & 691\(^{a}\) \\
Projective & 59 & 1{,}519.0 & 6{,}211 \\
\bottomrule
\multicolumn{4}{@{}l}{\footnotesize \(^{a}\)Evaluated on 1, 2, or 4\,s sub-supports; corresponds to 5{,}772 hours of full windows.}
\end{tabular}
\end{table}

\subsection{The pretraining tasks on subjects without gradient steps}
\label{app:pretrain-vis}

We verify that each encoder learns its pretraining task on held-out development subjects from all corpus sources who never entered gradient updates. Table~\ref{tab:pretrain-tasks-v2} reports the ratio of each encoder's prediction error on hidden or future coordinates to that of the strongest training-free baseline computed from visible context. Every pretrained encoder has an error ratio below 1, whereas every randomly initialized encoder is at or above 1, so the advantage comes from pretraining.

Each reported ratio is the median across 64 evaluation batches of 32 windows per view (2{,}048 windows in total; 1{,}469 windows for off-diagonal Relation pairs because 1\,s supports mask only diagonal entries, and 2{,}040 windows for Projective). Because the full-output autoencoder versions of Frequency, Relation, and Projective leave no coordinates hidden, this masked-completion ratio is evaluated on their 25\%-masked variants.

As the lower block of Table~\ref{tab:pretrain-tasks-v2} shows, block masks sized for raw signals leave these three views little local context. Such masks hide a quarter of the sensors in blocks of three 1\,Hz groups for a whole recording (Frequency), whole rows of the cross-spectral shape (Relation), or a quarter of the tokens in spans of up to four (Projective). Encoders pretrained with them (40{,}000 updates on two public datasets each, evaluated on development subjects of three corpus datasets) reach error ratios of only 0.77 to 1.05, which motivates full-output autoencoding and the finer 25\% masks.

\begin{table}[htbp]
\centering\small

\setlength{\tabcolsep}{5pt}
\caption{\textbf{Every encoder learns its pretraining task beyond the best
simple baseline on held-out subjects, while masks sized for raw signals
leave little to learn} (error on the hidden part divided by the
baseline's; below 1: better than the baseline).}
\label{tab:pretrain-tasks-v2}
\resizebox{\linewidth}{!}{%
\begin{tabular}{@{}lllrr@{}}
\toprule
Encoder & Hidden part & Best baseline & Pretrained & Random init. \\
\midrule
Waveform & masked samples & interpolation in time & 0.45 & 13.5 \\
Dynamics & future change & persistence & 0.60 & 1.53 \\
Frequency, masked 25\% & masked log power & four nearest channels & 0.45 & 8.9 \\
Relation, masked 25\% & masked shape entries & training mean & 0.32 / 0.59 / 0.97 & 1.29 / 2.7 / 1.00 \\
Projective, masked 25\% & masked tokens & interpolation from flanking tokens & 0.86 & 3.9 \\
\midrule
\multicolumn{5}{@{}l}{\emph{Masks sized for raw signals}} \\
Frequency & masked electrode-bands of log power & nearest visible electrodes & 0.77 & -- \\
Relation & masked rows of the shape & training mean & 0.87 & -- \\
Projective & masked scalp states / 250\,ms spans & visible mean or interpolation & 0.93 / 1.05 & -- \\
\bottomrule
\end{tabular}}

\smallskip
{\footnotesize\raggedright Upper block: median over 64 updates on the
development subjects of every corpus source. Dynamics: 0.61, 0.63 and 0.59
at horizons of 62.5, 125 and 250\,ms. Relation: diagonal entries / real
parts / imaginary parts of the pairs. Lower block: encoders pretrained for
40{,}000 updates on two public datasets each with masks sized for raw
signals, median over fixed trials of development subjects of three corpus
datasets.\par}
\end{table}

\FloatBarrier
\section{Evaluation protocol}
\label{app:eval}
This appendix states the evaluation protocol and ends with a list of every
departure from that of EEG-FM-Compass \citep{compass}. We keep the
benchmark's datasets and its leave-one-subject-out evaluation; the frozen
results use one linear readout, one reference rule and the dataset versions
described below, for our views and for released models alike.

\paragraph{Datasets and settings.}
The nine datasets span motor imagery (BCI~IV-2a, IV-2b
\citep{tangermann2012}, BNCI2015001), P300 (BNCI2014008, BNCI2014009),
steady-state responses (Nakanishi2015 \citep{nakanishi2015}), mental
arithmetic (EEGMat \citep{zyma2019}), emotion (SEED \citep{zheng2015seed})
and seizure detection (CHB-MIT \citep{shoeb2009,goldberger2000}).
Four further datasets of the benchmark, with their own
splits and readouts, are reported in Appendix~\ref{app:further}. We use the
benchmark's subject and usage splits and its four settings: frozen probing
and full fine-tuning across subjects, with one subject left out (LOSO), and
both within subject on its calibration split. The pretraining corpus
excludes every EEG-FM-Compass dataset. Euclidean alignment is applied only
where marked and compared with EEGPT \citep{eegpt} and MIRepNet
\citep{mirepnet}; it enters the fine-tuning of the Dynamics encoder as
the benchmark's alignment of the signal, computed from each subject's
unlabeled trials, and the frozen results as per-subject standardization of
the features (described below). Our encoders are evaluated frozen across
subjects on all nine datasets, and the Dynamics encoder is also fine-tuned
across subjects on all nine. Within subject, the model and the released
encoders are read by the same ridge readout fitted on each subject's
calibration trials and scored on the subject's remaining trials, one fold per
subject (Table~\ref{tab:v2-within}).

\paragraph{Benchmark protocol.}
The benchmark's linear probe is dropout and a linear layer trained with
AdamW at \(10^{-3}\) for 20 epochs and scored at the final epoch; full
fine-tuning uses an encoder learning rate of \(10^{-4}\). We apply both to a
view's exported tokens. Where the exported features are very wide, a fixed,
label-free count-sketch projection reduces them before the probe.
The fine-tuning comparison of the Dynamics encoder uses the
benchmark's default recipe, identical for both initializations, with three
seeds.

\paragraph{Frozen linear readout.}
Except for the evaluation under the benchmark's own probe (Appendix~\ref{app:v2-vote}), all frozen evaluations use a single closed-form linear ridge classifier. In each leave-one-subject-out fold, the ridge classifier is fitted on the frozen features of the training subjects and evaluated on the held-out subject across three seeds. All three variants of each view (the pretrained encoder, the matched randomly initialized encoder, and the parameter-free operator) are decoded identically. Prior to fitting the readout, a fixed label-free count-sketch projection maps wide feature vectors to 32{,}768 dimensions for Waveform and Dynamics, 24{,}576 for Relation (three temporal supports of 8{,}192), and 8{,}192 for Frequency and Projective. The primary metric is balanced accuracy; on BNCI2014009, combined models, fine-tuned encoders, and comparisons against released foundation models report AUROC (marked accordingly), while single-view diagnostic tables report balanced accuracy. Appendix~\ref{app:fusionrule} details the multi-view combination rule.

\paragraph{Statistics.}
Statistical tests treat the held-out subject or fold as the unit of analysis. Across the nine leave-one-subject-out datasets (8 to 36 subjects each, 131 subjects in total) and on SEED-VIG (21 subjects) and Things-EEG2 (10 subjects), each subject serves as the held-out test fold once; on TUAB and Sleep-EDFx, the benchmark uses ten subject-disjoint folds per seed (Appendix~\ref{app:further}). Models are compared per dataset via a two-sided paired Wilcoxon signed-rank test over held-out units, and pooled comparisons run the same paired test across all held-out units (161 without alignment, 151 with alignment; Projective requires at least four channels and is undefined on 3-channel BCI~IV-2b and 2-channel Sleep-EDFx, and Relation requires more than two channels). A difference with $p<0.05$ is called significant, and each result is worded as significantly higher, not significantly different, or significantly lower. Differences are in percentage points and, like the $p$-values, are computed from unrounded scores.

\paragraph{Reference rule.}
A unified referencing rule is applied across our views and all released models. Recordings acquired against a CMS/DRL reference and monopolar motor-imagery datasets (where common-average referencing is standard practice) are re-referenced to the common average and scaled by a single label-free dataset constant (the ratio of median window amplitude before and after re-referencing) to preserve physical microvolt scale. All other datasets retain the benchmark's native reference; BCI~IV-2b contains only bipolar derivations and is left unchanged. This rule affects three datasets (BCI~IV-2a, BNCI2015001, and Nakanishi2015) with amplitude-restoration constants of 2.43, 2.23, and 2.49 (Table~\ref{tab:builds}). Because the Relation and Projective operators internally project out the common average during both pretraining and evaluation, they process all recordings directly. In pretraining, recordings acquired under a CMS/DRL reference are likewise average-referenced.

\paragraph{Dataset versions.}
\label{app:builds}
Table~\ref{tab:builds} lists the raw data of every dataset and their preparation. The BNCI datasets and Nakanishi2015 are loaded through MOABB 1.5.0, EEGMat and CHB-MIT from PhysioNet (version 1.0.0), and SEED from the publisher's \texttt{Preprocessed\_EEG} release (200\,Hz, session~1, as in the benchmark). Seven of the nine datasets are prepared with the benchmark's released generator scripts. The other two are prepared with our own MOABB script: Nakanishi2015, for which the benchmark releases no generator, and BCI~IV-2b, whose filter and window differ from the benchmark's. Under MOABB 1.5.0 the upstream session names changed, so three of the benchmark's scripts could not find their target session; we alias the first session to the expected name. The benchmark's generators apply no notch filter (its MOABB generators band-pass at 0.1--75\,Hz), and our two datasets are band-passed at 0.5--45\,Hz by MOABB. The preparation scripts are included in the public code release.

On CHB-MIT, we correct a parsing error in the benchmark's public generator script, which dropped 2{,}404 windows. In 20 lines of the PhysioNet annotation summaries, the colon is followed by two or three spaces; the original script silently skipped those lines and misaligned subsequent start/end pairs, omitting 23 seizures and mislabeling 831 inter-ictal windows as ictal. Correcting only this parse gives 29{,}841 windows against the benchmark's 29{,}840, and the per-subject training counts match the benchmark's table. Both \method{} and all released models are evaluated on the corrected CHB-MIT split.

\begin{table}[htbp]
\centering\small

\setlength{\tabcolsep}{3pt}
\caption{\textbf{Evaluation datasets as prepared.}
Subjects: number of held-out subjects. Generator: the benchmark's released
script or our own MOABB script. Reference: the benchmark's, or the common
average multiplied by one label-free constant. Size: windows \(\times\)
channels \(\times\) samples at 256\,Hz.}
\label{tab:builds}
\resizebox{\linewidth}{!}{%
\begin{tabular}{@{}lrlllll@{}}
\toprule
Dataset & Subjects & Raw version & Generator & Filter & Reference & Size \\
\midrule
BCI IV-2a & 9 & MOABB 1.5.0 & benchmark's & 0.1--75\,Hz, no notch & average \(\times\) constant & 2{,}592 \(\times\) 22 \(\times\) 1{,}024 \\
BCI IV-2b & 9 & MOABB 1.5.0 & own script & 0.5--45\,Hz (MOABB) & as recorded (bipolar) & 1{,}400 \(\times\) 3 \(\times\) 1{,}024 \\
BNCI2015001 & 12 & MOABB 1.5.0 & benchmark's & 0.1--75\,Hz, no notch & average \(\times\) constant & 2{,}400 \(\times\) 13 \(\times\) 1{,}280 \\
BNCI2014008 & 8 & MOABB 1.5.0 & benchmark's & 0.1--75\,Hz, no notch & benchmark's & 33{,}600 \(\times\) 8 \(\times\) 256 \\
BNCI2014009 & 10 & MOABB 1.5.0 & benchmark's & 0.1--75\,Hz, no notch & benchmark's & 5{,}760 \(\times\) 16 \(\times\) 256 \\
Nakanishi2015 & 9 & MOABB 1.5.0 & own script & 0.5--45\,Hz (MOABB) & average \(\times\) constant & 1{,}620 \(\times\) 8 \(\times\) 1{,}024 \\
EEGMat & 36 & PhysioNet 1.0.0 & benchmark's & benchmark's, no notch & benchmark's & 1{,}080 \(\times\) 19 \(\times\) 1{,}024 \\
SEED & 15 & \texttt{Preprocessed\_EEG} & benchmark's & benchmark's, no notch & benchmark's & 50{,}910 \(\times\) 62 \(\times\) 256 \\
CHB-MIT & 23 & PhysioNet 1.0.0 & benchmark's, parse corrected & benchmark's, no notch & benchmark's & 29{,}841 windows \\
\bottomrule
\end{tabular}}
\end{table}

\paragraph{Windows and splits.}
MOABB defines each window by offsets from the trial interval of the dataset. BCI~IV-2b
is read at 3 to 7\,s; BNCI2014008 is read unshifted, BNCI2014009 as
one-second epochs and BNCI2015001 over five-second trials
(Table~\ref{tab:builds}); Nakanishi2015 windows are shifted by 0.15\,s and stay inside the
stimulation period. For the datasets that the benchmark splits into training and test trials
(CHB-MIT, SEED), a leave-one-subject-out fold trains on the other subjects'
training trials and tests on the held-out subject's test trials.

\paragraph{Alignment.}
Results are split by alignment. In the aligned frozen-feature evaluations, features are standardized per subject.
Fine-tuning inputs instead use signal-level Euclidean alignment \citep{he2020ea},
whitening per subject. These are distinct operations, each using that subject's
own unlabeled trials, the held-out subject included. Aligned results are therefore transductive; the
frozen ones are compared with released encoders whose features are
standardized in the same way, and Table~\ref{tab:main} also lists the
benchmark's two models that use Euclidean alignment.

\paragraph{Per-subject standardization.}
Per-subject feature standardization sets every feature column to zero mean and unit variance across the unlabeled trials of each individual subject prior to linear classification, removing inter-subject baseline shifts. Because this operation uses the same unlabeled per-subject trial statistics as Euclidean alignment, we report it alongside our primary unaligned evaluations across all nine datasets for \method{}, its two controls (random encoders and operators), and five released encoders (CBraMod, EEGPT, LaBraM, ST-EEGFormer, and LUNA, standardized after count-sketch projection where applicable).

\begin{figure}[!htbp]
\centering

\includegraphics[width=\linewidth]{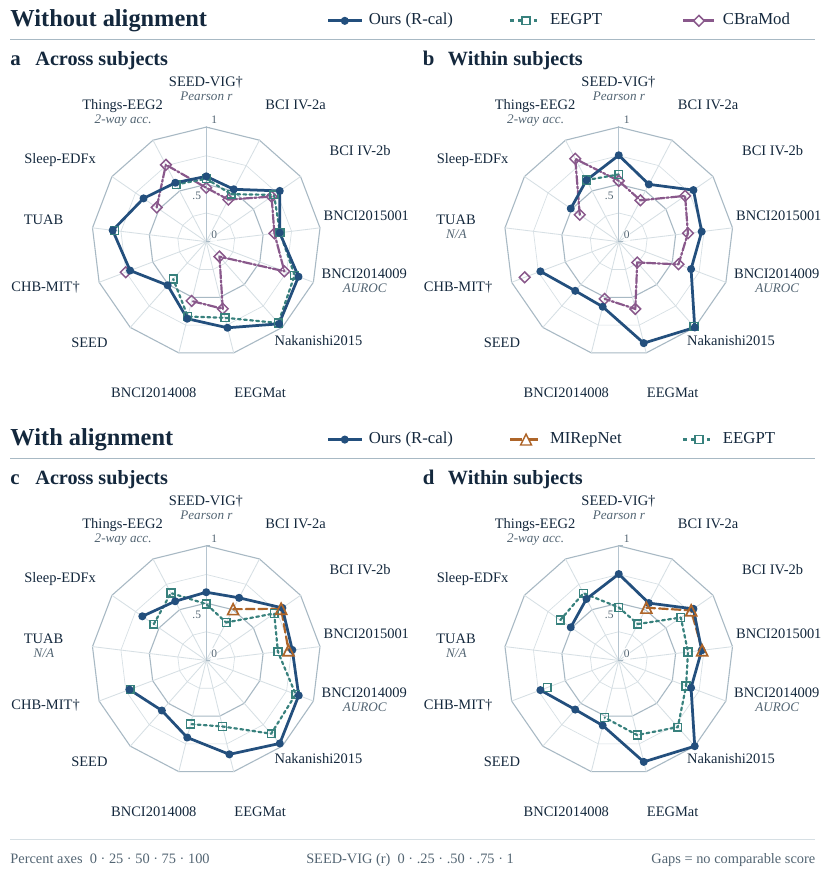}
\caption{\textbf{Frozen decoding across 13 datasets with and without alignment.} Above, R-cal and EEGPT use matched ridge readouts, and CBraMod uses the published unaligned Compass probe \mbox{\citep{compass}}. Below, R-cal standardizes features per subject, and published EEGPT and MIRepNet use signal-level Euclidean alignment. Axes show balanced accuracy (\%) unless labeled otherwise. Gaps mark unavailable or unmatched scores. \(\dagger\)Published CHB-MIT and SEED-VIG scores use different source cohorts from the local evaluations.}
\label{fig:aligned-frozen}
\end{figure}

\paragraph{Published results.}
Published baseline numbers are taken directly from the tables of EEG-FM-Compass \citep{compass}. For each dataset and evaluation setting, we compare against the highest score among the twelve foundation models evaluated by the benchmark. In the aligned setting, the benchmark applies Euclidean alignment only to EEGPT \citep{eegpt} and MIRepNet \citep{mirepnet} (motor imagery only). Figure~\ref{fig:aligned-frozen} compares frozen decoding with and without alignment across all thirteen datasets. On SEED, published benchmark scores report standard accuracy; on its balanced three-class split, standard and balanced accuracy differ by less than 0.2 points. The \emph{Trad.} column in Table~\ref{tab:main} reports the benchmark's task-specific decoders trained from scratch: CSP with LDA on motor imagery, EEGMat, and SEED; xDAWN with LDA on BNCI2014008 and BNCI2014009; TRCA on Nakanishi2015; and spectral power with an SVM on CHB-MIT. To control for differences in classification heads, we also evaluate released foundation-model encoders directly under our unified ridge readout, as described below.

\paragraph{Released models under the same readout.}
We apply our closed-form ridge readout unchanged to the frozen pretrained encoders of eleven released foundation models (twelve checkpoints in total): ten from the EEG-FM-Compass suite (CBraMod \citep{cbramod}, EEGPT \citep{eegpt}, LaBraM \citep{labram}, LUNA \citep{luna}, BENDR \citep{bendr}, BIOT \citep{biot}, Neuro-GPT \citep{neurogpt}, TFM-Tokenizer \citep{tfmtokenizer}, BrainOmni \citep{brainomni} in Tiny and Base sizes, and SingLEM \citep{singlem}) plus ST-EEGFormer \citep{steegformer} (EEGMamba \citep{eegmamba} is not included, and MIRepNet \citep{mirepnet} is restricted to motor imagery). All released models share the identical referencing rule, corrected CHB-MIT annotations, and paired Wilcoxon testing protocol.

For models whose benchmark probes train a supervised channel-mixing layer ahead of the frozen encoder (BENDR, BIOT, Neuro-GPT, and TFM-Tokenizer), we replace the learned mixer with a fixed label-free spatial mapping so that all features remain frozen: spherical-spline interpolation onto each model's canonical montage for BENDR, BIOT, and Neuro-GPT (using differences of interpolated electrodes for BIOT's bipolar channels, or native bipolar pairs on CHB-MIT), and per-channel encoding for TFM-Tokenizer. BrainOmni receives each monopolar electrode at its canonical 3D coordinate and each bipolar derivation at the midpoint of its two electrodes. Two behaviors of the benchmark's code are corrected at evaluation: for Neuro-GPT we keep the batch-normalization statistics of the checkpoint, which the benchmark's loader alters with one forward pass in training mode, and for BrainOmni we switch off the attention dropout, which stays active in the benchmark's code. Both the fixed channel maps and outputs under the unmodified benchmark code are archived with the evaluation scripts.

To match the maximum feature dimension of our widest view (32{,}768 columns), released encoder outputs exceeding 32{,}768 dimensions are projected to 32{,}768 via the same fixed count sketch (identical hash and seed) prior to fitting the ridge classifier. This cap applies only to ST-EEGFormer (369{,}408 dimensions on SEED) and EEGPT on BNCI2015001 (40{,}960 dimensions); the other encoder outputs are below the cap. The cap moves single scores in both directions (ST-EEGFormer from 91.2\% to 93.1\% on Nakanishi2015 and from 76.4\% to 74.8\% on EEGMat), and the full-width results lead to the same conclusions.

On CHB-MIT, which provides only bipolar derivations, four models are omitted because BENDR and Neuro-GPT require monopolar scalp coordinates and neither the benchmark's public EEGPT adapter nor the released code of ST-EEGFormer accepts bipolar channel names. Following the benchmark's convention, we mark a model with \ddag{} whenever its pretraining corpus includes the evaluation dataset (SEED for EEGPT and LaBraM; BCI~IV-2a and IV-2b for ST-EEGFormer). Multi-encoder combinations are detailed in Appendix~\ref{app:fusionrule}.

\paragraph{Comparability with EEG-FM-Compass.}
\label{app:comparability}
Every departure is listed in
Table~\ref{tab:departures} with its mark in Table~\ref{tab:main}.
The nine datasets and their labels, the
leave-one-subject-out evaluation over all subjects and the \ddag{} mark,
for a model whose pretraining corpus includes an evaluation dataset, are
the benchmark's; the corpus of \method{} includes none. The readout, the reference rule, the preparation of two datasets, the
CHB-MIT parse and the metric on BNCI2014009 depart from it, in the same way
for our model and for the released models.

\begin{table}[htbp]
\centering\small

\caption{\textbf{Departures from EEG-FM-Compass.}}
\label{tab:departures}
\begin{tabularx}{\linewidth}{@{}>{\raggedright}X>{\raggedright}p{2.0cm}>{\raggedright\arraybackslash}p{1.9cm}@{}}
\toprule
Departure & Mark & Details \\
\midrule
The published SEED results are plain accuracy & -- & Published results \\
Wide encoder features pass a fixed count-sketch projection & -- & Benchmark
protocol \\
One ridge readout, fitted on the training subjects of each fold, reads every
view and every released model in place of the benchmark's trained probe & -- &
Frozen linear readout \\
The five pretrained views are combined by one rule fitted on the training
subjects; released encoders are combined by the same rule & -- &
Appendix~\ref{app:fusionrule} \\
Outputs of released encoders wider than 32{,}768 dimensions are reduced to
32{,}768 by the count sketch of our views & -- & Released models \\
Recordings against a CMS/DRL reference and monopolar motor-imagery
recordings are re-referenced to the common average and multiplied by one
label-free constant per dataset, for every model & -- & Reference rule \\
For BENDR, BIOT, Neuro-GPT and TFM-Tokenizer a fixed channel map replaces
the channel-mixing layer that the benchmark's probe trains; the evaluation
mode of Neuro-GPT and BrainOmni is corrected & -- & Released models \\
BCI~IV-2b and Nakanishi2015 are prepared with our own MOABB script & -- & Dataset
versions \\
CHB-MIT is prepared with the corrected parse of the seizure annotations and
holds 29{,}841 windows against the benchmark's 29{,}840 &
mark \(^{*}\) in Table~\ref{tab:main} & Dataset versions \\
BNCI2014009 is scored by AUROC for combined models, fine-tuned encoders and
the comparison with released models & AUROC & Frozen linear readout \\

\bottomrule
\end{tabularx}
\end{table}

\FloatBarrier
\section{Readouts that use several views}
\label{app:rules}
This appendix describes how the views are combined. The benchmark
defines no readout for several representations at once, and under its fixed
training budget its probe reads concatenated feature sets poorly, scoring
33.3\% on the 17{,}690 columns of the five operator feature sets of
BCI~IV-2a, near the 25\% chance level. Every view and every released encoder
is therefore read by the ridge readout of Appendix~\ref{app:eval}, and one
combination rule, fitted on the training subjects of each fold, combines
these readouts.

\subsection{The combination rule}
\label{app:fusionrule}
Across all datasets, a single probability-level fusion rule combines the five views into one model. In each leave-one-subject-out fold, an independent ridge readout is fitted on the frozen training-subject features of each view (Appendix~\ref{app:eval}). The readouts are combined at the level of class probabilities: the probabilities of each view are calibrated with one scalar temperature, and the views are then combined by a weighted average. The temperature is needed because ridge probabilities are not calibrated, so weights fitted to them would put almost all weight on one view on some datasets. Under \emph{calibrated weights}, both the per-view temperatures and the simplex weights (non-negative, summing to one) are fitted on out-of-fold predictions within the training subjects of the fold, using no test-subject data. Under \emph{equal weights}, all available views receive identical weight; we report both variants side by side.

In its standard configuration, \method{} applies this rule exclusively to the five pretrained views (using the autoencoder checkpoints for Frequency, Relation, and Projective, with the 25\%-masked checkpoints reported alongside; on 3-channel BCI~IV-2b, Projective is omitted). To isolate the contributions of the observation spaces, the encoder architectures, and pretraining at the system level, we construct matched control combinations using the identical fusion rule: (i) the five operators alone, (ii) the five randomly initialized encoders alone, (iii) the pretrained views augmented with the operators, and (iv) the pretrained views augmented with both operators and random encoders (Table~\ref{tab:fusion-six}).

The five pretrained views are sufficient. Pooled over the nine datasets with calibrated weights, the model is 2.6 points above the operators alone ($p=4\times10^{-5}$) and 1.0 point above the randomly initialized encoders ($p=0.018$), so about 1 of the 2.6 points comes from pretraining; with equal weights the two differences are 1.9 and 0.3 points, the second not significant. Adding the operators, or the operators and the randomly initialized encoders, does not change the model significantly ($+0.2$ points with calibrated weights, $p\ge0.22$). On single datasets, these larger configurations are significantly higher only on BNCI2014009 (by 0.4 and 0.7 AUROC points) and, with the operators, on BNCI2014008 (by 0.5 points), and lower on none. They also cost more, with two and three times as many per-view readouts; the operators add no encoder computation, because they are already computed as encoder inputs, whereas the randomly initialized encoders double it.

\begin{table}[htbp]
\centering\small

\setlength{\tabcolsep}{5pt}
\caption{\textbf{The five pretrained views are sufficient, and the operators
and randomly initialized encoders serve as controls} (combination rule,
frozen, leave-one-subject-out; nine datasets pooled, 131 held-out subjects;
balanced accuracy, AUROC on BNCI2014009; difference in points, paired
Wilcoxon \(p\) in parentheses).}
\label{tab:fusion-six}
\begin{tabularx}{\linewidth}{@{}>{\raggedright\arraybackslash}Xll@{}}
\toprule
Difference & Calibrated weights & Equal weights \\
\midrule
\multicolumn{3}{@{}l}{\emph{Autoencoder versions (our model)}} \\
Pretrained views only \(-\) operators only & \(+2.6\) (\(4\times10^{-5}\)) & \(+1.9\) (0.017) \\
Pretrained views only \(-\) random initialization only & \(+1.0\) (0.018) & \(+0.3\) (0.67) \\
Pretrained views and operators \(-\) pretrained views only & \(+0.2\) (0.31) & \(+0.2\) (0.46) \\
Pretrained views, operators and random initialization \(-\) pretrained views only & \(+0.2\) (0.22) & \(+0.6\) (0.10) \\
\multicolumn{3}{@{}l}{\emph{Masked versions}} \\
Pretrained views only \(-\) operators only & \(+1.8\) (\(8\times10^{-4}\)) & \(+1.6\) (0.021) \\
Pretrained views only \(-\) random initialization only & \(+0.2\) (0.42) & \(-0.1\) (0.64) \\
\bottomrule
\end{tabularx}
\end{table}

The same rule combines released encoders. Each released encoder has
its own ridge readout on its frozen features (Appendix~\ref{app:eval}). The
combination of the five released encoders applies the rule to these
readouts. Adding our views applies it to these readouts together with those
of our five pretrained views, with the weights refitted on the
training subjects. On CHB-MIT the combination contains three released
encoders, because neither the benchmark's public EEGPT adapter nor the
released code of ST-EEGFormer accepts its bipolar channel names. A
combination is marked \ddag{} on a dataset if it contains an
encoder whose pretraining corpus includes that dataset. We also add a
single view of ours to a single released encoder, in 35 cases: each of the
five encoders with seven dataset--view pairs fixed before any result was seen
(Frequency on Nakanishi2015; Frequency and Dynamics on BCI~IV-2a,
BCI~IV-2b and BNCI2015001).

\FloatBarrier
\section{Complete results}
\label{app:tables}
\label{app:v2-tables}
Unless noted otherwise, tables in this appendix report the nine leave-one-subject-out datasets (131 held-out subjects; full per-encoder tables for TUAB, Sleep-EDFx, SEED-VIG, and Things-EEG2 appear in Appendix~\ref{app:further}, while Tables~\ref{tab:v2-finetune} and~\ref{tab:v2-within} include all thirteen datasets). Unless full fine-tuning is specified, encoders are frozen and each view is decoded by a linear ridge classifier fitted on the training subjects of the fold across three variants: the pretrained encoder, the matched randomly initialized encoder, and the standalone operator. For Frequency, Relation, and Projective, we report both the full-output autoencoder version (AE, used in the primary model) and the 25\%-masked version. Multi-view models combine the five pretrained views using the probability-level rule of Appendix~\ref{app:fusionrule} (with calibrated weights unless equal weights are noted). All point differences and two-sided paired Wilcoxon signed-rank $p$-values ($p<0.05$ termed significant) are computed from unrounded subject scores, and CHB-MIT uses the corrected 29{,}841-window split (Appendix~\ref{app:builds}). Within-subject results follow the fine-tuning tables (Table~\ref{tab:v2-within}).

\paragraph[Every view and dataset]{Every view and dataset.}
Table~\ref{tab:v2-ridge} reports single-view accuracy for all three variants across all nine datasets, and Table~\ref{tab:v2-probe} summarizes the pooled differences. As expected from their invariance properties, individual views specialize by paradigm rather than serving all tasks uniformly: Relation and Projective are not designed to resolve narrowband SSVEP stimulation frequencies (Nakanishi2015), whereas phase-invariant Frequency and Relation discard the signed waveform morphology required for P300 detection (BNCI2014008 and BNCI2014009). Fitting view weights on the training subjects of each dataset automatically down-weights views whose invariances discard task-relevant cues.

\begin{table}[htbp]
\centering\small

\caption{\textbf{Every view alone: three variants on every
dataset} (frozen encoders, one ridge readout per view,
leave-one-subject-out; balanced accuracy, \%, mean over held-out subjects).
Top: Waveform, trained by masked reconstruction, and Dynamics, trained by
forecasting the change of the signal. Bottom: Frequency, Relation and
Projective; Op.: operator; Random: random initialization; AE: the
autoencoder version, which the model uses; Masked: the masked version.
\(\uparrow\) / \(\downarrow\): the pretrained encoder is significantly
higher / lower than its random initialization. Projective needs at least
four channels and is undefined (n/a) on BCI~IV-2b.}
\label{tab:v2-ridge}
\setlength{\tabcolsep}{6pt}
\begin{tabular}{@{}lrrrrrr@{\hspace{8pt}}}
\toprule
& \multicolumn{3}{c}{Waveform} & \multicolumn{3}{c}{Dynamics} \\
\cmidrule(lr){2-4}\cmidrule(lr){5-7}
Dataset & Operator & Random init. & Pretrained & Operator & Random init. & Pretrained \\
\midrule
BCI IV-2a & 37.3 & 49.3 & 43.2\rlap{$\downarrow$} & 40.5 & 43.0 & 51.5\rlap{$\uparrow$} \\
BCI IV-2b & 65.7 & 70.8 & 73.6 & 73.2 & 72.2 & 77.6 \\
BNCI2015001 & 56.6 & 62.1 & 62.0 & 54.2 & 61.7 & 66.2 \\
BNCI2014009 & 74.8 & 75.2 & 74.4 & 67.6 & 75.1 & 75.6 \\
Nakanishi2015 & 30.4 & 92.7 & 92.0 & 19.8 & 94.8 & 92.1\rlap{$\downarrow$} \\
EEGMat & 62.9 & 63.0 & 65.1 & 68.7 & 61.4 & 72.2\rlap{$\uparrow$} \\
BNCI2014008 & 69.4 & 69.0 & 68.7 & 63.4 & 68.8 & 68.7 \\
SEED & 33.5 & 42.0 & 47.2\rlap{$\uparrow$} & 45.4 & 48.2 & 51.0 \\
CHB-MIT & 64.3 & 55.9 & 60.5 & 64.4 & 65.2 & 67.7 \\
\bottomrule
\end{tabular}

\medskip
\setlength{\tabcolsep}{4pt}
\resizebox{\linewidth}{!}{%
\begin{tabular}{@{}lrrrr@{\hspace{14pt}}rrrr@{\hspace{14pt}}rrrr@{\hspace{7pt}}}
\toprule
& \multicolumn{4}{c}{Frequency} & \multicolumn{4}{c}{Relation} & \multicolumn{4}{c}{Projective} \\
\cmidrule(r){2-5}\cmidrule(r){6-9}\cmidrule(r){10-13}
Dataset & Op. & Random & AE & Masked & Op. & Random & AE & Masked & Op. & Random & AE & Masked \\
\midrule
BCI IV-2a & 35.6 & 33.2 & 32.8 & 34.1 & 41.2 & 41.7 & 40.9 & 41.2 & 30.1 & 26.8 & 27.9 & 27.7 \\
BCI IV-2b & 68.3 & 66.3 & 65.6 & 67.6 & 66.9 & 67.3 & 67.0 & 67.3 & n/a & n/a & n/a & n/a \\
BNCI2015001 & 58.2 & 59.7 & 59.6 & 59.6 & 60.8 & 61.0 & 60.8 & 61.4 & 62.8 & 59.3 & 59.2 & 59.0 \\
BNCI2014009 & 53.2 & 52.1 & 52.5 & 51.6 & 53.1 & 52.8 & 52.5 & 52.0 & 52.6 & 59.6 & 60.3 & 60.7 \\
Nakanishi2015 & 94.1 & 95.0 & 95.0 & 95.0 & 16.7 & 16.5 & 17.4 & 18.8\rlap{$\uparrow$} & 8.3 & 9.1 & 10.1 & 9.8 \\
EEGMat & 72.3 & 69.1 & 66.9 & 69.5 & 75.1 & 77.8 & 76.2 & 74.9\rlap{$\downarrow$} & 61.5 & 55.6 & 62.6\rlap{$\uparrow$} & 64.6\rlap{$\uparrow$} \\
BNCI2014008 & 53.8 & 52.6 & 53.6\rlap{$\uparrow$} & 52.2 & 53.3 & 53.4 & 52.6 & 52.4 & 52.8 & 56.9 & 57.8 & 57.9\rlap{$\uparrow$} \\
SEED & 46.7 & 48.1 & 46.5 & 46.8 & 37.9 & 39.5 & 40.0 & 38.9 & 38.7 & 37.5 & 37.9 & 37.5 \\
CHB-MIT & 68.1 & 64.3 & 65.1 & 64.4 & 67.4 & 67.4 & 68.0 & 68.4 & 71.9 & 68.4 & 71.1 & 70.9 \\
\bottomrule
\end{tabular}}
\end{table}

\begin{table}[htbp]
\centering\small

\setlength{\tabcolsep}{8pt}
\caption{\textbf{Single views pooled over the nine
datasets} (frozen
encoders, one ridge readout per view, leave-one-subject-out; 131 held-out
subjects, 122 for Projective; differences in points, Wilcoxon \(p\) in
parentheses).}
\label{tab:v2-probe}
\begin{tabular}{@{}lll@{}}
\toprule
View & Pretrained \(-\) random init. & Pretrained \(-\) operator \\
\midrule
Waveform & \(+1.6\) (0.14) & \(+7.1\) (\(3\times10^{-5}\)) \\
Dynamics & \(+5.0\) (\(6\times10^{-7}\)) & \(+10.2\) (\(3\times10^{-11}\)) \\
Frequency, autoencoder & \(-0.6\) (0.54) & \(-2.3\) (\(3\times10^{-4}\)) \\
Frequency, masked & \(+0.1\) (0.45) & \(-1.6\) (0.004) \\
Relation, autoencoder & \(-0.4\) (0.61) & \(+0.6\) (0.79) \\
Relation, masked & \(-0.7\) (0.13) & \(+0.3\) (0.86) \\
Projective, autoencoder & \(+2.9\) (\(1\times10^{-5}\)) & \(+0.6\) (0.14) \\
Projective, masked & \(+3.4\) (\(5\times10^{-6}\)) & \(+1.1\) (0.06) \\
\bottomrule
\end{tabular}
\end{table}

\paragraph[The model on every dataset]{The model on every dataset.}
Table~\ref{tab:v2-model} gives the model of five views and its two controls on every dataset without per-subject standardization. The pretrained model is then significantly higher than the operators alone on four of nine datasets and lower on none, and significantly higher than its random initialization on CHB-MIT. Pooled over the nine datasets, it is 1.0 point above its random initialization with calibrated weights (\(p=0.018\)) and 0.3 points with equal weights (\(p=0.67\)), and 2.6 and 1.9 points above the operators (\(p=4\times10^{-5}\) and 0.017); the masked versions are 0.2 and \(-0.1\) points above their random initialization (\(p=0.42\) and 0.64) and 1.8 and 1.6 points above the operators (\(p=8\times10^{-4}\) and 0.021). Among single views without standardization, pooled over the same subjects, the pretrained encoder minus its random initialization is \(+5.0\) points for Dynamics (\(p=6\times10^{-7}\)), \(+2.9\) for Projective (\(p=1\times10^{-5}\)), \(+1.6\) for Waveform (\(p=0.14\)), \(-0.6\) for Frequency (\(p=0.54\)), and \(-0.4\) for Relation (\(p=0.61\)); the pretrained encoder minus its operator is \(+10.2\) (\(p=3\times10^{-11}\)), \(+0.6\) (\(p=0.14\)), \(+7.1\) (\(p=3\times10^{-5}\)), \(-2.3\) (\(p=3\times10^{-4}\)), and \(+0.6\) points (\(p=0.79\)), respectively (Table~\ref{tab:v2-probe}). Standardization thus raises the gain of pretraining most for Dynamics and Waveform (Table~\ref{tab:decomp}).

\begin{table}[htbp]
\centering\small

\setlength{\tabcolsep}{3.8pt}
\caption{\textbf{The model of five views and its two controls on every
dataset} (calibrated weights; frozen encoders, ridge readout,
leave-one-subject-out; balanced accuracy, \%, AUROC on BNCI2014009;
differences in points, Wilcoxon \(p\) in parentheses). Pooled: over all
held-out subjects of the nine datasets, with calibrated and with equal
weights.}
\label{tab:v2-model}
\begin{tabular}{@{}lrrrll@{}}
\toprule
Dataset & Pretrained & Random init. & Operator & Pretrained \(-\) random init. & Pretrained \(-\) operator \\
\midrule
BCI IV-2a & 51.6 & 51.2 & 44.4 & \(+0.4\) (0.82) & \(+7.3\) (0.039) \\
BCI IV-2b & 78.0 & 73.3 & 72.3 & \(+4.6\) (0.20) & \(+5.6\) (0.012) \\
BNCI2015001 & 64.6 & 64.9 & 61.8 & \(-0.3\) (0.92) & \(+2.8\) (0.096) \\
BNCI2014009 & 86.1 & 86.2 & 85.8 & \(-0.1\) (0.77) & \(+0.3\) (0.63) \\
Nakanishi2015 & 95.8 & 96.5 & 94.1 & \(-0.7\) (0.19) & \(+1.7\) (0.016) \\
EEGMat & 77.4 & 77.6 & 75.6 & \(-0.2\) (0.85) & \(+1.9\) (0.32) \\
BNCI2014008 & 69.2 & 69.3 & 69.5 & \(-0.0\) (0.95) & \(-0.2\) (0.55) \\
SEED & 50.8 & 48.8 & 42.8 & \(+2.0\) (0.064) & \(+8.1\) (0.005) \\
CHB-MIT & 71.1 & 68.2 & 72.0 & \(+2.8\) (0.016) & \(-0.9\) (0.48) \\
\midrule
Pooled, calibrated & & & & \(+1.0\) (0.018) & \(+2.6\) (\(4\times10^{-5}\)) \\
Pooled, equal & & & & \(+0.3\) (0.67) & \(+1.9\) (0.017) \\
\bottomrule
\end{tabular}
\end{table}

\paragraph[Per-subject standardization]{Per-subject standardization.}
Table~\ref{tab:v2-subjstd} gives the model of Table~\ref{tab:decomp} on every dataset, with each subject's features standardized before the readout (Appendix~\ref{app:eval}). The gain of the pretrained model over the randomly initialized one is then significant with calibrated and with equal weights: pooled over the nine datasets it is $+1.3$ ($p=1\times10^{-4}$) and $+1.4$ points ($p=6\times10^{-5}$), against $+1.0$ and $+0.3$ without standardization, and the pretrained model is significantly higher on four of the nine datasets and lower on none. The masked variants give the same counts. When each view is evaluated alone under the same standardization, the pretrained encoder is significantly higher than its random initialization on three datasets for Waveform, seven for Dynamics, two for Frequency, none for Relation, and three of eight for Projective. It is significantly lower on one dataset for Waveform, one for Frequency, and two for Relation, and not significantly different on the rest.

\begin{table}[htbp]
\centering\small

\setlength{\tabcolsep}{3.8pt}
\caption{\textbf{The model under per-subject standardization} (model of five
views, calibrated weights; frozen encoders, ridge readout,
leave-one-subject-out; balanced accuracy, \%, AUROC on BNCI2014009;
differences in points, Wilcoxon \(p\) in parentheses). Pooled: over all
held-out subjects of the nine datasets, with calibrated and with equal
weights.}
\label{tab:v2-subjstd}
\begin{tabular}{@{}lrrrll@{}}
\toprule
Dataset & Pretrained & Random init. & Operator & Pretrained \(-\) random init. & Pretrained \(-\) operator \\
\midrule
BCI IV-2a & 61.7 & 58.5 & 53.4 & \(+3.2\) (0.13) & \(+8.3\) (0.004) \\
BCI IV-2b & 80.7 & 76.7 & 75.7 & \(+4.0\) (0.031) & \(+5.0\) (0.008) \\
BNCI2015001 & 75.7 & 72.5 & 71.1 & \(+3.1\) (0.041) & \(+4.6\) (0.016) \\
BNCI2014009 & 86.3 & 86.3 & 86.6 & \(+0.1\) (1.0) & \(-0.3\) (0.56) \\
Nakanishi2015 & 96.8 & 96.8 & 95.4 & \(+0.0\) (0.56) & \(+1.4\) (0.055) \\
EEGMat & 84.4 & 84.8 & 83.5 & \(-0.4\) (0.64) & \(+0.9\) (0.57) \\
BNCI2014008 & 69.3 & 68.9 & 68.5 & \(+0.4\) (0.20) & \(+0.9\) (0.15) \\
SEED & 58.4 & 56.4 & 57.3 & \(+2.0\) (0.026) & \(+1.1\) (0.36) \\
CHB-MIT & 71.7 & 70.0 & 69.6 & \(+1.7\) (0.007) & \(+2.1\) (0.007) \\
\midrule
Pooled, calibrated & & & & \(+1.3\) (\(1\times10^{-4}\)) & \(+2.2\) (\(7\times10^{-6}\)) \\
Pooled, equal & & & & \(+1.4\) (\(6\times10^{-5}\)) & \(+1.6\) (0.012) \\
\bottomrule
\end{tabular}
\end{table}

\paragraph[Full fine-tuning]{Full fine-tuning.}
Table~\ref{tab:v2-finetune} compares full fine-tuning of the
Dynamics encoder from its pretrained weights and from its random
initialization, with the benchmark's recipe, without and
with the benchmark's Euclidean alignment. Under leave-one-subject-out across all training subjects (top, three seeds), without alignment no difference
between the two is significant on any dataset (\(-1.8\) to \(+0.9\) points). With alignment
the pretrained encoder is significantly higher on BNCI2015001 (\(+1.7\),
\(p=0.036\)) and the randomly initialized one on BNCI2014009 (by 1.1 AUROC
points, \(p=0.002\)) and on CHB-MIT (by 4.3 points, \(p=7\times10^{-5}\)), where alignment raises the randomly initialized encoder (67.3 to 69.9) and lowers the pretrained one (68.2 to 65.6). Epoch-by-epoch optimization trajectories confirm that both initializations converge to near-zero training loss and saturate training readout performance within the 20-epoch schedule (Appendix~\ref{app:trajectories}, Figure~\ref{fig:app-finetune-curves}), indicating that end-to-end supervised updates across all training subjects overwrite the frozen initialization difference. By contrast, when fine-tuning is performed within subject on each subject's calibration trials across the same nine datasets (middle, seed 0), the pretrained Dynamics encoder outperforms random initialization by \(+10.1\) points pooled over the 131 subjects without alignment (\(p=7\times10^{-9}\)) and by \(+14.4\) points with alignment (\(p=2\times10^{-12}\); \(+14.7\) points if BNCI2014009 is also scored by balanced accuracy, \(p=1\times10^{-13}\)), with significant gains of \(+16.2\) to \(+24.3\) points on BNCI2015001 and EEGMat and \(+9.7\) on CHB-MIT without alignment, and \(+4.0\) to \(+33.8\) points across five datasets (BCI~IV-2a, BNCI2015001, EEGMat, BNCI2014008, and CHB-MIT, plus \(+2.8\) points in balanced accuracy on BNCI2014009, \(p=0.031\)) with alignment, and no significant decrease on any dataset. Likewise, on TUAB, Sleep-EDFx, Things-EEG2, and SEED-VIG under the benchmark's within-subject and 10\%-subject protocols (bottom, seed 0), across the 16 endpoint evaluations on Sleep-EDFx, SEED-VIG (RMSE and \(r\)), and Things-EEG2 (cross- and within-subject, without and with alignment), the pretrained encoder achieves a better point estimate than random initialization in 13 of 16 evaluations and is significantly better in 10 of 16 (\(+1.1\) points, \(p=0.031\), and \(+0.7\) points, \(p=0.063\), across 6 folds on Sleep-EDFx cross-subject; \(+4.3\) and \(+4.5\) points on Sleep-EDFx within-subject, \(p\le6\times10^{-7}\); \(+5.0\) points on Things-EEG2 within-subject without alignment, \(p=0.008\); \(-0.031\) and \(-0.030\) RMSE and \(+0.25\) to \(+0.26\) in \(r\) on SEED-VIG within-subject, \(p\le0.006\); and \(-0.031\) RMSE and \(+0.13\) in \(r\) on SEED-VIG across subjects without alignment, \(p\le0.011\), plus non-significant leads of \(-0.004\) RMSE and \(+0.03\) in \(r\) with alignment, \(p\ge0.26\)), while full-cohort 3-fold cross-subject TUAB without alignment (\(-0.8\) points across 3 folds) and Things-EEG2 cross-subject (\(-1.4\) and \(-1.2\) points, \(p\ge0.50\)) do not differ significantly, and Things-EEG2 within-subject with Euclidean alignment favors random initialization (\(-11.3\) points, \(p=0.012\)).

\begin{table}[htbp]
\centering\small

\setlength{\tabcolsep}{3.5pt}\renewcommand{\arraystretch}{0.86}
\caption{\textbf{Full fine-tuning of the Dynamics encoder from its
pretrained and its random initialization} (the
benchmark's default recipe, identical for both initializations;
balanced accuracy, \%, AUROC on BNCI2014009, 2-way accuracy on Things-EEG2, RMSE \(\downarrow\) and Pearson \(r\) \(\uparrow\) on SEED-VIG; differences from
unrounded scores, Wilcoxon \(p\) in parentheses). Top: across subjects under leave-one-subject-out (three seeds). Middle: within subject on the same nine datasets (seed 0; pooled over 131 subjects). Bottom: TUAB, Sleep-EDFx, Things-EEG2, and SEED-VIG (seed 0; TUAB cross-subject: 3 outer folds; Sleep-EDFx cross-subject: 6 outer folds; Sleep-EDFx/Things-EEG2/SEED-VIG cross-subject and Sleep-EDFx/SEED-VIG within-subject: 10\% training fraction; Things-EEG2 within-subject: 3/10 split). The right half uses the
benchmark's Euclidean alignment of the signal.}
\label{tab:v2-finetune}
\begin{tabular}{@{}lrrlrrl@{}}
\toprule
& \multicolumn{3}{c}{Without alignment} & \multicolumn{3}{c}{With Euclidean alignment} \\
\cmidrule(lr){2-4}\cmidrule(l){5-7}
Dataset & \makebox[2.2em][r]{Pretrained} & \makebox[2.4em][r]{\shortstack[r]{Random\\init.}} & Difference & \makebox[2.2em][r]{Pretrained} & \makebox[2.4em][r]{\shortstack[r]{Random\\init.}} & Difference \\
\midrule
\multicolumn{7}{@{}l}{\emph{Across subjects (leave-one-subject-out, three seeds)}} \\
BCI IV-2a & 54.6 & 55.2 & \(-0.6\) (0.65) & 58.3 & 61.0 & \(-2.7\) (0.098) \\
BCI IV-2b & 76.4 & 78.2 & \(-1.8\) (0.12) & 80.8 & 80.6 & \(+0.3\) (0.76) \\
BNCI2015001 & 64.7 & 64.8 & \(-0.0\) (0.61) & 68.6 & 66.8 & \(+1.7\) (0.036) \\
BNCI2014009 & 84.7 & 84.9 & \(-0.1\) (0.92) & 84.8 & 86.0 & \(-1.1\) (0.002) \\
Nakanishi2015 & 94.8 & 95.6 & \(-0.8\) (0.15) & 95.0 & 95.9 & \(-0.9\) (0.13) \\
EEGMat & 69.4 & 69.9 & \(-0.5\) (0.93) & 71.5 & 71.6 & \(-0.0\) (0.91) \\
BNCI2014008 & 62.2 & 61.9 & \(+0.3\) (0.38) & 62.3 & 61.9 & \(+0.4\) (0.11) \\
SEED & 49.5 & 49.7 & \(-0.2\) (0.85) & 52.5 & 52.8 & \(-0.2\) (0.33) \\
CHB-MIT & 68.2 & 67.3 & \(+0.9\) (0.51) & 65.6 & 69.9 & \(-4.3\) (\(7\times10^{-5}\)) \\
\midrule
\multicolumn{7}{@{}l}{\emph{Within subject (leave-one-subject-out datasets, seed 0)}} \\
BCI IV-2a & \textbf{50.7} & 36.3 & \(+14.4\) (0.055) & \textbf{60.2} & 40.5 & \(\mathbf{+19.7}\) (0.004) \\
BCI IV-2b & \textbf{70.3} & 64.7 & \(+5.7\) (0.43) & \textbf{76.1} & 75.6 & \(+0.5\) (0.68) \\
BNCI2015001 & \textbf{72.9} & 56.7 & \(\mathbf{+16.2}\) (\(1\times10^{-3}\)) & \textbf{75.7} & 57.0 & \(\mathbf{+18.8}\) (\(1\times10^{-3}\)) \\
BNCI2014009 & \textbf{68.0} & 67.3 & \(+0.7\) (0.63) & 73.2 & 75.0 & \(-1.8\) (0.70) \\
Nakanishi2015 & 86.1 & 99.4 & \(-13.3\) (0.13) & 96.0 & 100.0 & \(-4.0\) (0.25) \\
EEGMat & \textbf{76.2} & 51.9 & \(\mathbf{+24.3}\) (\(2\times10^{-5}\)) & \textbf{96.1} & 62.3 & \(\mathbf{+33.8}\) (\(3\times10^{-7}\)) \\
BNCI2014008 & \textbf{55.1} & 54.1 & \(+1.1\) (0.15) & \textbf{57.9} & 53.9 & \(\mathbf{+4.0}\) (0.008) \\
SEED & 58.6 & 61.6 & \(-3.0\) (0.98) & 58.0 & 58.5 & \(-0.5\) (0.49) \\
CHB-MIT & \textbf{85.6} & 75.9 & \(\mathbf{+9.7}\) (\(5\times10^{-6}\)) & \textbf{81.4} & 68.8 & \(\mathbf{+12.6}\) (\(1\times10^{-5}\)) \\
Pooled (131 subjects) & & & \(\mathbf{+10.1}\) (\(7\times10^{-9}\)) & & & \(\mathbf{+14.4}\) (\(2\times10^{-12}\)) \\
\midrule
\multicolumn{7}{@{}l}{\emph{TUAB, Sleep-EDFx, Things-EEG2, and SEED-VIG: cross- and within-subject fine-tuning (seed 0)}} \\
TUAB (cross, 3 folds) & 81.9 & 82.8 & \(-0.8\) (n/a) & N/A\dag & N/A\dag & N/A\dag \\
Sleep-EDFx (cross, 0.10, 6 folds) & \textbf{69.3} & 68.1 & \(\mathbf{+1.1}\) (0.031) & \textbf{68.3} & 67.5 & \(+0.7\) (0.063) \\
Things-EEG2 (cross, 0.10) & 56.9 & 58.3 & \(-1.4\) (0.56) & 57.1 & 58.3 & \(-1.2\) (0.50) \\
SEED-VIG (cross, 0.10), RMSE & \textbf{0.235} & 0.267 & \(\mathbf{-0.031}\) (0.011) & \textbf{0.260} & 0.263 & \(-0.004\) (0.84) \\
SEED-VIG (cross, 0.10), \(r\) & \textbf{0.42} & 0.29 & \(\mathbf{+0.13}\) (\(7\times10^{-4}\)) & \textbf{0.35} & 0.33 & \(+0.03\) (0.26) \\
Sleep-EDFx (within, 0.10) & \textbf{54.5} & 50.3 & \(\mathbf{+4.3}\) (\(6\times10^{-7}\)) & \textbf{55.2} & 50.6 & \(\mathbf{+4.5}\) (\(2\times10^{-9}\)) \\
Things-EEG2 (within, 3/10) & \textbf{72.6} & 67.6 & \(\mathbf{+5.0}\) (0.008) & 65.2 & 76.5 & \(-11.3\) (0.012) \\
SEED-VIG (within, 0.10), RMSE & \textbf{0.217} & 0.249 & \(\mathbf{-0.031}\) (\(4\times10^{-5}\)) & \textbf{0.222} & 0.252 & \(\mathbf{-0.030}\) (0.006) \\
SEED-VIG (within, 0.10), \(r\) & \textbf{0.24} & \(-0.01\) & \(\mathbf{+0.25}\) (\(7\times10^{-5}\)) & \textbf{0.27} & 0.01 & \(\mathbf{+0.26}\) (\(3\times10^{-5}\)) \\
\bottomrule
\end{tabular}
\end{table}

Table~\ref{tab:v2-ft-rcal} extends end-to-end fine-tuning to all five pretrained views across all 49 dataset--setting cells (seed 0; 4 views on 3-channel BCI~IV-2b, where Projective is undefined; 3 views on 2-channel Sleep-EDFx, where Relation and Projective are undefined). Each view encoder is fine-tuned independently under the benchmark's 20-epoch AdamW schedule, and the calibrated combination rule (\emph{R-cal}) fits temperature and simplex view weights on each fold's inner validation split without accessing test labels. Fusing the five fine-tuned views substantially improves over single-view Dynamics fine-tuning wherever complementary views capture the task's discriminative structure: on EEGMat within subject (\(+19.3\) points without alignment, \(95.6\%\) vs.\ \(76.3\%\), \(p=1\times10^{-6}\); \(+3.5\) points with alignment, \(99.0\%\) vs.\ \(95.5\%\), \(p=0.007\), driven by Relation at \(97.0\%\) and \(98.5\%\)), on SEED-VIG within subject (\(-0.048\) and \(-0.042\) RMSE, \(p\le6\times10^{-4}\); \(+0.30\) and \(+0.22\) in \(r\), \(p\le5\times10^{-5}\)), on BNCI2014009 (\(+1.6\) AUROC points across subjects without and with alignment, \(p=0.002\), and \(+6.0\) points within subject with alignment, \(p=0.004\)), on BCI~IV-2a within subject without alignment (\(+7.4\) points, \(p=0.004\)), and on Nakanishi2015 across subjects with alignment (\(+2.3\) points, \(p=0.016\)). Calibrated weighting also outperforms or matches equal weighting across high-disparity tasks such as BNCI2014009 (\(+5.2\) to \(+9.2\) points, \(p\le0.006\)), BNCI2014008 (\(+4.0\) to \(+9.1\) points), CHB-MIT (\(+3.0\) to \(+5.7\) points, \(p\le0.003\) within subject), and EEGMat (\(+3.4\) points within subject without alignment, \(p=2\times10^{-6}\)).

\begin{table}[htbp]
\centering\scriptsize

\setlength{\tabcolsep}{2.4pt}\renewcommand{\arraystretch}{0.86}
\caption{\textbf{Five-view end-to-end fine-tuning across all 49 dataset--setting cells} (seed 0; balanced accuracy, \%, \(^{a}\)AUROC on BNCI2014009, \(^{b}\)2-way accuracy on Things-EEG2, \(^{c}\)RMSE \(\downarrow\) and Pearson \(r\) \(\uparrow\) on SEED-VIG). \emph{Folds}: evaluated outer folds / total folds. \emph{R-cal} and \emph{Eq.}: calibrated and equal-weight fusion fitted on each fold's validation split. \emph{W, D, F, R, P}: individual fine-tuned Waveform, Dynamics, Frequency, Relation, and Projective views (--: undefined on 2--3 channels). \(\Delta_{\text{Dyn}}\): \emph{R-cal} minus fine-tuned Dynamics on the same folds (Wilcoxon \(p\) in parentheses; bold: \(p<0.05\)).}
\label{tab:v2-ft-rcal}
\resizebox{\linewidth}{!}{%
\begin{tabular}{@{}ll rrrrrrr l @{\hspace{6pt}} l rrrrrrr l@{}}
\toprule
& \multicolumn{9}{c}{Across subjects, fine-tuned} & \multicolumn{9}{c}{Within subject, fine-tuned} \\
\cmidrule(lr){2-10}\cmidrule(l){11-19}
Dataset & Folds & R-cal & Eq. & W & D & F & R & P & \(\Delta_{\text{Dyn}}\) (\(p\)) & Folds & R-cal & Eq. & W & D & F & R & P & \(\Delta_{\text{Dyn}}\) (\(p\)) \\
\midrule
\multicolumn{19}{@{}l}{\emph{Without alignment}} \\
BCI IV-2a & 9/9 & \textbf{56.4} & 52.5 & 53.0 & 55.4 & 33.9 & 38.9 & 24.8 & \(+1.0\) (0.31) & 9/9 & \textbf{53.9} & 54.8 & 42.4 & 46.5 & 37.1 & 49.2 & 26.1 & \(\mathbf{+7.4}\) (0.004) \\
BCI IV-2b & 9/9 & 77.8 & \textbf{81.0} & 77.7 & 78.2 & 71.9 & 65.1 & -- & \(-0.4\) (0.84) & 9/9 & 74.4 & \textbf{76.5} & 69.8 & 67.8 & 59.7 & 72.9 & -- & \(+6.5\) (0.15) \\
BNCI2015001 & 3/12 & 67.0 & 67.5 & 63.8 & 69.3 & 64.7 & 68.8 & \textbf{73.2} & \(-2.3\) (0.50) & 12/12 & 71.8 & \textbf{72.6} & 59.6 & 70.5 & 67.5 & 67.6 & 65.4 & \(+1.3\) (0.32) \\
BNCI2014009\(^{a}\) & 10/10 & \textbf{86.1} & 80.9 & 82.5 & 84.5 & 53.6 & 54.4 & 61.1 & \(\mathbf{+1.6}\) (0.002) & 10/10 & 67.5 & 65.7 & \textbf{68.6} & 67.9 & 51.7 & 51.6 & 58.8 & \(-0.4\) (0.92) \\
Nakanishi2015 & 9/9 & 96.5 & \textbf{96.9} & 95.6 & 94.6 & 94.4 & 17.0 & 9.0 & \(+1.9\) (0.078) & 9/9 & 95.7 & 98.9 & \textbf{99.4} & 87.3 & 92.4 & 31.5 & 13.6 & \(+8.3\) (0.13) \\
EEGMat & 3/36 & 82.2 & 77.8 & 71.1 & 67.8 & 75.6 & \textbf{86.7} & 51.1 & \(+14.4\) (0.25) & 36/36 & 95.6 & 92.2 & 64.1 & 76.3 & 78.1 & \textbf{97.0} & 78.9 & \(\mathbf{+19.3}\) (\(1\times10^{-6}\)) \\
BNCI2014008 & 3/8 & 61.4 & 52.3 & \textbf{61.9} & 61.1 & 50.0 & 50.0 & 52.2 & \(+0.3\) (0.75) & 8/8 & \textbf{55.1} & 51.1 & 54.4 & \textbf{55.1} & 50.5 & 50.7 & 51.4 & \(+0.0\) (0.97) \\
SEED & 3/15 & 46.8 & \textbf{47.7} & 42.2 & 46.4 & 47.4 & 34.7 & 39.0 & \(+0.4\) (0.75) & 15/15 & 58.5 & 57.9 & 53.3 & \textbf{59.7} & 59.0 & 44.9 & 40.7 & \(-1.2\) (0.33) \\
CHB-MIT\(^{*}\) & 3/23 & \textbf{89.7} & 86.7 & 61.9 & 81.8 & 73.5 & 88.9 & 86.2 & \(+7.9\) (1.0) & 23/23 & \textbf{87.4} & 83.9 & 71.9 & 84.0 & 80.2 & 83.8 & 83.0 & \(+3.4\) (0.11) \\
TUAB (0.10) & 3/10 & \textbf{80.5} & 79.6 & 72.0 & 77.1 & 74.3 & 79.6 & 68.1 & \(+3.5\) (0.25) & \multicolumn{9}{c}{N/A\dag} \\
Sleep-EDFx (0.10) & 3/78 & \textbf{69.2} & 68.8 & 62.3 & 67.1 & 67.3 & -- & -- & \(+2.1\) (0.25) & 6/78 & \textbf{71.1} & 70.0 & 64.2 & 63.2 & 71.0 & -- & -- & \(+7.9\) (0.063) \\
Things-EEG2\(^{b}\) & 3/10 & \textbf{61.7} & 59.0 & 60.6 & 59.5 & 50.8 & 50.8 & 54.7 & \(+2.2\) (0.25) & 3/10 & \textbf{74.7} & 70.8 & 71.2 & 71.1 & 51.3 & 51.5 & 64.9 & \(+3.6\) (0.25) \\
SEED-VIG, RMSE\(^{c}\) & 3/21 & 0.212 & \textbf{0.178} & 0.205 & \textbf{0.178} & 0.207 & 0.181 & 0.248 & \(+0.034\) (0.75) & 21/21 & \textbf{0.170} & 0.190 & 0.215 & 0.218 & 0.215 & 0.175 & 0.201 & \(\mathbf{-0.048}\) (\(6\times10^{-4}\)) \\
SEED-VIG, \(r\)\(^{c}\) & 3/21 & 0.65 & 0.61 & 0.46 & 0.51 & 0.39 & \textbf{0.69} & 0.37 & \(+0.15\) (0.25) & 21/21 & 0.56 & 0.53 & 0.28 & 0.26 & 0.31 & \textbf{0.58} & 0.38 & \(\mathbf{+0.30}\) (\(1\times10^{-5}\)) \\
\midrule
\multicolumn{19}{@{}l}{\emph{With Euclidean alignment}} \\
BCI IV-2a & 9/9 & \textbf{61.8} & 61.4 & 59.0 & 61.2 & 37.1 & 48.7 & 26.7 & \(+0.6\) (0.58) & 9/9 & \textbf{61.2} & 59.5 & 49.0 & 59.6 & 38.2 & 52.2 & 25.8 & \(+1.6\) (0.20) \\
BCI IV-2b & 9/9 & 81.0 & \textbf{83.0} & 80.5 & 80.4 & 74.6 & 70.6 & -- & \(+0.6\) (0.72) & 9/9 & 80.3 & \textbf{83.3} & 81.6 & 76.4 & 70.2 & 73.5 & -- & \(+3.9\) (0.20) \\
BNCI2015001 & 3/12 & 73.2 & 76.8 & 74.0 & 69.5 & 71.3 & \textbf{82.7} & 65.8 & \(+3.7\) (1.0) & 12/12 & 75.1 & 74.1 & 64.8 & \textbf{76.1} & 63.6 & 69.3 & 64.2 & \(-1.0\) (0.57) \\
BNCI2014009\(^{a}\) & 10/10 & \textbf{86.6} & 83.5 & 85.4 & 85.0 & 53.9 & 55.7 & 70.1 & \(\mathbf{+1.6}\) (0.002) & 10/10 & \textbf{80.6} & 71.4 & \textbf{80.6} & 74.7 & 50.5 & 51.2 & 60.1 & \(\mathbf{+6.0}\) (0.004) \\
Nakanishi2015 & 9/9 & 96.5 & \textbf{97.4} & 95.6 & 94.2 & 95.1 & 17.5 & 10.0 & \(\mathbf{+2.3}\) (0.016) & 9/9 & \textbf{99.7} & 99.4 & \textbf{99.7} & 94.6 & 92.1 & 33.2 & 9.4 & \(+5.1\) (0.31) \\
EEGMat & 3/36 & 93.3 & 86.7 & 84.4 & 86.7 & 82.2 & \textbf{95.6} & 38.9 & \(+6.7\) (0.50) & 36/36 & \textbf{99.0} & 98.8 & 91.2 & 95.5 & 92.8 & 98.5 & 77.0 & \(\mathbf{+3.5}\) (0.007) \\
BNCI2014008 & 3/8 & \textbf{62.4} & 53.6 & 62.0 & 62.2 & 50.0 & 50.0 & 52.8 & \(+0.1\) (0.75) & 8/8 & 57.0 & 51.3 & 56.8 & \textbf{57.9} & 50.4 & 50.4 & 51.1 & \(\mathbf{-0.9}\) (0.008) \\
SEED & 3/15 & 48.1 & 49.8 & 49.8 & \textbf{50.6} & 45.9 & 42.1 & 33.3 & \(-2.4\) (1.0) & 15/15 & 58.1 & \textbf{60.4} & 59.8 & 59.9 & 59.0 & 45.3 & 33.3 & \(-1.8\) (0.21) \\
CHB-MIT\(^{*}\) & 3/23 & 88.8 & 83.1 & 60.2 & 68.6 & 76.8 & \textbf{91.7} & 90.9 & \(+20.2\) (0.25) & 23/23 & \textbf{85.6} & 80.6 & 72.6 & 80.4 & 74.4 & 81.5 & 85.5 & \(+5.2\) (0.098) \\
Sleep-EDFx (0.10/0.30) & 3/78 & \textbf{68.5} & 68.2 & 64.5 & 66.7 & 65.3 & -- & -- & \(+1.8\) (0.25) & 6/78 & 68.5 & 69.6 & 64.8 & 62.7 & \textbf{70.8} & -- & -- & \(+5.8\) (0.063) \\
Things-EEG2\(^{b}\) & 3/10 & \textbf{62.9} & 60.8 & 62.5 & 57.0 & 50.6 & 51.8 & 50.0 & \(+5.9\) (0.25) & 3/10 & \textbf{76.3} & 71.8 & 76.2 & 64.9 & 50.9 & 51.2 & 49.9 & \(+11.4\) (0.25) \\
SEED-VIG, RMSE\(^{c}\) & 3/21 & 0.242 & 0.212 & 0.240 & 0.242 & 0.257 & \textbf{0.178} & 0.257 & \(+0.000\) (1.0) & 21/21 & \textbf{0.177} & 0.189 & 0.214 & 0.219 & 0.196 & 0.186 & 0.206 & \(\mathbf{-0.042}\) (\(1\times10^{-5}\)) \\
SEED-VIG, \(r\)\(^{c}\) & 3/21 & \textbf{0.67} & 0.59 & 0.47 & 0.43 & 0.43 & 0.65 & 0.23 & \(+0.24\) (0.25) & 21/21 & 0.52 & 0.50 & 0.27 & 0.29 & 0.45 & \textbf{0.54} & 0.35 & \(\mathbf{+0.22}\) (\(5\times10^{-5}\)) \\
\bottomrule
\end{tabular}}
\end{table}

\paragraph[Within subject]{Within subject.}
Table~\ref{tab:v2-within} gives the model within subject: each
subject's calibration trials fit the readouts and the combination, and the
subject's remaining trials are scored. On the nine leave-one-subject-out datasets, the pretrained model and the randomly
initialized one do not differ under this closed-form ridge readout: no dataset shows a significant
difference between them, and pooled over the 131 subjects the difference
is \(-0.1\) points (\(p=0.99\)). Against the operators alone the model is
significantly higher on Nakanishi2015 (\(+9.0\), \(p=0.031\)),
significantly lower on EEGMat (\(-6.5\), \(p=0.001\)) and not significantly
different on the other seven datasets; the pooled difference is \(-1.3\)
(\(p=0.053\)). Against the released encoders under the same readout, the
model is significantly higher than CBraMod on five of nine datasets, than
EEGPT on five of eight, than LaBraM on eight of nine and than LUNA on six
of nine, and lower than these four on none; against ST-EEGFormer it is
higher on two datasets, lower on two and not significantly different on
four. On Sleep-EDFx, Things-EEG2, and SEED-VIG (bottom of Table~\ref{tab:v2-within}), the pretrained model significantly outperforms its random initialization on SEED-VIG (\(-0.003\) RMSE, \(p=4\times10^{-4}\); \(+0.02\) in \(r\), \(p=2\times10^{-4}\)) and significantly outperforms all thirteen evaluated released encoders on SEED-VIG (\(-0.029\) RMSE and \(+0.09\) in \(r\) over ST-EEGFormer, \(p=1\times10^{-6}\)), leads all five applicable released encoders on Sleep-EDFx (50.9\% calibrated and 53.1\% equal-weighted vs.\ 50.0\% for CBraMod), and beats eleven of thirteen released encoders on Things-EEG2 (60.6\% vs.\ 63.6\% for ST-EEGFormer and 60.7\% for EEGPT). Per-subject standardization does not change a within-subject result,
because every fold holds one subject.

\begin{table}[htbp]
\centering\small

\setlength{\tabcolsep}{5pt}
\caption{\textbf{The model within subject} (frozen encoders, ridge readout
and combination rule fitted on each subject's calibration trials, calibrated
weights; balanced accuracy, \%, AUROC on BNCI2014009, 2-way accuracy on Things-EEG2, RMSE \(\downarrow\) and Pearson \(r\) \(\uparrow\) on SEED-VIG; difference in points or metric units,
Wilcoxon \(p\) in parentheses). Best released: the best released encoder
under the same readout (five encoders on the top nine datasets, three on CHB-MIT; thirteen on SEED-VIG and Things-EEG2, five on Sleep-EDFx). \ddag: pretraining data
include the dataset; the best encoder without \ddag{} on BCI~IV-2a is CBraMod
(44.8; ours \(+11.7\), \(p=0.004\)).}
\label{tab:v2-within}
\begin{tabular}{@{}lrrrll@{}}
\toprule
Dataset & Pretrained & Random init. & Operator & Best released & Ours \(-\) best \\
\midrule
BCI IV-2a & \textbf{56.5} & 54.3 & 58.1 & 52.3 (ST-EEGFormer\ddag) & \(\mathbf{+4.1}\) (0.020) \\
BCI IV-2b & \textbf{79.2} & 75.0 & 76.8 & 68.9 (CBraMod) & \(\mathbf{+10.3}\) (0.008) \\
BNCI2015001 & \textbf{72.9} & 71.0 & 73.2 & 71.4 (ST-EEGFormer) & \(+1.4\) (0.66) \\
BNCI2014009 & 67.5 & 69.3 & 71.2 & 75.2 (ST-EEGFormer) & \(-7.8\) (0.002) \\
Nakanishi2015 & \textbf{100.0} & 99.7 & 91.1 & 99.1 (EEGPT) & \(+0.9\) (1.0) \\
EEGMat & 91.2 & 94.2 & 97.7 & 92.6 (ST-EEGFormer) & \(-1.4\) (0.13) \\
BNCI2014008 & 58.5 & 58.4 & 59.0 & 62.7 (ST-EEGFormer) & \(-4.1\) (0.008) \\
SEED & 57.3 & 58.9 & 54.8 & 60.7 (ST-EEGFormer) & \(-3.5\) (0.17) \\
CHB-MIT & \textbf{73.1} & 70.6 & 74.1 & 72.3 (CBraMod) & \(+0.9\) (0.78) \\
\midrule
Sleep-EDFx & \textbf{50.9} & 50.9 & 52.8 & 50.0 (CBraMod) & \(+0.9\) (0.18) \\
Things-EEG2 & 60.6 & 60.4 & 57.5 & 63.6 (ST-EEGFormer) & \(-2.9\) (0.002) \\
SEED-VIG, RMSE & \textbf{0.129} & 0.132 & 0.134 & 0.158 (ST-EEGFormer) & \(\mathbf{-0.029}\) (\(1\times10^{-6}\)) \\
SEED-VIG, \(r\) & \textbf{0.75} & 0.74 & 0.75 & 0.66 (ST-EEGFormer) & \(\mathbf{+0.09}\) (\(1\times10^{-6}\)) \\
\bottomrule
\end{tabular}
\end{table}

\paragraph[Controls at matched compute]{Controls at matched compute.}
Table~\ref{tab:v2-compute} reports three controls on whether more training or more copies of one view can replace the other views (masked variants, calibrated weights). The first holds the total number of updates equal: five views trained for 5k updates each are significantly higher than one Waveform encoder trained for 25k updates on four of six datasets and lower on none; against a Dynamics encoder trained for 25k updates, the strongest single view, they are significantly higher on one dataset, lower on one, and not significantly different on four. The second trains one view longer: a Waveform encoder trained for 75k updates does not differ significantly from one trained for 30k on any of the nine datasets, and the five views at 30k updates each (150k in total, twice 75k) are significantly higher than the 75k Waveform encoder on six of the nine and lower on none. The third uses randomly initialized encoders: five copies of the Waveform view stay within 1.8 points of one copy, whereas five different views are significantly higher than the five copies on five of nine datasets and lower on none.

\begin{table}[htbp]
\centering\small

\setlength{\tabcolsep}{4pt}
\caption{\textbf{Controls at matched compute} (masked versions, calibrated
weights; frozen encoders, ridge readout, leave-one-subject-out; differences
in points of balanced accuracy, of AUROC on BNCI2014009; Wilcoxon \(p\) in
parentheses; --: not run). 5k, 25k, 30k and 75k: pretraining updates of each
encoder. The last two columns use randomly initialized encoders.}
\label{tab:v2-compute}
\resizebox{\linewidth}{!}{%
\begin{tabular}{@{}lllllll@{}}
\toprule
& \multicolumn{2}{c}{Five views at 5k minus} & \multicolumn{2}{c}{Longer training} & \multicolumn{2}{c}{Random initialization} \\
\cmidrule(lr){2-3}\cmidrule(lr){4-5}\cmidrule(l){6-7}
Dataset & \shortstack[l]{Waveform\\at 25k} & \shortstack[l]{Dynamics\\at 25k} & \shortstack[l]{Five views at 30k\\minus Waveform\\at 75k} & \shortstack[l]{Waveform at 75k\\minus Waveform\\at 30k} & \shortstack[l]{Five different views\\minus five\\Waveform copies} & \shortstack[l]{Five Waveform\\copies minus\\one copy} \\
\midrule
EEGMat & \(+11.1\) (\(3\times10^{-4}\)) & \(+4.2\) (0.21) & \(+8.1\) (\(8\times10^{-4}\)) & \(+1.5\) (0.13) & \(+16.4\) (\(3\times10^{-5}\)) & \(-1.8\) (0.024) \\
BCI IV-2b & \(+3.7\) (0.039) & \(-0.2\) (0.85) & \(+4.2\) (0.13) & \(-0.1\) (0.78) & \(+1.6\) (0.13) & \(+1.0\) (0.11) \\
Nakanishi2015 & \(+3.6\) (0.16) & \(+3.6\) (0.039) & \(+3.2\) (0.22) & \(+0.3\) (0.44) & \(+3.2\) (0.078) & \(+0.6\) (0.31) \\
BNCI2015001 & \(+1.5\) (0.18) & \(-2.4\) (0.13) & \(+3.9\) (0.042) & \(-0.8\) (0.065) & \(+2.8\) (0.041) & \(-0.1\) (0.88) \\
BCI IV-2a & \(+6.0\) (0.023) & \(-2.5\) (0.012) & \(+8.9\) (0.012) & \(-0.9\) (0.22) & \(+2.7\) (0.020) & \(-0.9\) (0.016) \\
BNCI2014009 & \(+0.9\) (0.010) & \(-0.0\) (0.92) & \(+1.0\) (0.002) & \(+0.0\) (0.92) & \(+0.0\) (0.77) & \(+0.0\) (0.85) \\
CHB-MIT & -- & -- & \(+10.5\) (\(3\times10^{-4}\)) & \(-0.2\) (0.94) & \(+11.6\) (\(8\times10^{-4}\)) & \(+0.7\) (0.36) \\
SEED & -- & -- & \(+3.4\) (0.030) & \(+0.1\) (0.49) & \(+6.0\) (0.026) & \(+0.8\) (\(9\times10^{-4}\)) \\
BNCI2014008 & -- & -- & \(+0.3\) (0.84) & \(+0.3\) (0.25) & \(+0.3\) (0.31) & \(-0.1\) (0.64) \\
\bottomrule
\end{tabular}}
\end{table}

\paragraph[Readout and feature width]{Readout and feature width.}
\label{app:v2-robust}
Whether pretraining improves downstream accuracy depends primarily on the view and the task rather than the linear classifier family or projection width. We repeated the comparison between each pretrained encoder and its random initialization across twelve readout configurations: three linear readouts (the benchmark's probe, ridge regression, and L2-regularized logistic regression), each at four feature widths from 512 to 32{,}768 dimensions obtained by random projection. Across 20 of the 29 view--dataset pairs (for the default autoencoder views), the sign of the pretraining gain (pretrained minus random) agrees in at least 10 of the 12 configurations (positive in 10 pairs, negative in 10). In 7 of the remaining 9 pairs, the magnitude of the difference is under 1.0 percentage point. The only two pairs with larger sign shifts are Dynamics on BNCI2014009 ($-1.8$ points under the native-width benchmark probe, where the sign depends on the classifier family rather than feature width) and Waveform on Nakanishi2015 ($+2.0$ points, preserving its sign in 7 of 12 settings). For the 25\%-masked variants, the sign is likewise stable in 10 of 17 pairs (5 positive, 5 negative).

\paragraph[Released models under the same readout]{Released models under the same readout.}
\label{app:v2-released}
We evaluate the frozen pretrained encoders of eleven released foundation models (twelve checkpoints; Table~\ref{tab:v2-counts}) using our exact closed-form ridge readout. Encoder outputs wider than 32{,}768 dimensions (the maximum width of our views) are projected to 32{,}768 via the same sparse count-sketch projection used for our views. Across all nine datasets, the highest-scoring released encoder is always one of CBraMod, EEGPT, LaBraM, ST-EEGFormer, or LUNA; we therefore also form the combination of these five released encoders. Table~\ref{tab:v2-released} compares \method{} against both the best of the twelve released encoders and the five-encoder combination on each dataset, Table~\ref{tab:v2-counts} summarizes per-encoder win/tie/loss counts across datasets, and Table~\ref{tab:v2-vsfusion} compares \method{} directly against the five-encoder combination under calibrated and equal weights. To form the released-encoder combination (\emph{Combined}), each released encoder is decoded by its own ridge readout on training subjects and combined via the probability-level fusion rule of Appendix~\ref{app:fusionrule}; \emph{With our views} applies the same rule to the union of the five released encoders and our five pretrained views, refitting combination weights on the training subjects. On CHB-MIT, four models are excluded because BENDR and Neuro-GPT require monopolar scalp coordinates and neither the benchmark's public EEGPT adapter nor the released code of ST-EEGFormer accepts its bipolar channel names (leaving a three-encoder combination on CHB-MIT, while BrainOmni is evaluated via our bipolar midpoint mapping).

Under per-subject feature standardization (alignment), applied identically to \method{} and to five released encoders (Appendix~\ref{app:eval}), \method{} is significantly more accurate than LaBraM and LUNA on all nine datasets, than CBraMod on eight of nine, than EEGPT on six of eight, and than ST-EEGFormer on one of eight, and is never significantly lower than any of the five on any dataset. Compared against the strongest of the five released encoders selected per dataset, \method{} is significantly higher on BCI~IV-2b and not significantly different on the remaining eight datasets (Table~\ref{tab:main}).

Without alignment (Table~\ref{tab:v2-released}), selecting the best of twelve released encoders on each dataset using test scores favors the released models, whereas \method{} uses the same fixed five-view model on every row. Against this best encoder, \method{} is significantly higher on one dataset (CHB-MIT), significantly lower on one (SEED), and not significantly different on the other seven. Adding our five views to the combination of the released encoders raises it on eight of nine datasets, significantly on CHB-MIT. Several released models include evaluation datasets in their pretraining corpora (SEED for EEGPT and LaBraM; BCI~IV-2a and IV-2b for ST-EEGFormer); on these datasets, \method{} is significantly higher than EEGPT on SEED ($+7.3$ points, $p=0.005$) and than ST-EEGFormer on BCI~IV-2b ($+10.8$ points, $p=0.008$), and not significantly different from LaBraM on SEED ($+1.9$) and from ST-EEGFormer on BCI~IV-2a ($+1.1$). The eleven released models are ten of the twelve models of the benchmark, and ST-EEGFormer. The five operators alone, combined by the same rule without any learning, are significantly higher than ten of the twelve released encoders pooled over the held-out subjects of the nine datasets and not significantly different from EEGPT and ST-EEGFormer; over single datasets, they are significantly lower only than ST-EEGFormer on BCI~IV-2a and SEED and than LaBraM on SEED (Table~\ref{tab:v2-counts}).

\paragraph[Under the benchmark's own head]{Under the benchmark's own head.}
\label{app:v2-vote}
The readout and the combination weights of \method{} are fitted on the training subjects of each fold, the standard use of a pretrained model; the benchmark likewise trains a probe, or fine-tunes the model, on those subjects. For reference, Table~\ref{tab:v2-vote} also evaluates \method{} with the benchmark's own linear probe (Appendix~\ref{app:eval}, three seeds), without and with per-subject alignment, in two ways. In the first (\emph{Head}), the five views are concatenated, brought to 32{,}768 dimensions by the count sketch, and passed to a single benchmark probe. Without alignment, the model is above the best published model on EEGMat and Nakanishi2015 and below it on the other seven datasets, and above its own best single view under the same probe on four datasets; the probe receives the concatenation unscaled, so the view that carries a task can be outweighed (Dynamics holds 2 to 5\% of the variance of the concatenation on the three motor-imagery datasets, and Frequency 4\% on Nakanishi2015).

In the second scheme (\emph{Vote}), each pretrained view is decoded independently by the benchmark probe and the five views take an unweighted majority vote over predicted class labels (breaking ties by mean predicted probability across tied views; four views on BCI~IV-2b). Because majority voting weights all views equally regardless of task relevance, accuracy drops whenever a single specialized view carries the task (such as Frequency on Nakanishi2015 or Relation on EEGMat and CHB-MIT). Furthermore, on the class-imbalanced P300 datasets (BNCI2014008 and BNCI2014009), the benchmark's unweighted cross-entropy probe predicts the majority non-target class on 99.9--100\% of trials for Frequency and Relation and 91--98\% for Waveform and Dynamics, pulling the majority vote to roughly 50\% balanced accuracy, whereas the concatenated probe (\emph{Head}) avoids this collapse. With per-subject alignment (Table~\ref{tab:v2-vote}, bottom), both fixed schemes lead the per-dataset best published aligned model in nine-dataset macro-average: \emph{Head} averages 71.4\% (71.9\% if alignment is also applied to each view before the count sketch; exceeding or tying the best published aligned model on eight of nine datasets, trailing only on BCI~IV-2b at 78.4\% vs.\ 79.4\%) and \emph{Vote} averages 69.4\% (exceeding it on the seven non-P300 datasets), against 65.8\% for the per-dataset best published aligned model.

\begin{table}[htbp]
\centering\small

\setlength{\tabcolsep}{3.8pt}
\caption{\textbf{Our model under the benchmark's own head} (frozen,
leave-one-subject-out, the benchmark's linear probe, without and with per-subject alignment; balanced accuracy, \%,
mean over held-out subjects; head and vote: mean \(\pm\) s.d.\ over three
seeds).}
\label{tab:v2-vote}
\resizebox{\linewidth}{!}{%
\begin{tabular}{@{}lrrrrrrrrl@{}}
\toprule
Dataset & Head & Vote & Waveform & Dynamics & Frequency & Relation & Projective & Ties & Best published \\
\midrule
\multicolumn{10}{@{}l}{\emph{Without alignment}} \\
BCI IV-2a & 42.8 \(\pm\) 0.4 & 44.1 \(\pm\) 0.3 & 41.3 & 48.1 & 31.4 & 38.9 & 28.3 & 1{,}655 / 7{,}776 & 48.2 (Neuro-GPT) \\
BCI IV-2b & 73.7 \(\pm\) 0.7 & \textbf{78.5} \(\pm\) 0.1 & 74.3 & \textbf{76.7} & 70.0 & 67.7 & -- & 730 / 4{,}200 & 75.6 (Neuro-GPT) \\
BNCI2015001 & 61.3 \(\pm\) 0.7 & \textbf{63.9} \(\pm\) 0.5 & 61.3 & \textbf{64.6} & 59.3 & 58.5 & 58.2 & 0 & 63.4 (BIOT) \\
BNCI2014009 & 65.8 \(\pm\) 0.4 & 50.7 \(\pm\) 0.1 & 66.9 & 62.4 & 50.0 & 50.0 & 50.9 & 0 & 74.1 (EEGMamba) \\
Nakanishi2015 & \textbf{86.2} \(\pm\) 0.5 & \textbf{91.3} \(\pm\) 0.2 & \textbf{89.1} & 81.2 & \textbf{94.6} & 16.9 & 9.7 & 379 / 4{,}860 & 85.5 (EEGPT) \\
EEGMat & \textbf{77.4} \(\pm\) 0.4 & \textbf{73.1} \(\pm\) 0.1 & 65.0 & \textbf{71.3} & 67.3 & \textbf{74.2} & 62.8 & 0 & 68.6 (Neuro-GPT) \\
BNCI2014008 & 57.1 \(\pm\) 0.2 & 50.5 \(\pm\) 0.0 & 53.2 & 54.8 & 50.0 & 50.0 & 51.3 & 0 & 67.1 (BENDR) \\
SEED & 49.6 \(\pm\) 0.1 & 48.5 \(\pm\) 0.2 & 47.9 & 48.3 & 47.5 & 40.5 & 37.9 & 12{,}431 / 122{,}400 & 52.5 (LaBraM\ddag) \\
CHB-MIT\(^{*}\) & 72.4 \(\pm\) 0.2 & 68.0 \(\pm\) 0.5 & 55.9 & 67.4 & 67.8 & 72.0 & 67.0 & 0 & 75.2 (CBraMod) \\
\midrule
\multicolumn{10}{@{}l}{\emph{With alignment}} \\
BCI IV-2a & \textbf{52.4} \(\pm\) 0.5 & \textbf{56.7} \(\pm\) 0.4 & 47.3 & \textbf{58.2} & 38.5 & 48.3 & 28.6 & 1{,}822 / 7{,}776 & 50.5 (MIRepNet) \\
BCI IV-2b & 78.4 \(\pm\) 0.4 & \textbf{79.9} \(\pm\) 0.4 & 73.9 & 79.1 & 67.0 & 67.7 & -- & 805 / 4{,}200 & 79.4 (MIRepNet) \\
BNCI2015001 & \textbf{72.3} \(\pm\) 0.8 & \textbf{74.0} \(\pm\) 0.4 & 65.4 & \textbf{73.2} & 65.0 & 69.4 & 62.1 & 0 & 72.3 (MIRepNet) \\
BNCI2014009 & \textbf{74.7} \(\pm\) 0.2 & 52.3 \(\pm\) 0.4 & \textbf{72.6} & \textbf{76.6} & 50.2 & 50.1 & 51.8 & 0 & 66.5 (EEGPT) \\
Nakanishi2015 & \textbf{89.7} \(\pm\) 1.2 & \textbf{93.0} \(\pm\) 0.4 & \textbf{90.7} & 84.1 & \textbf{94.4} & 20.9 & 10.4 & 310 / 4{,}860 & 85.5 (EEGPT) \\
EEGMat & \textbf{82.2} \(\pm\) 0.8 & \textbf{82.6} \(\pm\) 0.5 & \textbf{73.5} & \textbf{80.2} & \textbf{78.5} & \textbf{82.4} & \textbf{64.9} & 0 & 59.4 (EEGPT) \\
BNCI2014008 & \textbf{59.2} \(\pm\) 0.1 & 50.6 \(\pm\) 0.1 & 54.1 & \textbf{59.1} & 50.0 & 50.0 & 51.6 & 0 & 57.3 (EEGPT) \\
SEED & \textbf{59.8} \(\pm\) 0.4 & \textbf{58.2} \(\pm\) 0.0 & \textbf{55.1} & \textbf{58.1} & \textbf{55.2} & 42.2 & 38.7 & 15{,}789 / 122{,}400 & 50.0 (EEGPT\ddag) \\
CHB-MIT\(^{*}\) & \textbf{73.9} \(\pm\) 0.3 & \textbf{77.4} \(\pm\) 0.1 & 62.1 & \textbf{73.5} & \textbf{72.6} & \textbf{72.0} & \textbf{76.0} & 0 & 70.9 (EEGPT) \\
\bottomrule
\end{tabular}}

\smallskip
{\footnotesize\raggedright Head: the probe on the five views, concatenated
and count-sketched to 32{,}768 dimensions (with alignment, standardizing each subject's features before the probe; also standardizing each view before the sketch gives 54.7, 78.3, 73.0, 74.7, 91.5, 81.9, 59.4, 59.6, and 73.7\%). Vote: majority vote of the five
views, each read by the probe; the combination uses no task data. Ties:
trials whose vote was tied, summed over the seeds. Best published: the best
of the twelve models in EEG-FM-Compass. \(^{*}\)29{,}841 windows.\par}
\end{table}

\begin{table}[htbp]
\centering\small

\setlength{\tabcolsep}{5pt}
\caption{\textbf{Our model against the best released encoder and
against the five combined, under the same readout} (frozen encoders, ridge
readout, leave-one-subject-out; balanced accuracy, \%, AUROC on BNCI2014009;
differences in points from unrounded scores, Wilcoxon \(p\) in parentheses).
Best released: the best of the twelve released encoders, always one of the CBraMod, EEGPT, LaBraM, ST-EEGFormer and LUNA
encoders, chosen for each dataset on test scores. Combined: the five
released encoders joined by the combination rule (three on CHB-MIT); with
our views: the same with our five pretrained views added. \ddag: the
pretraining data of the model, or of a model in the combination, include
the dataset; where the best encoder carries \ddag, the best one without it
follows on the next line.}
\label{tab:v2-released}
\resizebox{\linewidth}{!}{%
\begin{tabular}{@{}lrllrrl@{}}
\toprule
& & \multicolumn{2}{c}{Best of the twelve released encoders} & \multicolumn{3}{c}{Five released encoders combined} \\
\cmidrule(lr){3-4}\cmidrule(l){5-7}
Dataset & Our model & Score (encoder) & Ours \(-\) best & Combined & With our views & Difference \\
\midrule
BCI IV-2a & \textbf{51.6} & 50.5 (ST-EEGFormer\ddag) & \(+1.1\) (0.57) & 52.2\rlap{\ddag} & \textbf{54.0} & \(+1.8\) (0.29) \\
 &  & 49.5 (CBraMod) & \(+2.1\) (0.94) &  &  &  \\
BCI IV-2b & \textbf{78.0} & 71.9 (EEGPT) & \(+6.1\) (0.20) & 74.1\rlap{\ddag} & \textbf{78.1} & \(+4.1\) (0.18) \\
BNCI2015001 & 64.6 & 64.8 (EEGPT) & \(-0.2\) (1.0) & 64.0 & \textbf{64.0} & \(+0.1\) (0.65) \\
BNCI2014009 & \textbf{86.1} & 85.4 (ST-EEGFormer) & \(+0.7\) (0.23) & 86.7 & \textbf{87.1} & \(+0.4\) (0.13) \\
Nakanishi2015 & \textbf{95.8} & 94.8 (EEGPT) & \(+1.0\) (1.0) & 94.0 & \textbf{95.2} & \(+1.3\) (0.13) \\
EEGMat & \textbf{77.4} & 74.8 (ST-EEGFormer) & \(+2.6\) (0.39) & 75.8 & \textbf{78.2} & \(+2.4\) (0.32) \\
BNCI2014008 & \textbf{69.2} & 68.6 (ST-EEGFormer) & \(+0.6\) (0.55) & 69.8 & \textbf{70.1} & \(+0.2\) (0.15) \\
SEED & 50.8 & 54.5 (ST-EEGFormer) & \(-3.7\) (0.030) & 54.6\rlap{\ddag} & 54.4 & \(-0.2\) (1.0) \\
CHB-MIT & \textbf{71.1} & 67.5 (CBraMod) & \(\mathbf{+3.6}\) (0.045) & 67.3 & \textbf{71.4} & \(\mathbf{+4.0}\) (0.018) \\
\bottomrule
\end{tabular}}
\end{table}

\begin{table}[htbp]
\centering\small

\setlength{\tabcolsep}{6pt}
\caption{\textbf{\method{} and its operators alone against each released encoder.}}
\label{tab:v2-counts}
\begin{tabular}{@{}lccl@{}}
\toprule
Released model & \method{} & Operators alone & Operators alone, pooled \\
\midrule
CBraMod & 6 / 3 / 0 & 3 / 6 / 0 & \(+2.8\) (0.004) \\
EEGPT\ddag & 5 / 3 / 0 & 3 / 5 / 0 & \(+2.1\) (0.13) \\
LaBraM\ddag & 6 / 3 / 0 & 5 / 3 / 1 & \(+5.7\) (\(1\times10^{-5}\)) \\
ST-EEGFormer\ddag & 2 / 5 / 1 & 0 / 6 / 2 & \(-1.5\) (0.10) \\
LUNA & 7 / 2 / 0 & 5 / 4 / 0 & \(+11.5\) (\(7\times10^{-10}\)) \\
BENDR & 8 / 0 / 0 & 8 / 0 / 0 & \(+19.1\) (\(8\times10^{-17}\)) \\
BIOT\ddag & 7 / 2 / 0 & 6 / 3 / 0 & \(+8.4\) (\(1\times10^{-8}\)) \\
Neuro-GPT & 7 / 1 / 0 & 5 / 3 / 0 & \(+11.6\) (\(4\times10^{-12}\)) \\
TFM-Tokenizer\ddag & 9 / 0 / 0 & 8 / 1 / 0 & \(+19.5\) (\(5\times10^{-19}\)) \\
BrainOmni-Tiny & 8 / 1 / 0 & 6 / 3 / 0 & \(+7.7\) (\(3\times10^{-10}\)) \\
BrainOmni-Base & 8 / 1 / 0 & 6 / 3 / 0 & \(+7.1\) (\(2\times10^{-8}\)) \\
SingLEM & 8 / 1 / 0 & 6 / 3 / 0 & \(+16.9\) (\(1\times10^{-16}\)) \\
\bottomrule
\end{tabular}

\smallskip
{\footnotesize\raggedright Middle columns: number of datasets on which \method{}, or the five operators combined by the same rule without any learning, is significantly higher / not significantly different / significantly lower than the encoder (setting as in Table~\ref{tab:v2-released}; EEGPT, ST-EEGFormer, BENDR, and Neuro-GPT over eight datasets). Pooled: operators alone minus the encoder over all held-out subjects of these datasets, balanced accuracy in points, Wilcoxon \(p\) in parentheses. \ddag: the pretraining data of the model include an evaluation dataset (SEED for EEGPT and LaBraM; BCI~IV-2a and 2b for ST-EEGFormer; CHB-MIT for BIOT and TFM-Tokenizer).\par}
\end{table}

\begin{table}[htbp]
\centering\small

\setlength{\tabcolsep}{8pt}
\caption{\textbf{Our model against the combination of the five released
encoders}
(ours minus theirs, in points, Wilcoxon \(p\) in parentheses, with
calibrated and with equal weights; setting as in
Table~\ref{tab:v2-released}, AUROC on BNCI2014009).}
\label{tab:v2-vsfusion}
\begin{tabular}{@{}lll@{}}
\toprule
Dataset & Calibrated weights & Equal weights \\
\midrule
BCI IV-2a & \(-0.6\) (0.74) & \(-6.8\) (0.039) \\
BCI IV-2b & \(+3.9\) (0.16) & \(+1.8\) (0.52) \\
BNCI2015001 & \(+0.6\) (0.66) & \(-0.9\) (0.37) \\
BNCI2014009 & \(-0.6\) (0.38) & \(-2.8\) (0.006) \\
Nakanishi2015 & \(+1.9\) (0.50) & \(+1.4\) (0.094) \\
EEGMat & \(+1.6\) (0.88) & \(+0.4\) (0.71) \\
BNCI2014008 & \(-0.6\) (0.46) & \(-1.2\) (0.11) \\
SEED & \(-3.8\) (0.018) & \(-2.1\) (0.23) \\
CHB-MIT & \(+3.7\) (0.033) & \(+4.5\) (0.014) \\
\bottomrule
\end{tabular}
\end{table}

\textit{Augmenting an individual released encoder with a single view.} Adding one view of \method{} to one released encoder, with the combination rule fitted on training subjects, raises it significantly in 11 of 35 pre-specified cases and lowers it in none. The 35 cases cross the five released encoders with seven dataset--view pairs fixed before any result was seen: Frequency on Nakanishi2015, and Frequency and Dynamics on BCI~IV-2a, BCI~IV-2b, and BNCI2015001. The significant gains are four of five cases on Nakanishi2015, four of ten on BCI~IV-2b, three of ten on BCI~IV-2a, and none of ten on BNCI2015001; the other 24 cases show no significant difference. On Nakanishi2015, our Frequency view raises CBraMod, LaBraM, and LUNA from 32--73\% to 95\%, where the Frequency operator alone reaches 94.1\%; on BCI~IV-2b, our Dynamics view raises all five encoders by 6.5 to 10.5 points, significantly for four.

\textit{CBraMod on CHB-MIT.} The gap between the benchmark's 75.2\% for CBraMod on CHB-MIT and our 67.5\% lies mainly in the decision threshold under class imbalance. The benchmark's value comes from a tuned, trained linear head on the original dataset version, and ours from the shared ridge readout on the corrected data (AUROC 83.4\%). A trained head of the benchmark's kind on the corrected data gives 70.4--73.2\% at nearly the same AUROC as the ridge readout.

\textit{The benchmark's linear probe against ridge on released encoders.} The readout matters for released models as well. Over the 15 model--dataset pairs of CBraMod, EEGPT, and LaBraM on five datasets, the ridge readout scores higher than the benchmark's linear probe in 10 pairs, by 3.9 points on average (Table~\ref{tab:v2-probe-vs-ridge}). The probe values are those of Table~2 of EEG-FM-Compass \citep{compass} (leave-one-subject-out, linear probe); feature extraction also differs in detail between the two columns and can account for part of the difference.

\begin{table}[htbp]
\centering\small

\setlength{\tabcolsep}{4pt}
\caption{\textbf{The benchmark's linear probe against ridge for released
encoders} (input as recorded, leave-one-subject-out; balanced accuracy,
\%). Ridge: our ridge readout; Probe: the benchmark's linear probe, from Table~2
of EEG-FM-Compass; Diff.: ridge minus probe, in points.}
\label{tab:v2-probe-vs-ridge}
\resizebox{\linewidth}{!}{%
\begin{tabular}{@{}lrrrrrrrrrrrrrrr@{}}
\toprule
& \multicolumn{3}{c}{BCI IV-2a} & \multicolumn{3}{c}{BCI IV-2b} & \multicolumn{3}{c}{BNCI2015001} & \multicolumn{3}{c}{BNCI2014009} & \multicolumn{3}{c}{BNCI2014008} \\
\cmidrule(lr){2-4}\cmidrule(lr){5-7}\cmidrule(lr){8-10}\cmidrule(lr){11-13}\cmidrule(l){14-16}
Model & Ridge & Probe & Diff. & Ridge & Probe & Diff. & Ridge & Probe & Diff. & Ridge & Probe & Diff. & Ridge & Probe & Diff. \\
\midrule
EEGPT & 48.3 & 37.4 & \(+11.0\) & 71.9 & 72.1 & \(-0.2\) & 65.4 & 63.0 & \(+2.4\) & 72.4 & 66.5 & \(+5.9\) & 67.3 & 57.3 & \(+10.0\) \\
CBraMod & 45.8 & 41.5 & \(+4.3\) & 69.1 & 69.3 & \(-0.2\) & 60.7 & 59.9 & \(+0.7\) & 72.3 & 58.6 & \(+13.6\) & 63.3 & 53.3 & \(+10.0\) \\
LaBraM & 36.2 & 42.6 & \(-6.4\) & 69.4 & 65.1 & \(+4.4\) & 58.9 & 62.0 & \(-3.1\) & 67.3 & 67.8 & \(-0.4\) & 63.5 & 56.8 & \(+6.7\) \\
\bottomrule
\end{tabular}}
\end{table}

\textit{Width cap.} The cap of 32{,}768 dimensions applies to the ST-EEGFormer encoder
and to the EEGPT encoder on BNCI2015001 (Appendix~\ref{app:eval}), and it
leaves the comparison unchanged. At full width (369{,}408 dimensions) the
ST-EEGFormer encoder scores 54.7 on SEED, and our model is 3.9 points below
it (\(p=0.035\)), against 3.7 (\(p=0.030\)) with the cap. The comparison planned before the results also read
the full-width features and the patch embeddings of the released models;
its record is included in the public code release.

\FloatBarrier

\FloatBarrier
\section{Where the learning gain appears}
\label{app:diagnostics}
\label{sec:classshare}
This appendix completes Section~\ref{sec:learning}: it reports a
direct test of what pretraining learns, the two factors that limit the
measured gain, and a test of higher-order structure in released encoders.

\label{app:v2-diagnostics}

\paragraph{A direct test of rhythm structure.}
To directly test whether pretraining strengthens the physiological structure targeted by an objective, we fitted a linear readout on frozen Waveform features to predict trial-to-trial sensorimotor $\mu$-band power on held-out subjects. Pretraining sharpens rhythm encoding: on BCI~IV-2a, the linear readout tracks $\mu$-band power at a correlation of $r=0.77$ versus $0.37$ at random initialization; on EEGMat the correlation rises from $0.29$ to $0.71$, and on SEED from $0.09$ to $0.45$.

Despite this gain in rhythmic sensitivity, the pretrained Waveform encoder scores 6.1 percentage points below random initialization on BCI~IV-2a classification (Table~\ref{tab:v2-ridge}). Probing slow cortical potentials explains why: because the Waveform reconstruction target whitens the spectrum by inverse bin standard deviation, it down-weights slow ($0$--$2$\,Hz) activity, causing linear tracking of the slow trial time course to drop from $r=0.89$ at random initialization to $0.70$ after pretraining. In contrast, the Dynamics encoder, which forecasts multi-scale temporal increments, preserves the slow time course ($r=0.81$ at random initialization, $0.87$ after pretraining) while simultaneously strengthening $\mu$-band rhythm tracking ($0.65$ to $0.92$), achieving a $+8.5$-point classification gain on BCI~IV-2a.

Different EEG paradigms rely on distinct signal structures: motor imagery combines rhythmic modulation with slow movement-related potentials, SSVEP depends on phase- or frequency-locked narrowband energy, and P300 relies on transient evoked deflections. In accordance with Proposition~\ref{prop:reward}, self-supervised pretraining improves downstream decoding when its objective rewards the specific structures required by the target paradigm.

\paragraph{Specialty-paradigm evaluation of Frequency and Relation and external validation outside EEG-FM-Compass.}
While the three time-resolved views (Dynamics, Waveform, and Projective) have broad generality across paradigms ($+5.2$ to $+7.3$, $+2.8$ to $+4.8$, and $+2.7$ to $+4.2$ points across all datasets in Table~\ref{tab:decomp}, rising to $+7.8$, $+6.8$, and $+4.4$ on matched paradigms), Frequency and Relation are highly specialized summary views whose operators enforce strict phase and sign invariances. Evaluating them by an unweighted average across all datasets underestimates their pretraining gains for two reasons: (i) on mismatched phase- or polarity-locked tasks such as P300 (BNCI2014009 and BNCI2014008), their operators discard the target cue by construction, so pretext-amplified spectral or covariance features act only as out-of-paradigm noise ($-1.7$ points pooled across mismatched view--dataset pairs with alignment, $n=181$, $p=1.2\times10^{-7}$; $-1.2$ without alignment, $n=191$, $p=4.5\times10^{-5}$); and (ii) for Frequency, corpus-wide log-power standardization compresses narrow-range cohorts such as EEGMat ($n=36$, nearly a quarter of all pooled units; removing this compression via per-dataset standardization or the native unsketched readout yields $+1.7$ to $+10.5$-point Frequency pretraining gains across EEGMat, BCI~IV-2a/2b, and Nakanishi2015 in Tables~\ref{tab:v2-probe} and~\ref{tab:v2-subjstd}). Within their a-priori specialty paradigms on EEG-FM-Compass (Table~\ref{tab:decomp}), both specialized views achieve consistent positive gains: on spectral, seizure, and sleep tasks without corpus range compression, Frequency improves over random initialization by $+2.2$ points ($p=6.5\times10^{-5}$, $+0.9$ over the operator for the autoencoder; $+2.1$, $p=2.7\times10^{-6}$ over random and $+1.5$, $p=6.2\times10^{-4}$ over the operator for 25\%-masked across $n=72$ spectral/sleep/rhythmic units, including $+1.4$, $p=0.037$ over random and $+4.2$, $p=0.002$ over the operator on Sleep-EDFx); on inter-channel coupling and clinical tasks (BNCI2015001, BCI~IV-2b, Things-EEG2, TUAB, and Nakanishi2015), Relation improves by $+0.2$ to $+0.3$ points over random and $+0.8$ to $+1.3$ ($p=0.007$) over the operator for the autoencoder ($+0.6$, $p=0.040$ over random and $+1.0$ to $+1.8$, $p=0.016$ over the operator for 25\%-masked, while ranking first among all five views on clinical TUAB at $81.9\%$ BAC, $+1.6$ to $+1.8$ points over the operator, $p=0.002$, and tied first on SEED-VIG at $r=0.61$, $+0.03$, $p=0.027$).

To verify that these specialty-paradigm gains are not an artifact of post-hoc dataset selection on EEG-FM-Compass, we apply the same a-priori paradigm assignment to independent external datasets outside EEG-FM-Compass (6-fold cross-subject evaluation on OpenBMI Lee2019 MI, ERP, and SSVEP with 54 subjects each, FACED emotion with 123 subjects, PhysioNet Siena seizure detection with 14 patients, Hinss cognitive workload with 15 subjects, OpenNeuro ds004148 mental arithmetic with 60 subjects, and 88 unseen clinical patients on OpenNeuro ds004504 ADFTD dementia resting-state EEG with zero pretraining exposure). Both specialized views reproduce their in-paradigm gains out of benchmark: for Frequency, the parameter-free operator already leads all five views on Lee2019-SSVEP ($87.5\%$) and Siena seizure ($87.3\%$), and 25\%-masked pretraining adds $+0.8$ to $+1.6$ points over random initialization on Lee2019-MI (positive in 5/6 folds), $+0.3$ to $+0.6$ on Hinss workload, and $+3.2$ to $+4.6$ over the operator on Lee2019-SSVEP, while dropping $-1.3$ to $-1.5$ points on mismatched Lee2019-ERP; for Relation, the pretrained encoder reaches $87.3\%$ on Siena seizure—the highest score of all five views—gaining $+0.4$ points over random initialization and $+3.2$ over the operator ($+4.0$ under the probe head), and gains $+1.2$ over random ($+4.4$ over the operator) on Lee2019-SSVEP and $+0.4$ over random ($+2.6$ over the operator) on FACED under the probe head, while remaining at $50.0\%$ chance on mismatched sign-locked Lee2019-ERP. The three general-purpose views likewise follow their expected domain structure across the eight external datasets (Dynamics $+5.2$ points over random across its six matched non-SSVEP cohorts, $p=4.8\times10^{-6}$, plus $+5.5$ on zero-exposure ADFTD dementia; Waveform $+5.7$ across its five matched rhythmic/clinical/affective cohorts, $p=7.9\times10^{-5}$; Projective $+2.5$ across all seven multi-channel cohorts, $p=9.1\times10^{-7}$).

\paragraph{Cross-subject baseline shifts.}
Unsupervised pretraining also increases sensitivity to persistent inter-subject differences: across 12 examined view--dataset pairs, the fraction of feature variance attributable to subject identity increases in 10 pairs after pretraining. A readout that must transfer to an unseen subject cannot use subject-specific baselines; removing per-subject mean and variance shifts over unlabeled trials (Appendix~\ref{app:eval}) makes the pretraining gain significant with calibrated and with equal weights (Tables~\ref{tab:decomp} and~\ref{tab:v2-subjstd}).

\paragraph{Normalization and loss-weighting effects.}
Two implementation choices further account for the limited raw gains in the Waveform and Frequency views. First, as shown above, spectral whitening in the Waveform loss under-weights slow ($0$--$2$\,Hz) potentials. Second, the Frequency encoder standardizes input log-powers using corpus-wide statistics, which compresses individual evaluation datasets into a narrow dynamic range (within-dataset standard deviations of $0.07$ to $0.44$ rather than $1.0$). Replacing corpus-wide scaling with per-dataset input standardization raises both the pretrained and randomly initialized Frequency encoders by approximately four points on EEGMat (from 69.5\% to 73.1\% for the masked pretrained encoder, and from 69.1\% to 73.9\% for random initialization), the level of the Frequency operator alone (72.3\%).

\paragraph{Log-power-only Frequency operator control (input-matched to the encoder).}
In the default Frequency operator (Equation~\ref{eq:op-frequency}; Appendix~\ref{app:views}), the 8{,}192-column CountSketch concatenates a 4{,}096-column sketch of per-sensor log-power $P_{c,b}$ with a 4{,}096-column sketch of the cross-sensor phase-consistency resultant $r_b$, whereas the Frequency encoder (both pretrained and randomly initialized) takes only the standardized log-power $P_{c,b}$ as input. To verify that this extra $r_b$ block in the operator does not bias the comparison or alter the relative ordering of controls, we evaluated two fixed log-power-only operator baselines across all thirteen datasets under the exact same ridge readout and fusion protocol: an 8{,}192-column CountSketch of $P_{c,b}$ alone ($O_{\text{power, 8k}}$, width-matched to the encoder and the default operator $O_{\text{full}}$) and the exact 4{,}096-column log-power half of the default operator ($O_{\text{power, 4k}}$). Across the 131 held-out subjects of the nine leave-one-subject-out datasets, removing $r_b$ changes the single-view Frequency operator by $-0.21$ points without alignment ($p=0.47$; mean BAC $61.22\%$ for $O_{\text{power, 8k}}$ and $61.13\%$ for $O_{\text{power, 4k}}$ vs.\ $61.15\%$ for $O_{\text{full}}$, against $60.04\%$ for random initialization, $60.10\%$ for 25\%-masked, and $59.73\%$ for the autoencoder) and by $+0.09$ points with alignment ($p=0.74$; $64.65\%$ and $64.59\%$ vs.\ $64.77\%$, against $64.44\%$ random, $65.13\%$ masked, and $64.15\%$ autoencoder; on CHB-MIT with alignment, the autoencoder's gain over the operator strengthens from $+1.4$ points, $p=0.070$, to $+1.8$ points, $p=0.042$). Pooled across all 161 held-out subjects and folds of the twelve percentage-metric datasets without alignment (Table~\ref{tab:decomp}), replacing $O_{\text{full}}$ with $O_{\text{power, 8k}}$ (or $O_{\text{power, 4k}}$) leaves every five-view and single-view comparison intact: five-view $\text{Pre.}-\text{operator}$ is $+2.70$ ($p=1.6\times10^{-7}$; $+2.74$, $p=5.5\times10^{-8}$ for 4k) vs.\ $+2.80$ ($1.9\times10^{-8}$) under calibrated weights, $+1.96$ ($2.7\times10^{-4}$) vs.\ $+1.93$ ($3.7\times10^{-4}$) under equal weights, $+2.07$ ($1.2\times10^{-6}$) vs.\ $+2.19$ ($4.6\times10^{-7}$) for 25\%-masked calibrated, and $+1.80$ ($1.2\times10^{-4}$) vs.\ $+1.76$ ($2.3\times10^{-4}$) for 25\%-masked equal; with alignment (131 subjects), five-view $\text{Pre.}-\text{operator}$ is $+2.21$ ($3.9\times10^{-6}$) vs.\ $+2.22$ ($6.8\times10^{-6}$) calibrated and $+1.72$ ($0.0037$) vs.\ $+1.59$ ($0.012$) equal-weighted. On single-view Frequency across the 161 units without alignment, $\text{Pre.}-\text{operator}$ moves slightly from $-1.95$ ($4.9\times10^{-5}$) to $-1.78$ ($3.7\times10^{-4}$) for the autoencoder and from $-1.09$ ($0.029$) to $-0.91$ ($0.075$, n.s.) for the 25\%-masked encoder (with alignment: $-1.15$, $p=0.26$, and $+0.26$, $p=0.35$). On TUAB, Sleep-EDFx, Things-EEG2, and SEED-VIG, five-view $\text{Pre.}-\text{operator}$ with $O_{\text{power, 8k}}$ is $+1.85$ points on TUAB ($p=0.002$), $+3.40$ on Sleep-EDFx ($p=0.004$), $+6.08$ on Things-EEG2 ($p=0.002$), and $+0.075$ in Pearson $r$ on SEED-VIG ($p=0.046$, reaching statistical significance vs.\ $+0.070$, $p=0.089$, under $O_{\text{full}}$). Adding or removing the phase-consistency statistic $r_b$ thus produces zero sign flips in five-view fusion on any dataset and preserves the relative ranking of all controls.

\paragraph{Higher-order structure in released encoders.}
Finally, we test whether released foundation-model encoders expose non-stationary second-order cross-channel interactions. The target quantity is the change in correlation between electrodes C3 and C4 from the first half to the second half of a 4\,s motor-imagery window (800 windows across 8 subjects, evaluated leave-one-subject-out). The test perturbation reverses this within-window coupling trajectory while holding every channel's full-window power spectrum and the window-wide cross-spectrum fixed, so a representation can detect the change only by tracking time-varying cross-channel co-fluctuations. Performance is quantified by skill score ($1.0$: perfect recovery; $0.0$: predicting zero change).

Our parameter-free Relation operator achieves a skill score of 0.42, whereas the pretrained encoders of the five released models reach 19--65\% of this level (0.08 to 0.27; Table~\ref{tab:v2-higherorder}). By contrast, on the first-order band-power modulation test (Section~\ref{sec:released}), the pretrained encoders of CBraMod and EEGPT reached 91--94\% of the fixed power operator's $R^2$ ($0.93$ and $0.90$ vs.\ $0.99$). Because a linear readout cannot multiply channels, such second-order structure is decodable only if the feature space or the objective forms it. Appendix~\ref{app:branch} gives the component analysis of CBraMod, in which one component lowers the reconstruction error through the background signal while making the stimulus harder to decode.

\begin{table}[htbp]
\centering\small

\caption{\textbf{Released encoders follow a change of coupling within a
window less well than the Relation operator} (skill at the change in
correlation between C3 and C4 from the first to the second half of a 4\,s
motor-imagery window; 1: perfect; 0: no better than predicting no change).}
\label{tab:v2-higherorder}
\begin{tabular}{@{}lrr@{}}
\toprule
Representation & Random initialization (3 seeds) & Pretrained encoder \\
\midrule
CBraMod & 0.13--0.25 & 0.17 \\
EEGPT & 0.05--0.07 & 0.27 \\
LaBraM & 0.08--0.19 & 0.24 \\
ST-EEGFormer & 0.09 & 0.27 \\
LUNA & 0.12--0.23 & 0.08 \\
\midrule
Relation operator (ours) & \multicolumn{2}{c}{0.42} \\
\bottomrule
\end{tabular}
\end{table}

\FloatBarrier
\section{Further related work}
\label{app:related}
This appendix gives the lineage that Section~\ref{sec:related} summarizes,
and Table~\ref{tab:closest} sets related designs beside \method{}.

The term preconditioning comes from optimization, where a change of coordinates speeds up learning \citep{nocedal2006}; input representations likewise set how fast a network learns a function \citep{ntk,rahaman2019}. Our evaluation also draws on further work on linear probing \citep{hewitt2019,kumar2022} and on audits of EEG foundation models \citep{capture,audit}, and on the observations that gradient descent favors simple predictive features \citep{starvation} and that reconstruction favors high-variance components \citep{balestriero2024}.

\begin{table}[htbp]
\centering\scriptsize

\setlength{\tabcolsep}{3pt}
\caption{\textbf{Related designs differ from \method{} in where
signal-processing knowledge enters and in how views are trained}
(J: views or experts trained jointly; I: independently; shared: parameters
shared across views or experts).}
\label{tab:closest}
\begin{tabularx}{\linewidth}{@{}>{\raggedright\arraybackslash}p{0.14\linewidth}>{\raggedright\arraybackslash}X>{\raggedright\arraybackslash}X>{\raggedright\arraybackslash}p{0.16\linewidth}>{\raggedright\arraybackslash}p{0.16\linewidth}@{}}
\toprule
Work & Input space & Objective & Encoders & Combination \\
\midrule
\method{} (ours) & Five fixed operator outputs: calibrated waveform; log power per sensor and 1-Hz group; reference- and gain-free cross-spectral shape; polarity-free scalp states; level plus causal differences & Masked whitened-spectrum reconstruction (Waveform), future-change prediction (Dynamics), autoencoding of the operator output (others) & 5; I; none shared; no cross-view loss & Readout only; fine-tuning per view \\
TF-C \citep{tfc} & Raw series; FFT spectrum & Contrast within each domain plus time--frequency consistency & 2; J & Concatenation, fine-tuned \\
CodeBrain \citep{codebrain} & Raw patches and their DFT & Waveform and DFT reconstruction into two codebooks, then masked token prediction & Shared tokenizer, one backbone; J & Fine-tuning \\
Uni-NTFM \citep{unintfm} & Time path and band-power path & Masked autoencoding with a loss in each path & One mixture-of-experts backbone; J; shared & Probe or fine-tuning \\
BandVQ \citep{bandvq} & Five band-pass waveforms & Per-band VQ reconstruction, then masked code prediction & 5 tokenizers I; one shared Transformer & Concatenation, fine-tuned \\
LaBraM \citep{labram} & Raw patches & Tokenizer predicts Fourier amplitude and phase; masked code prediction & Tokenizer and one Transformer & Fine-tuning \\
MV-SSTMA \citep{mvsstma} & Differential entropy per channel and band & Masked-channel reconstruction of the same features & 1 & Fine-tuning \\
DeeperBrain \citep{deeperbrain} & Raw patches & Raw reconstruction plus 19 statistics (relative power, PLV, coupling, entropy) & 1, two heads & Probe or fine-tuning \\
mulEEG \citep{muleeg} & Raw; spectrogram & Contrast within and across views plus a loss that keeps views apart & 2; J & Probe on the time encoder \\
CoSleep \citep{cosleep} & Raw; spectrogram & Per-view predictive coding, then co-training & 2; I, then coupled & Two-view classifier \\
Kazatzidis \& Mehrkanoon \citep{kazatzidis2024} & Raw windows for every encoder & One pretext task per encoder & 3; I & Concatenated features, logistic regression \\
SpecMoE \citep{specmoe} & Raw EEG with masked STFT & Waveform and spectral-amplitude reconstruction & 3 identical experts on thirds of one corpus; I & Gated concatenation, fine-tuned \\
BrainMoE (fMRI) \citep{brainmoe} & BOLD series or connectivity matrix & Reconstruction & One expert per cognitive state; I & Router and adapter, fine-tuned \\
\bottomrule
\end{tabularx}
\end{table}

\paragraph{Classical EEG features.}
The operators of \method{} descend from classical EEG analysis, which has
produced time-locked averages \citep{luck2014}, band power
\citep{erd,welch1967}, common spatial patterns \citep{blankertz2008,fbcsp},
Riemannian covariance \citep{barachant2012,congedo2017}, coherency
\citep{nolte2004}, canonical correlation for steady-state responses
\citep{lin2006,nakanishi2018}, periodic and aperiodic spectra
\citep{specparam}, polarity-free microstates \citep{michel2018} and Euclidean
alignment \citep{he2020ea}.

\paragraph{Spectral inputs and targets in EEG foundation models.}
Several released models already read spectral information: BIOT tokenizes
short-time spectra \citep{biot}, LUNA adds Fourier magnitude and phase to
temporal patches \citep{luna}, CBraMod embeds each patch through its
spectrum as well as its samples \citep{cbramod}, and LaBraM trains its
tokenizer to predict Fourier amplitude and phase \citep{labram}. Each trains
one representation with one objective; our views choose the observation
space, its invariances and the objective together, one view at a time.
TF-C, BTSF and SplitSEE couple a raw-signal encoder and a
spectral encoder through their losses \citep{tfc,btsf,splitsee}, and
CodeBrain, TFM-Tokenizer and Uni-NTFM pass time and frequency paths into one
backbone \citep{codebrain,tfmtokenizer,unintfm}. MV-SSTMA reconstructs
differential-entropy features in their own space \citep{mvsstma}, and
DeeperBrain and SpecBraM predict physiological statistics from the raw
signal \citep{deeperbrain,specbram}. SpecBraM, concurrent with this work,
finds that band-power targets help some tasks and not others. Cross-view
objectives reward agreement \citep{tian2020cmc,tfc,kdc2,cosleep}, while
mulEEG adds a term that keeps its time and spectrogram views apart
\citep{muleeg}. Experts pretrained separately and combined downstream are
split by data subset in SpecMoE and Branch-Train-Merge
\citep{specmoe,btm}, by cognitive state in BrainMoE \citep{brainmoe} and by
modality in Brain Harmony and PhysioWave \citep{brainharmony,physiowave}; in
\method{} they are split by operator over one corpus.
Independent training thus has precedents in SpecMoE and
BrainMoE, which use it to split data or cognitive states. Our purpose is
different: each view is trained on its own objective alone, in its own
feature space, which agrees with findings in supervised multimodal learning that
joint training under-learns modality-specific features
\citep{wang2020multimodal,du2023unimodal}.

\paragraph{Preconditioning.}
In optimization, a preconditioner is a fixed change of variables that makes a
solution easier to reach \citep{nocedal2006}. Deep learning applies the idea
to inputs \citep{lecun1998}, activations \citep{ioffe2015} and updates
\citep{amari1998,martens2015,adam}, and input representations set how fast
functions are learned \citep{ntk,arora2019,rahaman2019,fourierfeatures}.

\paragraph{Measuring representations.}
Usable information separates structure present in data from structure a
bounded learner can use \citep{xu2020usable}; probes measure what a frozen
representation offers a readout \citep{alain2017,hewitt2019,kumar2022}; and
audits of EEG foundation models separate what a representation encodes from
what a task uses \citep{capture,audit}.

\FloatBarrier
\section{Cost and exposure to evaluation data}
\label{app:cost}
\method{} is one model with five parallel branches that share no
parameters and no objective, so its cost is that of all five branches
together. Table~\ref{tab:cost} sets this cost beside that of the
released models compared in Section~\ref{sec:fusion}, and
Table~\ref{tab:cost-data} lists the pretraining data, the passes over them,
the pretraining hardware and the exposure to evaluation data of every
compared model.

\begin{table}[htbp]
\centering\small

\setlength{\tabcolsep}{4pt}
\caption{\textbf{\method{} takes fewer pretraining GPU-hours than every
compared model that reports its training time, with batch-32 inference
latency below ST-EEGFormer and above compact single-branch encoders} (one
22-channel, 4\,s window; single-task latency on an idle RTX~5090 at batch 32
in float32, the whole model in one process, each model after its own
preprocessing and channel rule; pretraining in A100-equivalent GPU-hours,
converted from the GPU count and run time reported in each paper; n/r: not
reported). \(^{a}\)The encoder only; the released file also holds a
79.5\,M-parameter decoder used in pretraining. \(^{b}\)Parameters run in the
forward pass: a vector quantizer passes no gradient to the tokenizer layers
before it, which run at inference.}
\label{tab:cost}
\begin{tabular}{@{}lrrrr@{}}
\toprule
Model & Parameters & GFLOPs & GPU ms & Pretraining \\
 & & per window & per window & GPU-hours \\
\midrule
\method{} (one model, five branches) & 19.3\,M & 33.4 & 2.20 & 24--27 \\
CBraMod \citep{cbramod} & 4.9\,M & 0.87 & 0.08 & about 171 \\
LaBraM \citep{labram} & 5.8\,M & 1.10 & 0.10 & n/r \\
LUNA \citep{luna} & 6.6\,M & 0.41 & 0.09 & 192 \\
EEGPT \citep{eegpt} & 25.3\,M & 21.1 & 0.52 & n/r \\
ST-EEGFormer \citep{steegformer} & 85.2\,M & 138.1 & 3.49 & n/r \\
\midrule
BENDR \citep{bendr} & 4.0\,M & 0.55 & 0.03 & n/r \\
BIOT \citep{biot} & 3.2\,M & 0.82 & 0.07 & n/r \\
Neuro-GPT \citep{neurogpt} & 0.16\,M\(^{a}\) & 0.13 & 0.03 & n/r \\
TFM-Tokenizer \citep{tfmtokenizer} & 1.5\,M\(^{b}\) & 0.95 & 0.15 & n/r \\
BrainOmni-Tiny \citep{brainomni} & 10.7\,M\(^{b}\) & 10.6 & 0.64 & 400 \\
BrainOmni-Base \citep{brainomni} & 34.5\,M\(^{b}\) & 29.0 & 1.14 & 464 \\
SingLEM \citep{singlem} & 3.3\,M & 2.68 & 0.38 & n/r \\
\bottomrule
\end{tabular}
\end{table}

\paragraph{Inference.}
At inference, running five branches incurs higher latency than compact single-branch encoders while remaining faster than the largest transformer baseline at batch size 32 (Table~\ref{tab:cost}). Total FLOPs per window (33.4 GFLOPs) lie between EEGPT (21.1) and ST-EEGFormer (138.1), and single-task latency on an idle RTX~5090 at batch size 32 is 2.20\,ms per window across five CUDA streams (70.3\,ms per batch; 2.28\,ms per window when executed sequentially), below ST-EEGFormer (3.49\,ms) and above single-branch encoders of 0.16--34.5\,M parameters (0.03--1.14\,ms; EEGMamba, evaluated in Appendix~\ref{app:further} with 3.3\,M parameters, takes 0.14\,ms per window at batch 32 and 4.57\,ms at batch 1). Per branch at batch 32, GPU latency is 1.02\,ms per window for Relation, 0.57\,ms for Frequency, 0.53\,ms for Dynamics, 0.10\,ms for Projective, and 0.08\,ms for Waveform. At batch size 1, single-window GPU latency is 19.6\,ms (22.1\,ms sequentially), led by the Relation branch (11.3\,ms, including 2.4\,ms for the Relation operator's multi-band Hermitian eigendecompositions). On CPU, count-sketch projection adds 2.4\,ms per window at batch 32 and downstream probability calibration with linear ridge prediction adds approximately 2\,ms per window.

In Table~\ref{tab:cost}, parameter counts reflect the inference-time feature extractors (19.3\,M across all five branches), excluding pretraining-only prediction and retention heads that are included in Table~\ref{tab:arch-details}; for TFM-Tokenizer and BrainOmni, whose vector quantizers stop gradients during pretraining, we count all parameters executed in the forward pass. GFLOPs count matrix multiplications, convolutions, and attention operations (with one multiply--add counted as two FLOPs). Latency is measured strictly single-task (no concurrent GPU workloads) as the median of 50 timed forward passes after 10 warm-up iterations in float32 (TF32 disabled) on an idle RTX~5090; for the released models we time the encoder's forward pass after their own preprocessing and channel rule, and their outputs equal the features evaluated in Section~\ref{sec:fusion}.

\paragraph{Pretraining.}
Among all compared foundation models that report training compute, \method{} requires the fewest pretraining GPU-hours. Because the five views are independent, they can be trained in parallel on separate GPUs; the longest branch completes in roughly 12 hours, and all five branches together consume 35--40 RTX~5090 GPU-hours, corresponding to 24--27 A100-equivalent GPU-hours scaled by peak bfloat16 throughput. By comparison, based on the hardware and wall-clock times reported in their respective papers, CodeBrain \citep{codebrain} requires 108 A100-equivalent GPU-hours, CBraMod approximately 171, LUNA 192 (4 to 8 times more than \method{}), BrainOmni 400 and 464 for its Tiny and Base variants (15 to 19 times more), and ST-EEGFormer reports 32{,}614 GPU-hours for its production run without stating which variants it covers. Across all five branches, \method{} processes approximately 26{,}500 cumulative hours of EEG (Table~\ref{tab:exposure}, counting full windows for Relation), which is 3.5 to 50 times fewer signal-hours than CodeBrain, CBraMod, and LUNA, while total pretraining FLOPs ($\approx 10^{18}$) remain in the same range as CBraMod and LUNA because each window is encoded across five branches.

\paragraph{Exposure to evaluation data.}
The pretraining corpus of \method{} excludes every source of the
thirteen benchmark datasets (Appendix~\ref{app:data-v2}). Among the five
released models, SEED is in the pretraining data of EEGPT and LaBraM, and
BCI~IV-2a and BCI~IV-2b are in that of ST-EEGFormer, according to their
papers. Table~\ref{tab:cost-data} gives, for every compared model, the
benchmark datasets in its pretraining data, by the benchmark's own
marks and by the model's paper. Of the remaining benchmark models, only BIOT
and TFM-Tokenizer have one of the nine datasets of this paper, CHB-MIT, in
their pretraining data. The benchmark and two papers disagree on TUAB:
SingLEM's corpus contains it, which the benchmark leaves unmarked, and LUNA
states that TUAB was excluded, which the benchmark marks.

In Table~\ref{tab:cost-data}, pretraining data, epochs and hardware
come from each model's paper. Passes over the data are hours times epochs
and ignore window overlap and validation splits, so they are approximate.
We use the papers' figures because, for four models, the benchmark's
data-size column differs from the data on which the evaluated weights were
trained: BIOT's
figure includes ECG recordings, CBraMod's is the whole TUEG archive
(27{,}062 hours, against about 9{,}246 used), SingLEM's counts
single-channel hours, and BrainOmni's includes 656 hours of MEG.

\begin{table}[htbp]
\centering\scriptsize

\setlength{\tabcolsep}{2.5pt}
\caption{\textbf{The pretraining corpus of \method{} contains none of the
benchmark datasets} (pretraining data and exposure to benchmark datasets of
every compared model; passes: epochs, then hours \(\times\) epochs in
millions, approximate; last column: benchmark datasets in the model's
pretraining, as marked by the benchmark unless noted; n/r: not reported;
--: source not accessible).}
\label{tab:cost-data}
\begin{tabularx}{\linewidth}{@{}>{\raggedright\arraybackslash}p{0.15\linewidth}>{\raggedright\arraybackslash}X>{\raggedright\arraybackslash}p{0.13\linewidth}>{\raggedright\arraybackslash}p{0.2\linewidth}>{\raggedright\arraybackslash}p{0.15\linewidth}@{}}
\toprule
Model & Pretraining data & Passes & Hardware & Benchmark datasets in pretraining \\
\midrule
LaBraM-Base \citep{labram} & About 20 datasets, 2{,}534.78\,h & 50 epochs; 0.13M & 8\(\times\)A800; time n/r & SEED \\
EEGPT \citep{eegpt} & Five datasets, 279 subjects; hours n/r & 200 epochs & 8\(\times\)RTX 3090; time n/r & SEED \\
CBraMod \citep{cbramod} & TUEG (14{,}987 subjects), about 9{,}246\,h after cleaning & 40 epochs; 0.37M & 4\(\times\)A5000, about 5 days & TUAB \\
LUNA-Base \citep{luna} & TUEG and Siena, 21{,}928\,h; 14{,}987 and 14 subjects & 60 epochs; 1.32M & 8\(\times\)A100, about 1 day & TUAB\(^{a}\) \\
ST-EEGFormer \citep{steegformer} & More than 8 million overlapping segments; hours n/r & n/r & 16\(\times\)A100; 32{,}614 GPU-hours reported & BCI~IV-2a, BCI~IV-2b\(^{b}\) \\
\midrule
BENDR \citep{bendr} & TUEG, \(>\)10{,}000 people; hours n/r & n/r & n/r & TUAB \\
BIOT \citep{biot} & PREST (6{,}478 recordings) and SHHS (5{,}445 recordings), about 56{,}600\,h; labeled CHB-MIT, IIIC, TUAB, TUEV & 100 epochs; 5.7M & 8\(\times\)A6000; time n/r & CHB-MIT, TUAB \\
Neuro-GPT \citep{neurogpt} & TUH EEG, 20{,}000 recordings, 5{,}656\,h & 135 epochs; 0.73M & n/r & TUAB \\
TFM-Tokenizer \citep{tfmtokenizer} & TUEV, TUAB, CHB-MIT, IIIC; at most 2{,}577\,h & 100 and 50 epochs & n/r & CHB-MIT, TUAB \\
BrainOmni-Tiny \citep{brainomni} & 22 datasets, 1{,}997\,h EEG and 656\,h MEG & 32 epochs; \(\leq\)0.085M & 16\(\times\)A100, about 11\,h and 14\,h (tokenizer, model) & none \\
BrainOmni-Base \citep{brainomni} & As Tiny & As Tiny & 16\(\times\)A100, about 11\,h and 18\,h & none \\
EEGMamba \citep{eegmamba} & Five datasets, 16{,}724\,h & -- & 1\(\times\)A5000, 120\,h\(^{c}\) & TUAB \\
SingLEM \citep{singlem} & 71 datasets (68 for the evaluated model), about 9{,}200 subjects and 10{,}200\,h & 16 epochs; 0.16M & 4\(\times\)A100; time n/r & none marked\(^{d}\) \\
MIRepNet\(^{e}\) \citep{mirepnet} & Seven motor-imagery datasets, 330 subjects & 100 epochs & 1\(\times\)RTX 3090, 3\,h\(^{c}\) & none \\
\midrule
\method{} & 61 sources, 2{,}321\,h & 30{,}000 updates of 32 windows per branch & RTX 5090, 35--40 GPU-hours in all & none \\
\bottomrule
\end{tabularx}
\par\smallskip\raggedright\scriptsize
\(^{a}\)The paper states that TUAB was excluded.
\(^{b}\)According to its paper.
\(^{c}\)The benchmark's Table~1; the paper's full text was not accessible
(EEGMamba) or does not report it (MIRepNet).
\(^{d}\)The corpus listed in the paper contains the TUAB recordings.
\(^{e}\)A motor-imagery model that the benchmark reports only in its
per-subject motor-imagery tables, which carry no marks.
\end{table}

\FloatBarrier
\section{Further controls and datasets}
\label{app:further}
This appendix reports a control for the place of the operator and
the results on further datasets of the benchmark.

\paragraph[The operator as input and as target]{The operator as input and as target.}
An operator can alternatively be used as a prediction target for a raw-waveform encoder, as in foundation models that predict Fourier spectra or physiological statistics from time-domain patches (Section~\ref{sec:related}). To isolate the effect of placing the operator at the input versus the target, we trained a controlled variant that differs from our Frequency view only in where the Frequency operator is applied. This control uses the raw waveform input, patching, and backbone architecture of the Waveform view (masking 25\% of the 250\,ms segments), but is trained to predict the full-window Frequency operator output under the exact target normalization, corpus, windowing, and 30{,}000-step schedule of the Frequency view. It is evaluated like every view, at the width of the Frequency view (8{,}192 dimensions), and its random-initialization control is the initial encoder of the Waveform view.

The control remains a waveform view (Table~\ref{tab:v2-optarget}). At random initialization it scores within 1.8 points of the Waveform view on every dataset, and after pretraining within 4.2 points (0.5 points lower on average). It is therefore strong where the Waveform view is strong: it is significantly higher than the Frequency view on the three motor-imagery and the two P300 datasets, and 3.2 points higher over all 131 held-out subjects ($p=3\times10^{-4}$). On steady-state responses, the task that the Frequency view targets, it is 6.1 points lower (88.9\% against 95.0\%, $p=0.016$) and below its own random initialization (91.8\%). Its gain over random initialization is 2.5 points over all subjects ($p=0.044$), significant on EEGMat and SEED and significantly negative on the two P300 datasets. In the model, the control in place of the Frequency view changes the score by $-0.3$ points ($p=0.25$) and lowers steady-state responses by 3.5 points. Predicting the output of an operator from the raw signal thus yields a second waveform view, which the model already has, whereas the operator at the input yields a view that the Waveform view does not provide. At the width of the Waveform view (32{,}768 dimensions), the control gives the same pattern ($+3.2$ points over the Frequency view, $p=2\times10^{-4}$; $-0.3$ points in the model, $p=0.56$).

\begin{table}[htbp]
\centering\small

\setlength{\tabcolsep}{4pt}
\caption{\textbf{A Waveform encoder trained to predict the output of the
Frequency operator remains a waveform view} (frozen encoders, ridge readout,
leave-one-subject-out; balanced accuracy, \%; Pre.: pretrained; Rand.:
random initialization; differences in points, Wilcoxon \(p\) in
parentheses). Model: the model with the control in place of the Frequency
view minus the model (AUROC on BNCI2014009).}
\label{tab:v2-optarget}
\begin{tabular}{@{}lrrrrrll@{}}
\toprule
 & \multicolumn{2}{c}{Waveform view} & \multicolumn{2}{c}{Control} & Frequency & & \\
\cmidrule(lr){2-3}\cmidrule(lr){4-5}
Dataset & Pre. & Rand. & Pre. & Rand. & Pre. & Frequency \(-\) control & Model \\
\midrule
BCI IV-2a & 43.2 & 49.3 & 42.3 & 47.6 & 32.8 & \(-9.5\) (0.004) & \(-0.3\) (1.0) \\
BCI IV-2b & 73.6 & 70.8 & 74.3 & 70.9 & 65.6 & \(-8.8\) (0.008) & \(-1.2\) (0.063) \\
BNCI2015001 & 62.0 & 62.1 & 64.5 & 62.0 & 59.6 & \(-4.9\) (0.010) & \(+0.2\) (0.73) \\
BNCI2014009 & 74.4 & 75.2 & 70.2 & 75.3 & 52.5 & \(-17.7\) (0.002) & \(+0.0\) (0.99) \\
Nakanishi2015 & 92.0 & 92.7 & 88.9 & 91.8 & 95.0 & \(+6.1\) (0.016) & \(-3.5\) (0.16) \\
EEGMat & 65.1 & 63.0 & 69.0 & 62.3 & 66.9 & \(-2.1\) (0.24) & \(-0.1\) (0.94) \\
BNCI2014008 & 68.7 & 69.0 & 64.9 & 69.0 & 53.6 & \(-11.3\) (0.008) & \(+0.0\) (1.0) \\
SEED & 47.2 & 42.0 & 48.0 & 42.1 & 46.5 & \(-1.5\) (0.42) & \(+0.0\) (0.74) \\
CHB-MIT & 60.5 & 55.9 & 59.8 & 55.8 & 65.1 & \(+5.3\) (0.080) & \(-0.0\) (0.98) \\
\midrule
Pooled & & & & & & \(-3.2\) (\(3\times10^{-4}\)) & \(-0.3\) (0.25) \\
\bottomrule
\end{tabular}
\end{table}

\paragraph[Full breakdown on TUAB, Sleep-EDFx, SEED-VIG, and Things-EEG2]{Full breakdown on TUAB, Sleep-EDFx, SEED-VIG, and Things-EEG2.}
Tables~\ref{tab:v2-three} and~\ref{tab:v2-three-views} detail the evaluations of \method{} and thirteen released encoders (adding EEGMamba \citep{eegmamba}) on TUAB \citep{lopez2015,obeid2016} (abnormality detection; 53{,}874 10\,s windows from 2{,}329 patients), Sleep-EDFx \citep{goldberger2000} (five-class sleep staging; 414{,}961 30\,s windows from 78 subjects, two bipolar derivations Fpz--Cz and Pz--Oz), SEED-VIG \citep{zheng2017vig} (vigilance regression; 20{,}355 8\,s windows from 21 subjects), and Things-EEG2 \citep{gifford2022} (visual image retrieval; 51{,}620 per-image averages from 10 subjects). Every system uses the ridge readout of Appendix~\ref{app:eval} with its penalty unchanged, and released features wider than 32{,}768 dimensions are reduced as in Section~\ref{sec:results}. The splits are the benchmark's, and the protocol follows the task in four respects. (i) On TUAB and Sleep-EDFx, the benchmark draws ten subject-disjoint folds three times with seeds 0, 1, and 2, and tests are paired over the ten folds of a seed; on SEED-VIG and Things-EEG2, each subject is held out in turn, and tests are paired over held-out subjects. (ii) We report both the calibrated static task-fusion rule of the main text (R-cal, Appendix~\ref{app:rules}, fitted on subject-disjoint inner partitions of each outer training fold without using outer test labels) and equal weights (averaging class probabilities on TUAB and Sleep-EDFx, predicted values on SEED-VIG, or unit-length predicted CLIP vectors on Things-EEG2). On Sleep-EDFx, only the Waveform, Frequency, and Dynamics views apply (Relation and Projective require more than two channels) and only five released encoders accept two bipolar derivations; for Sleep-EDFx calibrated fusion across the three outer seeds (0, 1, and 2), temperatures and view weights are fitted on the first group of the deterministic three-group inner subject partition. (iii) TUAB and Sleep-EDFx are scored by balanced accuracy, and SEED-VIG is scored within each held-out subject by root-mean-square error (RMSE) and Pearson correlation. On Things-EEG2, a ridge map predicts the CLIP vector \citep{radford2021} of the viewed image (fitted on three images of each of the 1{,}654 training concepts from the other nine subjects, and tested on the 200 disjoint test concepts of the held-out subject), scored by 2-way accuracy against all 199 negative test images and top-5 accuracy (rebuilt from the original recordings as per-image averages from $-0.2$ to $0.8$\,s). (iv) We also evaluate \method{} and all thirteen released encoders with the per-subject feature standardization of Section~\ref{sec:protocol}. On TUAB, 2{,}275 of 2{,}329 patients (95.0\% of windows) have a single diagnostic label across all windows; under whole-patient splits, subtracting each patient's feature mean sets every single-label patient's contribution to the linear feature--label cross-moment to zero up to numerical precision (matched controls on the first 32 Frequency features: global standardization 69.4\% AUROC, dividing by per-patient standard deviation only 70.2\%, subtracting per-patient mean only 50.0\%, full standardization 50.0\%), leaving all encoders at 50.1--50.8\% BAC. We therefore mark TUAB with alignment as N/A\dag\ across all models in Table~\ref{tab:v2-three} (this concerns feature centering under a linear readout, not signal-level covariance whitening).

Across all four datasets, \method{} under the calibrated static task-fusion rule (R-cal, the model's standard operating mode, as in Table~\ref{tab:main}; equal-weight averaging serves only as an uncalibrated control) shows strong pretraining gains and cross-paradigm transfer (Tables~\ref{tab:v2-three} and~\ref{tab:v2-three-views}). On TUAB, \method{} reaches 82.3\% BAC (90.1\% AUROC) under calibrated fusion (82.4\% / 90.3\% for the 25\%-masked variant; $+1.3$ points over the equal-weight control at 81.0\% / 88.9\%, $p\le0.004$). It is significantly higher than all thirteen evaluated encoders in every seed ($p\le0.004$), including EEGPT (80.5\%, $+1.7$ points), CBraMod (78.7\%, $+3.6$ points), and EEGMamba (76.7\%, $+5.6$ points), although eight of the thirteen have TUAB in their pretraining data; pretraining adds 11.2 points in Waveform and 10.0 points in Dynamics over random initialization. On Sleep-EDFx across the three outer seeds, \method{} under calibrated fusion reaches 66.5\% BAC without alignment and 67.8\% with alignment (67.7\% and 68.8\% for the 25\%-masked variant, which outperforms the autoencoder in every seed, $p\le0.010$; the equal-weight control reaches 67.2\% and 68.7\%, or 68.4\% and 69.8\% masked), significantly outperforming all five applicable released encoders in every seed both without and with alignment ($p\le0.020$; fold-mean $p=0.002$), including CBraMod (64.1\% unaligned, 64.7\% aligned), EEGMamba (63.9\% / 65.9\%), LUNA (60.8\% / 61.6\%), TFM-Tokenizer (48.8\% / 49.4\%), and SingLEM (42.5\% / 43.0\%); pretraining adds 13.8--14.1 points in Waveform and 7.2--8.3 points in Dynamics. On SEED-VIG, \method{} with alignment reaches 0.210 RMSE and $r=0.60$ (0.208 and $r=0.60$ masked), leading all thirteen aligned released encoders in both error and correlation (significantly lower RMSE than eleven of thirteen, $p\le0.026$, and numerically ahead of ST-EEGFormer at 0.216 and EEGPT at 0.218); without alignment, it reaches 0.232 RMSE and $r=0.57$ (0.228 for the masked variant; 0.227 for the equal-weight control), with significantly lower RMSE than eight to nine of the thirteen released encoders (including EEGMamba at 0.245, $p\le0.046$) and higher correlation than all thirteen. On Things-EEG2, whereas the equal-weight control (54.5\% 2-way / 4.2\% top-5) gives equal weight to two views whose invariances make them uninformative on visual retrieval (Frequency 50.5\% and Relation 50.4\%) alongside Waveform (58.8\%) and Dynamics (57.5\%), calibrated fusion (R-cal) reaches 58.1\% 2-way and 5.5\% top-5 accuracy without alignment ($+3.6$ points over the equal-weight control, $p=0.002$) and 58.3\% / 5.8\% with alignment ($+3.6$ points over 54.7\% / 4.0\%, $p=0.002$), significantly beating twelve of the thirteen released encoders both without alignment and with alignment ($p\le0.037$, including EEGMamba at 56.9\% / 57.1\%, EEGPT at 56.4\% / 56.5\%, and CBraMod at 55.7\% / 55.9\%), trailing only ST-EEGFormer (60.1\%).

\begin{table}[htbp]
\centering\scriptsize

\setlength{\tabcolsep}{1.5pt}
\caption{\textbf{TUAB, Sleep-EDFx, SEED-VIG, and Things-EEG2: our model and thirteen released
encoders under the same ridge readout} (frozen encoders; TUAB and Sleep-EDFx: balanced
accuracy, \%; SEED-VIG: root-mean-square error and Pearson \(r\); Things-EEG2:
2-way and top-5 accuracy, \%). \(\Delta\): our pretrained model with calibrated weights minus the
row, in the first score of the dataset, with the paired Wilcoxon \(p\) in
parentheses (TUAB and Sleep-EDFx: one value if the three seeds agree, their range
otherwise). \ddag: TUAB is in the pretraining data of the model (Table~\ref{tab:cost-data}). \dag: TUAB has one label per patient for 2{,}275 of 2{,}329 patients, so per-patient feature centering removes the linear between-patient diagnostic signal. ---: encoder does not accept two bipolar channels (Sleep-EDFx).}
\label{tab:v2-three}
\resizebox{\linewidth}{!}{%
\begin{tabular}{@{}lrlrlrrlrrl@{}}
\toprule
 & \multicolumn{2}{c}{TUAB} & \multicolumn{2}{c}{Sleep-EDFx} & \multicolumn{3}{c}{SEED-VIG} & \multicolumn{3}{c}{Things-EEG2} \\
\cmidrule(lr){2-3}\cmidrule(lr){4-5}\cmidrule(lr){6-8}\cmidrule(l){9-11}
System & BAC & \(\Delta\) & BAC & \(\Delta\) & RMSE & \(r\) & \(\Delta\) & 2-way & Top-5 & \(\Delta\) \\
\midrule
\multicolumn{11}{@{}l}{\emph{No alignment}} \\
Our model (calibrated) & \textbf{82.3} & & \textbf{66.5} & & 0.232 & \textbf{0.57} & & 58.1 & 5.5 & \\
\quad 25\%-masked (calibrated) & \textbf{82.4} & \(-0.1\) (0.05--0.38) & \textbf{67.7} & \(-1.2\) (0.002--0.010) & 0.228 & \textbf{0.57} & \(+0.004\) (0.52) & 58.1 & 5.5 & \(+0.0\) (1.0) \\
\quad equal-weight control & 81.0 & \(+1.3\) (0.002--0.004) & \textbf{67.2} & \(-0.7\) (0.004) & 0.227 & \textbf{0.57} & \(+0.005\) (0.68) & 54.5 & 4.2 & \(+3.6\) (0.002) \\
Our model, random init. & 79.3 & \(+3.0\) (0.002) & 63.4 & \(+3.1\) (0.002) & 0.223 & 0.54 & \(+0.009\) (0.46) & 53.9 & 3.7 & \(+4.1\) (0.002) \\
Our model, operators & 80.6 & \(+1.7\) (0.002) & 63.3 & \(+3.2\) (0.002) & 0.255 & 0.50 & \(-0.023\) (0.88) & 52.0 & 3.2 & \(+6.1\) (0.002) \\
\cmidrule(lr){1-11}
CBraMod & 78.7\ddag & \(+3.6\) (0.002) & 64.1 & \(+2.4\) (0.002--0.014) & 0.262 & 0.49 & \(-0.030\) (0.004) & 55.7 & 4.6 & \(+2.4\) (0.002) \\
EEGPT & 80.5 & \(+1.7\) (0.002--0.004) & --- & & 0.227 & 0.55 & \(+0.005\) (0.84) & 56.4 & 4.9 & \(+1.7\) (0.002) \\
LaBraM & 75.7 & \(+6.5\) (0.002) & --- & & 0.247 & 0.46 & \(-0.016\) (0.096) & 55.0 & 4.3 & \(+3.1\) (0.002) \\
ST-EEGFormer & 78.2 & \(+4.1\) (0.002) & --- & & 0.226 & 0.53 & \(+0.006\) (0.76) & 60.1 & 6.6 & \(-2.0\) (0.002) \\
LUNA & 71.9\ddag & \(+10.4\) (0.002) & 60.8 & \(+5.7\) (0.002) & 0.246 & 0.37 & \(-0.014\) (0.046) & 52.4 & 3.0 & \(+5.7\) (0.002) \\
EEGMamba & 76.7\ddag & \(+5.6\) (0.002) & 63.9 & \(+2.6\) (0.002) & 0.245 & 0.45 & \(-0.014\) (0.046) & 56.9 & 5.3 & \(+1.1\) (0.037) \\
BENDR & 60.8\ddag & \(+21.5\) (0.002) & --- & & 0.268 & 0.05 & \(-0.036\) (\(4\times10^{-4}\)) & 51.6 & 3.1 & \(+6.5\) (0.002) \\
BIOT & 75.7\ddag & \(+6.6\) (0.002) & --- & & 0.296 & 0.43 & \(-0.064\) (0.005) & 51.0 & 2.7 & \(+7.1\) (0.002) \\
Neuro-GPT & 73.6\ddag & \(+8.6\) (0.002) & --- & & 0.250 & 0.46 & \(-0.018\) (0.038) & 51.6 & 3.1 & \(+6.5\) (0.002) \\
TFM-Tokenizer & 71.5\ddag & \(+10.7\) (0.002) & 48.8 & \(+17.7\) (0.002) & 0.257 & 0.32 & \(-0.025\) (0.001) & 50.4 & 2.7 & \(+7.7\) (0.002) \\
BrainOmni-Tiny & 77.8 & \(+4.4\) (0.002) & --- & & 0.241 & 0.47 & \(-0.009\) (0.49) & 55.3 & 4.2 & \(+2.8\) (0.002) \\
BrainOmni-Base & 78.6 & \(+3.7\) (0.002) & --- & & 0.236 & 0.49 & \(-0.005\) (0.89) & 55.3 & 4.4 & \(+2.7\) (0.002) \\
SingLEM & 56.7\ddag & \(+25.6\) (0.002) & 42.5 & \(+24.0\) (0.002) & 0.262 & 0.10 & \(-0.030\) (0.001) & 55.8 & 3.9 & \(+2.3\) (0.002) \\
\midrule
\multicolumn{11}{@{}l}{\emph{With alignment (per-subject feature standardization)}} \\
Our model (calibrated) & N/A\dag & & \textbf{67.8} & & \textbf{0.210} & \textbf{0.60} & & 58.3 & 5.8 & \\
\quad 25\%-masked (calibrated) & N/A\dag & & \textbf{68.8} & \(-1.0\) (0.002--0.004) & \textbf{0.208} & \textbf{0.60} & \(+0.002\) (0.29) & 58.3 & 5.7 & \(+0.0\) (1.0) \\
\quad equal-weight control & N/A\dag & & \textbf{68.7} & \(-1.0\) (0.002) & \textbf{0.210} & \textbf{0.59} & \(+0.001\) (0.97) & 54.7 & 4.0 & \(+3.6\) (0.002) \\
Our model, random init. & N/A\dag & & 65.0 & \(+2.8\) (0.002) & 0.218 & 0.56 & \(-0.008\) (0.004) & 54.0 & 3.6 & \(+4.3\) (0.002) \\
Our model, operators & N/A\dag & & 63.3 & \(+4.5\) (0.002) & 0.219 & 0.56 & \(-0.008\) (0.007) & 52.2 & 3.5 & \(+6.1\) (0.002) \\
\cmidrule(lr){1-11}
CBraMod & N/A\dag & & 64.7 & \(+3.1\) (0.002) & 0.221 & 0.55 & \(-0.011\) (0.001) & 55.9 & 4.6 & \(+2.4\) (0.002) \\
EEGPT & N/A\dag & & --- & & 0.218 & 0.58 & \(-0.007\) (0.22) & 56.5 & 4.5 & \(+1.8\) (0.002) \\
LaBraM & N/A\dag & & --- & & 0.227 & 0.50 & \(-0.017\) (\(2\times10^{-5}\)) & 55.1 & 4.2 & \(+3.2\) (0.002) \\
ST-EEGFormer & N/A\dag & & --- & & 0.216 & 0.56 & \(-0.005\) (0.096) & 60.1 & 6.3 & \(-1.8\) (0.006) \\
LUNA & N/A\dag & & 61.6 & \(+6.1\) (0.002) & 0.237 & 0.42 & \(-0.026\) (\(2\times10^{-6}\)) & 52.4 & 3.2 & \(+6.0\) (0.002) \\
EEGMamba & N/A\dag & & 65.9 & \(+1.9\) (0.002--0.020) & 0.224 & 0.51 & \(-0.013\) (\(9\times10^{-4}\)) & 57.1 & 5.1 & \(+1.2\) (0.027) \\
BENDR & N/A\dag & & --- & & 0.266 & 0.04 & \(-0.055\) (\(1\times10^{-6}\)) & 51.6 & 3.2 & \(+6.8\) (0.002) \\
BIOT & N/A\dag & & --- & & 0.232 & 0.46 & \(-0.021\) (\(2\times10^{-4}\)) & 51.1 & 3.2 & \(+7.2\) (0.002) \\
Neuro-GPT & N/A\dag & & --- & & 0.222 & 0.53 & \(-0.012\) (0.006) & 51.5 & 3.0 & \(+6.8\) (0.002) \\
TFM-Tokenizer & N/A\dag & & 49.4 & \(+18.4\) (0.002) & 0.245 & 0.38 & \(-0.035\) (\(1\times10^{-6}\)) & 50.4 & 2.5 & \(+7.9\) (0.002) \\
BrainOmni-Tiny & N/A\dag & & --- & & 0.222 & 0.53 & \(-0.012\) (0.006) & 55.3 & 4.0 & \(+3.0\) (0.002) \\
BrainOmni-Base & N/A\dag & & --- & & 0.220 & 0.55 & \(-0.009\) (0.026) & 55.4 & 4.3 & \(+2.9\) (0.002) \\
SingLEM & N/A\dag & & 43.0 & \(+24.8\) (0.002) & 0.255 & 0.14 & \(-0.045\) (\(1\times10^{-6}\)) & 55.8 & 4.1 & \(+2.5\) (0.002) \\
\bottomrule
\end{tabular}%
}
\end{table}

\begin{table}[htbp]
\centering\scriptsize

\setlength{\tabcolsep}{2.5pt}
\caption{\textbf{TUAB, Sleep-EDFx, SEED-VIG, and Things-EEG2: every view alone} (frozen, ridge
readout, without and with alignment; Pre.: pretrained encoder; Rand.: random initialization; Op.:
operator; TUAB and Sleep-EDFx: balanced accuracy, \%; SEED-VIG: root-mean-square error and
Pearson \(r\); Things-EEG2: 2-way accuracy, \%). \(^{*}\): the pretrained
encoder differs significantly from random initialization (TUAB and Sleep-EDFx: in every
seed; SEED-VIG: in error or \(r\)). \dag: TUAB alignment is N/A. ---: view requires more than two channels.}
\label{tab:v2-three-views}
\begin{tabular}{@{}lrrrrrrrrrrrrrrr@{}}
\toprule
 & \multicolumn{3}{c}{TUAB, BAC} & \multicolumn{3}{c}{Sleep-EDFx, BAC} & \multicolumn{3}{c}{SEED-VIG, RMSE} & \multicolumn{3}{c}{SEED-VIG, \(r\)} & \multicolumn{3}{c}{Things-EEG2, 2-way} \\
\cmidrule(lr){2-4}\cmidrule(lr){5-7}\cmidrule(lr){8-10}\cmidrule(lr){11-13}\cmidrule(l){14-16}
View & Pre. & Rand. & Op. & Pre. & Rand. & Op. & Pre. & Rand. & Op. & Pre. & Rand. & Op. & Pre. & Rand. & Op. \\
\midrule
\multicolumn{16}{@{}l}{\emph{No alignment}} \\
Waveform & 75.3\(^{*}\) & 64.1 & 57.0 & 62.3\(^{*}\) & 48.5 & 43.3 & 0.253 & 0.265 & 0.258 & 0.47\(^{*}\) & 0.09 & 0.03 & 58.8\(^{*}\) & 59.4 & 55.4 \\
Dynamics & 77.9\(^{*}\) & 67.9 & 65.1 & 65.1\(^{*}\) & 56.8 & 58.2 & 0.255 & 0.257 & 0.436 & 0.52\(^{*}\) & 0.30 & 0.31 & 57.5\(^{*}\) & 56.7 & 52.3 \\
Frequency & 75.8\(^{*}\) & 77.2 & 77.2 & 62.8\(^{*}\) & 64.5 & 61.6 & 0.249 & 0.234 & 0.256 & 0.49 & 0.51 & 0.48 & 50.5 & 50.6 & 51.5 \\
Relation & 81.9 & 81.5 & 80.3 & --- & --- & --- & 0.245 & 0.238 & 0.256 & 0.59 & 0.60 & 0.57 & 50.4 & 50.3 & 50.3 \\
Projective & 71.3\(^{*}\) & 69.0 & 73.1 & --- & --- & --- & 0.259 & 0.263 & 0.257 & 0.24 & 0.23 & 0.26 & 53.9\(^{*}\) & 52.3 & 50.3 \\
\midrule
\multicolumn{16}{@{}l}{\emph{With alignment}} \\
Waveform & N/A\dag & N/A\dag & N/A\dag & 63.1\(^{*}\) & 49.0 & 43.0 & 0.222\(^{*}\) & 0.258 & 0.259 & 0.52\(^{*}\) & 0.12 & \(-0.01\) & 58.8\(^{*}\) & 59.3 & 55.8 \\
Dynamics & N/A\dag & N/A\dag & N/A\dag & 65.8\(^{*}\) & 58.6 & 57.6 & 0.222\(^{*}\) & 0.245 & 0.249 & 0.55\(^{*}\) & 0.37 & 0.35 & 58.0\(^{*}\) & 56.8 & 52.7 \\
Frequency & N/A\dag & N/A\dag & N/A\dag & 62.7\(^{*}\) & 65.2 & 61.9 & 0.225\(^{*}\) & 0.219 & 0.226 & 0.48\(^{*}\) & 0.53 & 0.51 & 50.6 & 50.6 & 51.5 \\
Relation & N/A\dag & N/A\dag & N/A\dag & --- & --- & --- & 0.212 & 0.211 & 0.216 & 0.61 & 0.60 & 0.58 & 50.6\(^{*}\) & 50.3 & 50.5 \\
Projective & N/A\dag & N/A\dag & N/A\dag & --- & --- & --- & 0.250 & 0.253 & 0.248 & 0.28 & 0.26 & 0.30 & 53.9\(^{*}\) & 52.3 & 50.4 \\
\bottomrule
\end{tabular}
\end{table}

\FloatBarrier
\section{Optimization trajectories, view geometry, and diagnostic matrices}
\label{app:trajectories}
\begin{figure}[htbp]
\centering

\includegraphics[width=\linewidth]{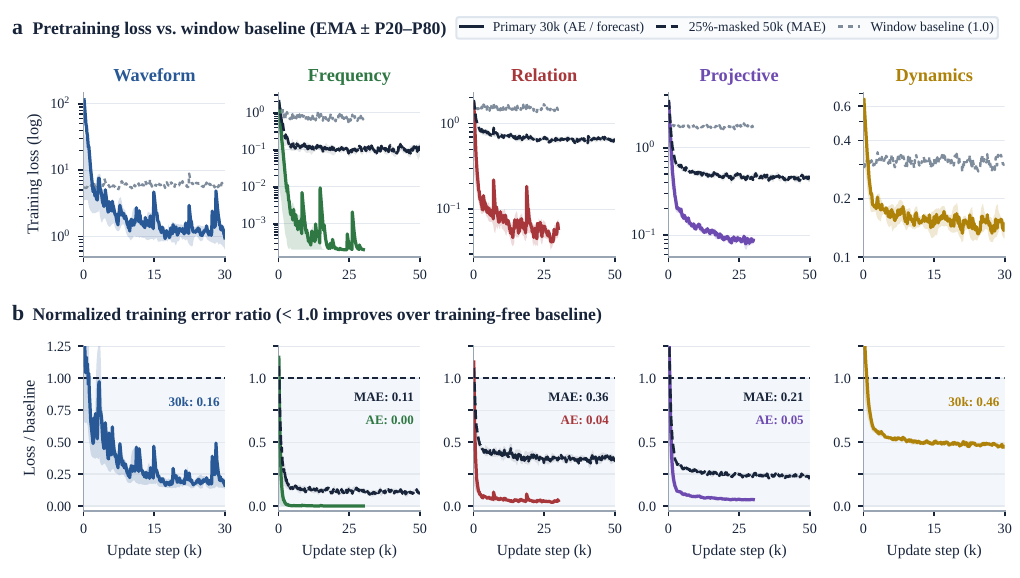}
\caption{\textbf{Self-supervised pretraining optimization curves across all five views.} \textbf{(a)} Per-update training objective loss against the corresponding simple per-window baseline over 30{,}000 updates (primary AE / forecasting objectives, solid) and 50{,}000 updates (25\%-masked variants on Frequency, Relation, and Projective, dashed). \textbf{(b)} Normalized ratio of encoder training loss to the trivial baseline (\(<1.0\) indicates improvement over the baseline).}
\label{fig:app-pretrain-curves}
\end{figure}

\begin{figure}[htbp]
\centering

\includegraphics[width=\linewidth]{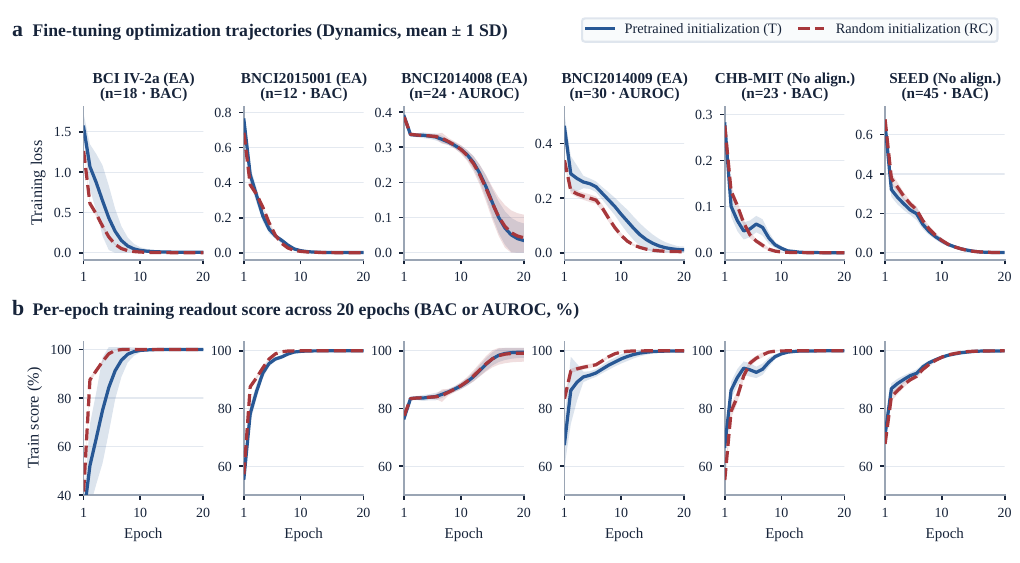}
\caption{\textbf{Full-model fine-tuning trajectories of the Dynamics encoder from pretrained (\(\mathrm{T}\)) and random (\(\mathrm{RC}\)) initialization} (mean \(\pm\) 1 SD across outer folds and three seeds over the benchmark's 20-epoch schedule). \textbf{(a)} Per-epoch training loss. \textbf{(b)} Per-epoch training readout score (balanced accuracy or AUROC, \%).}
\label{fig:app-finetune-curves}
\end{figure}

\begin{figure}[htbp]
\centering

\includegraphics[width=\linewidth]{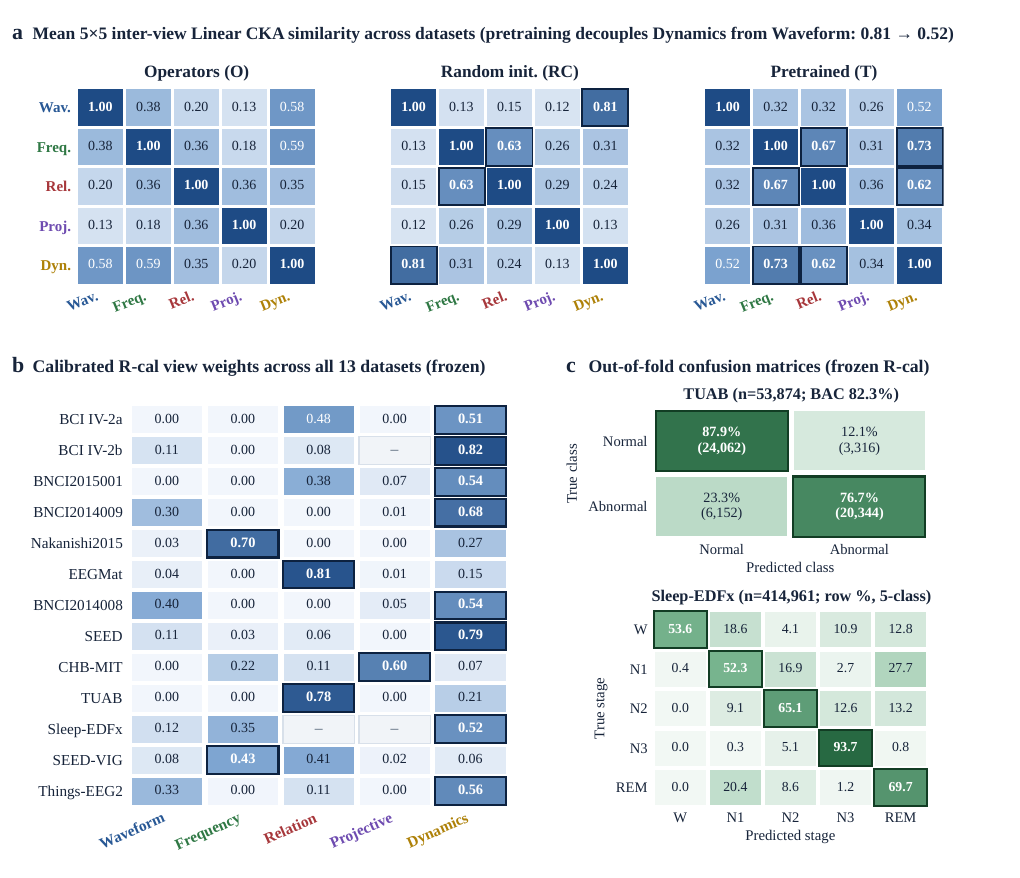}
\caption{\textbf{Inter-view representational similarity, 13-dataset calibrated fusion weights, and diagnostic confusion matrices.} \textbf{(a)} Mean \(5\times5\) linear CKA similarity across datasets for parameter-free operators (\(\mathrm{O}\)), random initialization (\(\mathrm{RC}\)), and pretrained encoders (\(\mathrm{T}\)). \textbf{(b)} Fold-averaged calibrated static fusion weights (R-cal, frozen encoders, no alignment) across all thirteen EEG-FM-Compass datasets; dashes indicate views requiring more channels than available (BCI~IV-2b: 3 channels; Sleep-EDFx: 2 bipolar channels). \textbf{(c)} Out-of-fold confusion matrices of frozen R-cal fusion on TUAB (\(n=53{,}874\) windows, mean row \% across seeds with seed-0 counts) and Sleep-EDFx (\(n=414{,}961\) windows, row \% across five sleep stages).}
\label{fig:app-matrices}
\end{figure}

Figures~\ref{fig:app-pretrain-curves}--\ref{fig:app-matrices} document the pretraining and fine-tuning optimization trajectories, inter-view representational geometry, calibrated view weights across all thirteen benchmark datasets, and out-of-fold diagnostic confusion matrices.

\paragraph[Pretraining and fine-tuning optimization dynamics]{Pretraining and fine-tuning optimization dynamics.}
Across all five views, self-supervised training losses decrease monotonically below the corresponding per-window trivial baseline (Figure~\ref{fig:app-pretrain-curves}), reaching final 2{,}000-step median loss-to-baseline ratios of 0.17 (Waveform), 0.47 (Dynamics), \(<0.01\) (Frequency AE; 0.11 under 50{,}000-step 25\%-masked pretraining), 0.04 (Relation AE; 0.37 masked), and 0.05 (Projective AE; 0.23 masked). Under 20-epoch full-model fine-tuning of the Dynamics encoder (Figure~\ref{fig:app-finetune-curves}), both pretrained and randomly initialized runs converge smoothly to near-zero training loss and saturate training accuracy or AUROC across folds, consistent with end-to-end supervised adaptation across all training subjects equalizing the two initializations (Table~\ref{tab:v2-finetune}).

\paragraph[Inter-view similarity, 13-dataset view weights, and confusion structure]{Inter-view similarity, 13-dataset view weights, and confusion structure.}
Mean \(5\times5\) linear CKA matrices across datasets (Figure~\ref{fig:app-matrices}a) show that the parameter-free operators already define distinct observation geometries (for example, Waveform--Projective CKA 0.13 and Frequency--Relation 0.36). At random initialization, the two patch-sequence backbones share high architectural similarity (Waveform--Dynamics CKA 0.81); self-supervised pretraining separates Dynamics from Waveform (0.81 to 0.52, with within-view pretrained-versus-random CKA of 0.52 in Dynamics and 0.71 in Waveform), whereas the spectral and spatial-relational views largely preserve the geometry organized by their operators (pretrained-versus-random CKA of 0.92 in Frequency, 0.93 in Relation, and 0.81 in Projective). Correspondingly, under calibrated frozen fusion across all thirteen datasets without using outer test labels (Figure~\ref{fig:app-matrices}b), each of the five views receives the leading or co-leading weight on its matched paradigm family: Relation and Dynamics on motor imagery (0.38--0.82) and TUAB (0.78 and 0.21), Waveform and Dynamics on P300 (0.30--0.68) and Things-EEG2 (0.33 and 0.56), Frequency on SSVEP (0.70), Frequency and Relation on SEED-VIG (0.43 and 0.41), Projective on CHB-MIT (0.60), and Dynamics and Frequency on two-channel Sleep-EDFx (0.52 and 0.35). Out-of-fold confusion matrices of the calibrated frozen model (Figure~\ref{fig:app-matrices}c) show balanced normal specificity (87.9\%) and abnormal sensitivity (76.7\%) across 53{,}874 TUAB windows, and structured physiological errors across 414{,}961 five-class Sleep-EDFx windows (93.7\% recall on slow-wave N3, 69.7\% on REM, 65.1\% on N2, 53.6\% on W, and 52.3\% on transitional N1, whose misclassifications concentrate in adjacent REM at 27.7\% and N2 at 16.9\%, with \(<0.5\%\) confusion between N3 and W).

\end{document}